\documentclass[runningheads]{llncs}

\usepackage{eccv}

\usepackage{eccvabbrv}

\usepackage{graphicx}
\usepackage{booktabs}
\usepackage{multirow}
\usepackage{pifont}
\usepackage{array}
\usepackage[table]{xcolor}    
\usepackage{makecell}
\usepackage{subcaption}
\usepackage{xspace}
\usepackage{adjustbox}

\newcommand{\METHOD}{HiC\xspace}
\newcommand{\SpaTrack}{SpatialTrackerV2\xspace}
\newcolumntype{M}[1]{>{\centering\arraybackslash}m{#1}}

\usepackage[accsupp]{axessibility}  

 \usepackage{hyperref}

\usepackage{orcidlink}

\begin{document}

\title{Recovering Humans in Context: Joint 4D Scene and Human Body Reconstruction from Monocular Video} 

\titlerunning{Recovering Humans in Context}

\author{Dror Moran\inst{1,2} \and
Uri Patish\inst{1} \and
Itai Druker\inst{1} \and \\
Wojciech Zielonka\inst{1} \and
Egor Zakharov\inst{1}
}

\authorrunning{D.~Moran et al.}

\institute{Meta Reality Labs \and Weizmann Institute of Science}

\maketitle

\begin{abstract}
Accurately recovering human motion in the context of a 3D environment is fundamental to creating realistic digital twins, immersive AR/VR experiences, and context-aware robotics. However, humans do not move in isolation; their trajectories and poses are grounded by the physical constraints and geometry of the surrounding world. In this work, we leverage this observation and present an online unified framework for 4D human-scene reconstruction that jointly recovers global SMPL-X bodies, camera trajectories, and dense scene point clouds in a consistent world coordinate space. We formulate the task as the refinement of a dense 4D tracking backbone, repurposing the rich spatiotemporal representations of a pre-trained video model to guide geometric recovery. Our method operates in a sliding-window fashion with fixed per-window latency: within each window, test-time post-processing uses detected humans as metric anchors to resolve the scale ambiguity of monocular depth, while cross-window stitching enforces temporal consistency across the full sequence. This design combines the stability of optimization-based methods with the efficiency of an online system. Extensive evaluations on multiple datasets demonstrate that our model achieves state-of-the-art accuracy and superior temporal stability, highlighting the importance of dense spatiotemporal priors for high-fidelity human-scene understanding.
\end{abstract}

\begin{figure}[tb]
  \centering
  \includegraphics[trim={0 5cm 0 0},clip,width=0.9\textwidth]{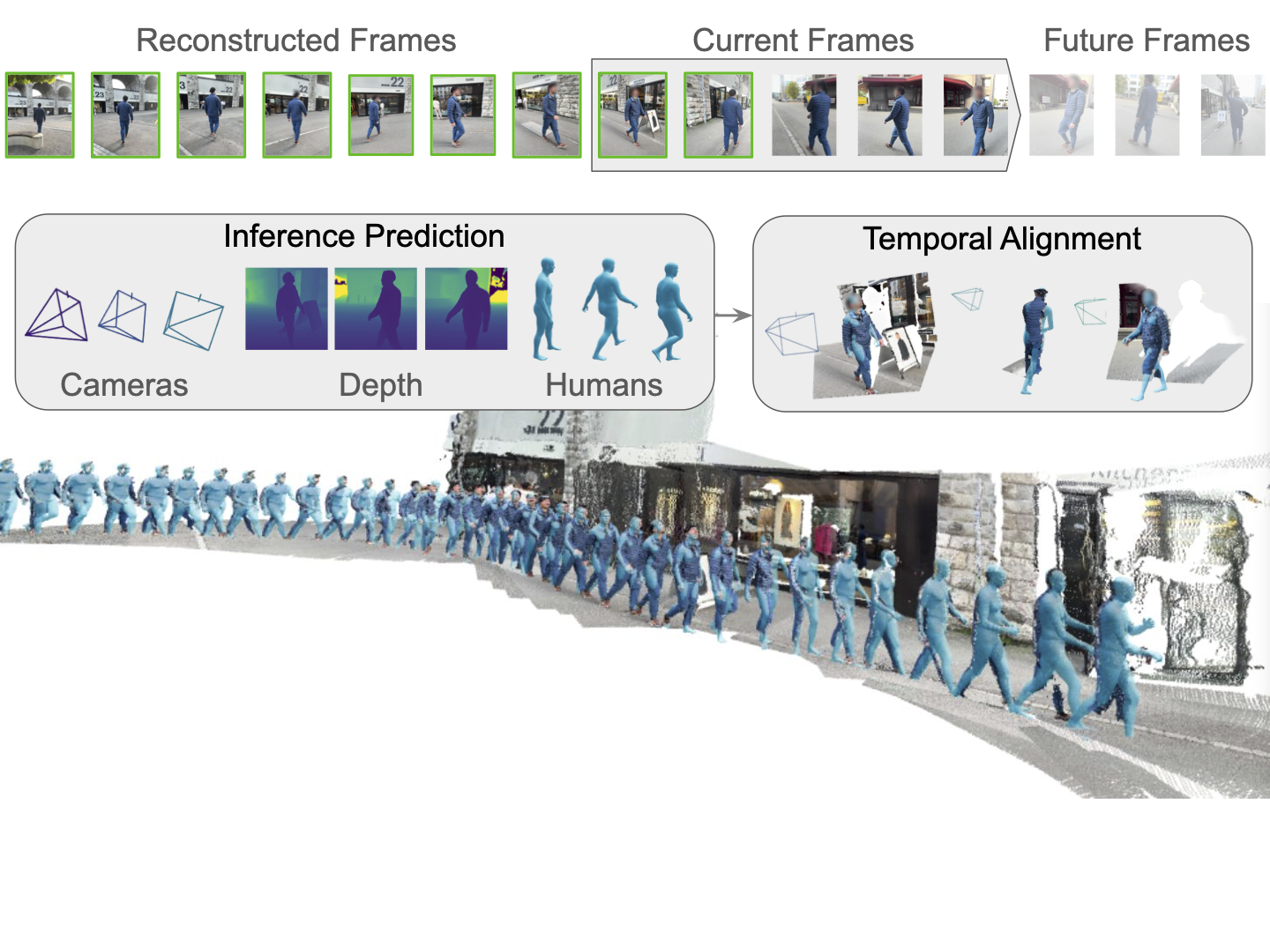}
  \caption{\textbf{HiC: Recovering Humans in Context.} We propose a framework for online human mesh recovery that ensures spatial consistency within a reconstructed 3D scene. Our method utilizes a sliding-window inference pipeline to predict camera poses, depth maps, and human model parameters. By performing test-time Temporal Alignment, we resolve depth ambiguities and produce physically plausible trajectories grounded in the environment. 
  }
  \label{fig:teaser}
\end{figure}

\section{Introduction}
Human mesh recovery (HMR) is a foundational problem in spatial intelligence, with applications in digital twins, AR/VR, and robotics.
Several prior works~\cite{HMR,SPIN,pymaf,CLIFF,HMR2,TokenHMR,CameraHMR} have addressed this task by predicting human mesh parameters in the coordinate frame of each input camera. This local formulation avoids the ill-posed nature of global scale, depth, and camera-motion estimation, but it also isolates the recovered body from the surrounding environment. Consequently, camera-space HMR methods are limited in their ability to address a central goal of human-centric spatial intelligence: understanding human behavior within a shared global ``world frame''.

Motivated by this limitation, ``Global Human Motion Estimation'' approaches have emerged. Methods such as ~\cite{yuan2021glamr,SLAHMR,TRAM,PACE,GVHMR,WHAM} recover human trajectories in world coordinates. While effective, these methods often treat the scene merely as a sparse reference frame rather than a dense reconstruction, frequently suffering from ``floating'' humans, foot-sliding, and scale inconsistencies due to weak coupling between the dynamic foreground and static background. 
More recently, unified frameworks have emerged that reconstruct humans and scenes simultaneously. HSfM~\cite{hsfm} uses the human body as a ``biological ruler,'' leveraging the metric consistency of SMPL shapes to resolve monocular scale ambiguity. JOSH~\cite{liu2025josh} jointly optimizes scene geometry and human motion using human-scene contact constraints; its feed-forward variant trades some accuracy for real-time inference but relies on external initializations. 

With the emergence of geometry-aware transformers~\cite{wang2024dust3r,mast3r,wang2025cut3r,wang2025vggt}, recovering a holistic ``humans-in-context'' representation has become increasingly feasible.
Human3R~\cite{chen2025human3r} applies visual prompt tuning~\cite{vpt} to CUT3R~\cite{wang2025cut3r} to recover humans and scenes in a single feed-forward pass. However, its per-frame architecture limits the temporal context available for each prediction, leading to lower global accuracy and temporally jittery trajectories.

In this work, we present \METHOD (\textbf{H}umans \textbf{i}n \textbf{C}ontext), an \textbf{online}, video-native approach that formulates 4D reconstruction as the refinement of a tracking backbone. We build upon SpatialTrackerV2~\cite{xiao2024spatialtracker,xiao2025spatialtrackerv2}, which performs 3D point tracking and dense geometry estimation, and extend it with a human-specific encoder. The key idea is to reuse the tracker's rich 4D scene tokens, which encode geometry and motion across the video window, as a substrate for detecting people and reconstructing their body meshes consistently over space and time. Our method operates in a sliding-window fashion: within each window, per-window test-time post-processing uses detected humans as metric anchors, conceptually similar to~\cite{hsfm}, to align the arbitrary scale of dense scene depth with the biologically constrained size of SMPL/SMPL-X~\cite{loper2015smpl,pavlakos2019smplx} body models. Cross-window stitching and human-depth correction then enforce temporal consistency without requiring the full sequence, yielding an online system with higher temporal stability characteristic of optimization-based methods and fixed per-window latency.
In summary, our contributions are:
\begin{itemize}
    \item A unified framework that repurposes a video-tracking backbone to jointly estimate global body poses, camera poses, and dense scene point clouds directly from monocular RGB video.
    \item A robust online pipeline that leverages local temporal context within sliding windows and cross-window stitching to resolve monocular scale ambiguity and reduce temporal jitter.
    \item State-of-the-art performance on multiple datasets for global human motion estimation, demonstrating that leveraging explicit tracking priors yields superior global coherence compared to feed-forward baselines.
\end{itemize}

\section{Related Work}

\subsection{Geometric Foundation Models}

Classical SfM~\cite{snavely2006photo,schonberger16structure-from-motion} and visual SLAM~\cite{mur-artal15orb-slam:,teed21droid-slam:} recover camera and scene geometry through sparse matching and bundle adjustment, but remain costly and brittle in challenging visual conditions. Recent feed-forward geometry models reduce this dependence on explicit optimization: depth estimators~\cite{ranftl21dpt,yin23metric3d:,depth_anything_v2} predict per-image geometry, while DUSt3R~\cite{wang2024dust3r}, MASt3R~\cite{mast3r}, CUT3R~\cite{wang2025cut3r}, and VGGT~\cite{wang2025vggt} directly infer dense pointmaps, cameras, and depth from pairs, videos, or multi-view inputs. 
For dynamic scenes, MonST3R~\cite{monst3r} adapts dense geometry prediction to per-timestep pointmaps, while point trackers~\cite{sand2008particle,pips,doersch2023tapir,karaev2023cotracker} model temporal correspondences directly. SpatialTracker~\cite{xiao2024spatialtracker} and SpatialTrackerV2~\cite{xiao2025spatialtrackerv2} unify these ideas as dense 3D point tracking, jointly estimating long-range correspondences and camera parameters from video. These models provide rich spatiotemporal representations that can be repurposed beyond their original reconstruction tasks. Our work leverages \SpaTrack's features as a geometric substrate for human recovery, building upon its dense outputs and pre-trained representations to achieve scene-aligned human mesh recovery.

\subsection{Human Mesh Recovery}

\paragraph{\textbf{Camera-space HMR.}}

The SMPL family of parametric body models~\cite{loper2015smpl,pavlakos2019smplx} underpins most regression-based methods. Recovering 3D human meshes from monocular images has evolved from optimization-based fitting~\cite{keepitSMPL} to direct regression~\cite{HMR,SPIN}, with subsequent advances in iterative refinement~\cite{pymaf}, camera-aware prediction~\cite{CLIFF,CameraHMR}, and transformer architectures~\cite{HMR2,TokenHMR}. Multi-person extensions~\cite{baradel2024multi,ROMP,BEV} handle all individuals simultaneously, while temporal methods~\cite{vibe,HMMR,TCMR,MPSNet} improve smoothness through motion priors and attention, and PHALP~\cite{PHALP} bridges per-frame predictions into tracklets. A common limitation is that all these approaches predict meshes in each camera's coordinate frame, making it impossible to reason about absolute trajectories, human-scene contact, or metric scale.

\paragraph{\textbf{Global human motion estimation.}}
Lifting human motion into a world coordinate frame requires disentangling human and camera motion. Prior work uses optimization with learned motion priors~\cite{yuan2021glamr,HuMoR,SLAHMR}, neural dynamics or diffusion priors~\cite{D&D,COIN}, and online feed-forward camera-human estimation with tracking, visual odometry, SLAM, gravity-aligned coordinates, or synthetic camera augmentation~\cite{TRACE,WHAM,TRAM,GVHMR,PACE,SynCHMR}. Despite this progress, these methods largely treat the scene as a sparse reference frame consisting primarily of camera poses. This decoupling leads to floating humans, foot-sliding artifacts, and scale inconsistencies, because the dynamic foreground and static background are never tightly coupled during estimation.

\subsection{Joint Human-Scene Reconstruction}
The limitations of decoupled pipelines have motivated unified approaches that reconstruct humans and scenes simultaneously.
Robust instance segmentation~\cite{SAM2} and video-level tracking~\cite{DEVA} now provide reliable human masks that enable such joint reasoning.
HSfM~\cite{hsfm} treats humans as a ``biological ruler'' to resolve monocular scale ambiguity, though it requires multi-camera setups. 
JOSH~\cite{liu2025josh} jointly optimizes scene geometry and human motion. Its feed-forward variant JOSH3R trades some accuracy for real-time inference, but both rely on external initializations that can propagate errors.
HAMSt3R ~\cite{humancalib} leverages detected humans as calibration patterns for multi-view setups, and a related approach~\cite{hamst3r} integrates human priors directly into the DUSt3R reconstruction loop, demonstrating that human priors can benefit camera estimation even when humans are not the primary reconstruction target.
%

Most closely related is Human3R~\cite{chen2025human3r}, which applies visual prompt tuning~\cite{vpt} to CUT3R~\cite{wang2025cut3r} to jointly predict human meshes and scene geometry in a feed-forward pass.
However, its per-frame architecture limits the temporal context available for each prediction, leading to lower global accuracy and temporally jittery trajectories.
%
%
%
In contrast, our method processes video in overlapping sliding windows, leveraging dense SfM within each batch to obtain richer local context.
Cross-window stitching and refinement then enforce global consistency across the full sequence.
This design provides the temporal stability characteristic of the offline optimization while maintaining fixed per-window latency, serving as a practical middle ground between per-frame online methods and full-sequence optimization pipelines.

\begin{figure*}[!t]
  \centering
  \includegraphics[trim={0 0.5cm 0.5cm 0},clip,width=\textwidth]{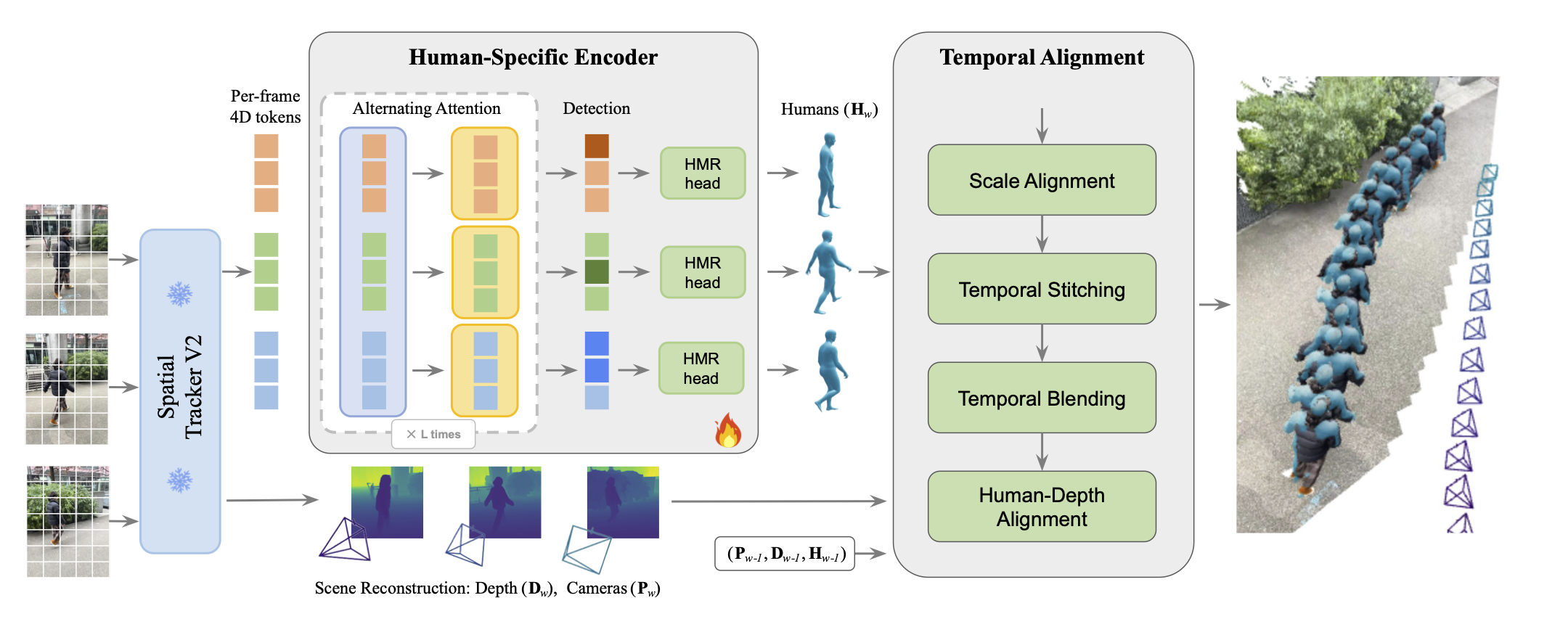}
  \caption{\textbf{Method Overview.} Our pipeline consists of two main stages: Inference Prediction (left) and Temporal Alignment (right). A frozen Spatial Tracker V2 extracts spatiotemporal 4D tokens from a sliding window of input frames. These are processed by a \textbf{Human-Specific Encoder} with alternating attention layers, a detection head, and an HMR head to produce per-window human mesh estimates ($\mathbf{H}_w$). Simultaneously, per-window scene depth ($\mathbf{D}_w$) and camera parameters ($\mathbf{P}_w$) are reconstructed. Finally, the \textbf{Temporal Alignment} stage utilizes the previous-window predictions ($\mathbf{H}_{w-1}, \mathbf{D}_{w-1}, \mathbf{P}_{w-1}$) to perform scale alignment, stitching, blending, and human-depth grounding, resulting in consistent 3D human-scene reconstructions in a global coordinate frame.
  }
  \label{fig:model}
\end{figure*}

\section{Method} Given a monocular video sequence $\{I_1, \dots, I_n\}$, our method produces online dense scene reconstructions alongside 3D human body meshes in a consistent world coordinate frame. The output comprises: (1) per-frame camera extrinsic and intrinsic parameters, (2) dense point clouds derived from predicted depth maps, and (3) 3D human body meshes parameterized by SMPL-X~\cite{pavlakos2019smplx} for all detected individuals. An overview of our framework is illustrated in Fig. \ref{fig:model}.

To maintain online properties while leveraging temporal context, we employ a sliding window mechanism. Rather than processing frames in isolation or requiring the entire video, our model operates on local windows of $F$ frames, denoted by $\mathbf{I}_w = \{I_{w,1}, \dots, I_{w,F}\}$, with an overlap of $L$ frames. This allows the framework to propagate spatiotemporal features and resolve depth ambiguities while maintaining a fixed, low latency.

Our pipeline consists of two stages: Inference Prediction and Temporal Alignment. The Inference Prediction stage processes the video through a neural network to obtain initial per-frame predictions. The Temporal Alignment stage then aligns the cameras, depths, and humans in both a spatial and temporal manner to ground the predicted human meshes within the 3D environment. This dual-stage approach provides the accuracy typically associated with global optimization while retaining the efficiency and responsiveness of an online system.

\subsection{Inference Architecture} Our model inference builds upon \SpaTrack~\cite{xiao2025spatialtrackerv2}, a framework that jointly estimates camera motion and dense geometry from video. For each sliding window, \SpaTrack produces per-frame dense depth maps $\mathbf{D}_w \in \mathbb{R}^{F \times H \times W}$ and camera parameters $\mathbf{P}_w=\{(R_{w,f}, t_{w,f}, K_{w,f})\}_{f=1}^{F}$, where $(R_{w,f}, t_{w,f})$ are camera-to-world extrinsics and $K_{w,f}$ is the intrinsic matrix. The dense point maps in camera coordinates for the frame $f$ at window $w$ is obtained as $X_{w,f} = \pi^{-1}(D_{w,f}; K_{w,f})$, where $\pi^{-1}$ denotes the inverse projection operator.

We extend this architecture with a \textbf{Human-Specific Encoder} that operates on the aggregated tokens produced by the backbone’s encoder. The \SpaTrack backbone is kept fully frozen; only the Human-Specific Encoder is trained. The pre-trained features encapsulate the 4D structure and motion of both scene and subjects within, therefore, our encoder can focus exclusively on extracting human-relevant representations.
Concretely, the encoder consists of $12$ alternating blocks, each comprising a per-frame self-attention layer followed by a cross-frame global attention layer ($1024$-dim, $16$ heads, with rotary position embeddings). These refined tokens are then passed to detection and Human Perception Head (HPH) modules adapted from Multi-HMR~\cite{baradel2024multi}. The detection head localizes individuals in each frame, and the HPH regresses their body parameters. Specifically, for each detected person $k$ at frame $f$ in window $w$, we estimate SMPL-X parameters including pose $\theta_{w,f,k}$, shape $\beta_{w,f,k}$, and expression $\psi_{w,f,k}$, which are then mapped to $N_v = 10{,}475$ mesh vertices. We denote the resulting set of human predictions in the window by $\mathbf{H}_w$.

\paragraph{\textbf{Temporal Person Association.}} Since the Multi-HMR head operates independently per frame, we associate detected individuals across time using Hungarian matching on mean vertex distances between consecutive frames. 

\subsection{Temporal Alignment}
While the inference stage operates on a sliding window, the resulting predictions may still exhibit scale inconsistencies and temporal jitter due to the independent nature of local window reconstruction. To resolve these, we employ a multi-stage post-processing strategy that enforces both local and global consistency. Because camera poses and scene depth are already predicted, and human depth can be rendered directly from the estimated meshes, these alignment steps are lightweight and avoid costly full-sequence optimization.

\paragraph{\textbf{Scale Alignment. }} 
Within each temporal window, a scale mismatch typically exists between the predicted human meshes and the scene geometry. While the SMPL-X model is inherently metric, the depth maps and camera trajectories estimated by \SpaTrack are predicted up to an arbitrary scale. To resolve this ambiguity, we perform a Scale Alignment step that anchors the scene to the metric human. 

Specifically, we render the predicted SMPL-X vertices to generate the humans depth map $\mathbf{D}^h_w$. We then compute a single global scale factor $\mathbf{s}_w$ per window as the robust median ratio between the rendered human depth and the predicted scene depth $\mathbf{D}^s_w$, aggregated across \emph{all} frames and valid pixels $\mathbf{\Omega}_w$ in the window:
\begin{equation}
    \mathbf{s}_w = \operatorname*{median}_{p \in \mathbf{\Omega}_w} \left( \frac{\mathbf{D}^h_w(p)}{\mathbf{D}^s_w(p)} \right)
\end{equation}
where $\mathbf{\Omega}_w = \mathbf{\Omega}_w^h \cap \mathbf{\Omega}_w^s$ denotes the intersection of the human and scene masks. This scale factor is subsequently applied to the dense point maps and the camera translation components $\mathbf{t}_w$, effectively lifting the entire scene geometry into a consistent metric coordinate system.

\paragraph{\textbf{Temporal Stitching. }} 
To maintain a unified world coordinate system, consecutive temporal windows are stitched together by aligning their camera trajectories within the overlapping region. Given an overlap of $L$ frames, we compute a rigid transformation $[R, t] \in SE(3)$ that aligns the camera extrinsics of the current window $(w)$ with those of the preceding window $(w-1)$. 

Specifically, we form two corresponding pose sets from the overlap: the last $L$ camera-to-world poses of the previous window, $\{(R_{w-1,f}, t_{w-1,f})\}_{f=F-L+1}^{F}$, and the first $L$ poses of the current window, $\{(R_{w,f}, t_{w,f})\}_{f=1}^{L}$. We solve for the optimal rotation and translation (excluding scale, as the windows are already metric-aligned) using Singular Value Decomposition (SVD) based Procrustes alignment. This global transformation is then propagated to all camera poses and human mesh vertices within the current window, effectively "stitching" the new segment into the global coordinate frame established by the initial window.

\paragraph{\textbf{Temporal Blending. }} To ensure smooth transitions and avoid visual discontinuities at window boundaries, we blend predictions in the overlapping region. For any non-rotational quantity $x \in \{\mathbf{t}, \mathbf{D}, \mathbf{K}\}$, the blended value for overlap frame $f \in [1,L]$ of window $w$ is:
\begin{equation}
    \tilde{x}_{w,f} = (1-\alpha_f) x_{w-1,\hat{f}} + \alpha_f x_{w,f},
    \quad
    \alpha_f = \frac{f}{L},
    \quad
    \hat{f} = F-L+f .
\end{equation}
For camera rotation, we perform linear interpolation on quaternion representations followed by renormalization (NLERP), which provides a computationally efficient approximation of spherical linear interpolation (SLERP) for the small angular displacements observed between consecutive windows. This blending process results in a seamless, temporally coherent reconstruction across the entire sequence.

\paragraph{\textbf{Human-Depth Alignment. }}
Following global scale alignment and temporal stitching, we perform a per-person refinement to ensure localized consistency between the human mesh and the scene geometry. 
For each detected person $k$ in frame $f$ of window $w$, we compute a depth-residual correction $\Delta z_{w,f,k}$ to resolve any remaining misalignment between the human and the scene. 

Specifically, we utilize the rendered human depth map $D^{h}_{w,f,k}$ and the corresponding scene depth map $D^{s}_{w,f}$ to calculate the median depth difference over the intersection of valid pixels $\Omega_{w,f,k}$:
\begin{equation}
    \Delta z_{w,f,k} = \operatorname*{median}_{p \in \Omega_{w,f,k}} \left( D^{s}_{w,f}(p) - D^{h}_{w,f,k}(p) \right)
\end{equation}
This scalar offset is applied as a translation correction along the camera's $z$-axis to the SMPL-X mesh vertices. Applying this offset along the camera's optical axis effectively "locks" the human mesh to the local scene geometry. This step is important for mitigating jitter, ensuring that the human trajectory remains smooth and spatially grounded within the surrounding 3D environment.

\subsection{Loss Function}
We train the Human-Specific Encoder with randomly initialized weights while keeping \SpaTrack frozen. Following the training objective of Multi-HMR~\cite{baradel2024multi}, we use a composite loss that supervises detection, body model parameters, 3D geometry, and 2D reprojections:
\begin{equation}
    \mathcal{L}_{\text{HMR}} = \mathcal{L}_{det} + \mathcal{L}_{smplx} + \mathcal{L}_{\text{3D}} + \mathcal{L}_{\text{2D}}
\end{equation}

\paragraph{\textbf{Detection Loss. }} For person detection, we apply a Binary Cross-Entropy (BCE) loss $\mathcal{L}_{BCE}$ on the predicted heatmap scores. We additionally supervise the sub-pixel center offsets $\mathcal{L}_{\Delta}$ using an $L_1$ loss.

\begin{equation}
    \mathcal{L}_{det} = \lambda_{\text{BCE}} \mathcal{L}_{BCE} + 
    \lambda_{\Delta} \mathcal{L}_{\Delta}
\end{equation}

\paragraph{\textbf{SMPL-X Parameter Loss.}} 
We directly supervise the regressed body model parameters by applying $L_1$ losses to the predicted joint rotation matrices $\mathcal{L}_{\text{rot}}$ and the shape coefficients $\mathcal{L}_{\beta}$. To ensure accurate spatial localization, we additionally supervise the 3D translation $\mathcal{L}_{t}$ and the human center depth $\mathcal{L}_{d}$, where the depth is represented by the head position.

\begin{equation}
    \mathcal{L}_{smplx} = \lambda_{\text{rot}} \mathcal{L}_{\text{rot}} + 
    \lambda_{\beta}\mathcal{L}_{\beta} + 
    \lambda_{t}\mathcal{L}_{t} + 
    \lambda_{d}\mathcal{L}_{d}
\end{equation}

\paragraph{\textbf{3D Geometric Loss.}} To capture articulation accuracy independently of global positioning, we compute pelvis-relative $L_1$ losses on the predicted 3D joint positions $\mathcal{L}_{J}^{\text{3D}}$ and mesh vertices $\mathcal{L}_{V}^{\text{3D}}$. By subtracting the pelvis translation from both the predictions and ground truth, we ensure the model focuses on local pose refinement.

\begin{equation}
    \mathcal{L}_{\text{3D}} = \lambda_{J}^{\text{3D}}\mathcal{L}_{J}^{\text{3D}} + 
    \lambda_{V}^{\text{3D}}\mathcal{L}_{V}^{\text{3D}}
\end{equation}

\paragraph{\textbf{2D Reprojection Loss.}} We project the predicted joints and vertices into the image plane using the estimated camera intrinsics. We apply an $L_1$ loss against ground-truth 2D keypoints $\mathcal{L}_{J}^{\text{2D}}$ and vertex projections $\mathcal{L}_{V}^{\text{2D}}$, restricted to landmarks within the image boundaries. To stabilize the initial optimization phase, this term is activated after a predefined warm-up period ($i \geq I_{\text{start}}$).

\begin{equation}
    \mathcal{L}_{\text{2D}} = \lambda_{J}^{\text{2D}}\mathcal{L}_{J}^{\text{2D}} +
    \lambda_{V}^{\text{2D}}\mathcal{L}_{V}^{\text{2D}}
\end{equation}


All loss terms operate per frame, without explicit temporal smoothness losses. Temporal coherence instead emerges implicitly through the Human-Specific Encoder, which propagates spatiotemporal context from frozen \SpaTrack features.

\section{Experiments}

\subsection{Experimental Setup}
\paragraph{\textbf{Datasets.}}
For training, we leverage the synthetic \textbf{BEDLAM}~\cite{black2023bedlam} dataset, which provides large-scale supervision of humans in scenes with diverse camera motions.
Our primary evaluation is conducted on the \textbf{EMDB}~\cite{kaufmann2023emdb} dataset, which provides synchronized ground-truth labels for both global human trajectories and 6-DoF camera poses. EMDB serves as our main benchmark for validating the accuracy of global human reconstruction in a world-coordinate system.
To further validate global accuracy, we evaluate on \textbf{RICH}~\cite{huang2022capturing}, which offers high-fidelity global annotations but is generally limited to static camera setups. Finally, we assess local pose and shape estimation performance on the \textbf{3DPW}~\cite{von2018recovering} dataset, ensuring our method remains competitive on standard local reconstruction benchmarks despite its global focus.
 
\paragraph{\textbf{Baselines.}}
We evaluate our method against state-of-the-art online approaches for human mesh reconstruction. Specifically, we compare our performance to TRACE~\cite{TRACE}, WHAM~\cite{WHAM}, and \\ JOSH3R~\cite{liu2025josh}. Furthermore, we compare against the recently proposed Human3R~\cite{chen2025human3r} using two distinct configurations: a standard version utilizing a ViT-L backbone at $672 \times 672$ resolution, and a high-resolution variant based on the same ViT-L architecture but operating at $896 \times 896$ resolution. We use the same checkpoints and evaluation protocols as in~\cite{chen2025human3r}.

\begin{table}[ht]
\centering
\caption{\textbf{Global Human Motion Estimation.} We compare our method against state-of-the-art online HMR approaches on the EMDB-2~\cite{kaufmann2023emdb} and RICH~\cite{huang2022capturing} datasets. We report WA-MPJPE and W-MPJPE in millimeters (mm), and RTE as a percentage (\%). Human3R-LR and Human3R-HR denote the low-resolution (672) and high-resolution (896) variants, respectively. Notably, our method achieves superior performance while utilizing a lower input resolution of 518. \textbf{Bold} indicates best, \underline{underline} indicates second best. \textbf{Lower} is better for all metrics.}
\label{tab:global_eval}
\setlength{\tabcolsep}{3pt}
\begin{tabular}{l|ccc|ccc}
\toprule
 & \multicolumn{3}{c|}{\textbf{EMDB-2 (24)}} & \multicolumn{3}{c}{\textbf{RICH (24)}} \\
\textbf{Method} & WA-MPJPE & W-MPJPE & RTE & WA-MPJPE & W-MPJPE & RTE  \\
\midrule
TRACE \cite{TRACE} & 529.0 & 1702.3 & 17.7 & 238.1 & 925.4 & 610.4 \\
WHAM \cite{WHAM}  & 135.6 & 354.8 & 6.0 & \underline{108.4} & 196.1 & 4.5 \\
JOSH3R \cite{liu2025josh} & 220.0 & 661.7 & 13.1 & - & - & - \\
Human3R-LR \cite{chen2025human3r} & \underline{113.6} & \underline{291.7} & \textbf{2.2} & 110.3 & \underline{185.0} & \underline{3.3} \\
Human3R-HR \cite{chen2025human3r} & \underline{112.2} & \underline{267.9} & \textbf{2.2} & 110.0 & \underline{184.9} & \underline{3.3} \\
\METHOD (Ours) & \textbf{87.1} & \textbf{215.5} & \underline{2.5} & \textbf{102.5} & \textbf{162.4} & \textbf{2.4} \\
\bottomrule
\end{tabular}%
\end{table}

\paragraph{\textbf{Evaluation Metrics.}}
As our framework aims to reconstruct humans within a unified 3D scene, our evaluation focuses primarily on global human motion estimation. We follow standard protocols and divide each sequence into non-overlapping segments of 100 frames. We report W-MPJPE, which measures the per-joint error after aligning predictions to ground truth via a similarity transform fitted on the first two frames of each segment. Additionally, we report WA-MPJPE, computed as the per-joint error after applying a global similarity transform fitted across all frames within each segment.
For global translation, we measure the Root Translation Error (RTE) for the entire sequence, which aligns the predicted root trajectory to the ground truth via a rigid transformation (fixed scale). The positional error is normalized by the total ground-truth displacement.

In addition to global metrics, we perform local human mesh evaluation to measure the accuracy of individual human reconstructions independently of the global scene. We report the following metrics in millimeters: MPJPE (Mean Per-Joint Position Error) after pelvis alignment; PVE(Per-Vertex Error), the analogous pelvis-aligned error computed over all mesh vertices; and PA-MPJPE, the MPJPE after Procrustes alignment (rotation, translation, and scale) of pelvis-centered joints to isolate pose-specific errors.

\begin{figure}[!t]
    \centering
    \begin{tabular}{c M{0.22\textwidth} M{0.22\textwidth} M{0.22\textwidth} M{0.22\textwidth}}
        
        \rotatebox[origin=c]{90}{\textbf{Ref. Image}} & 
        \begin{subfigure}{\linewidth}
            \includegraphics[width=\textwidth]{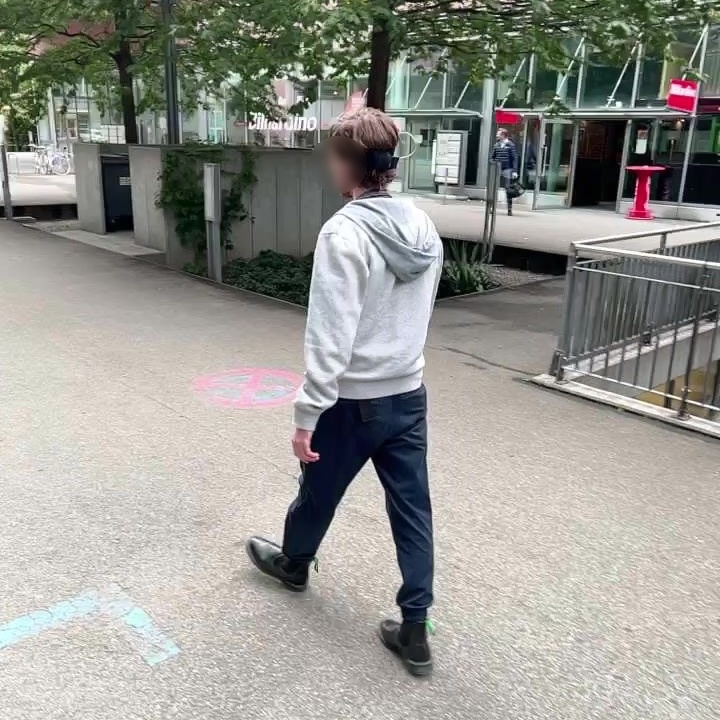}
        \end{subfigure} & 
        \begin{subfigure}{\linewidth}
            \includegraphics[width=\textwidth]{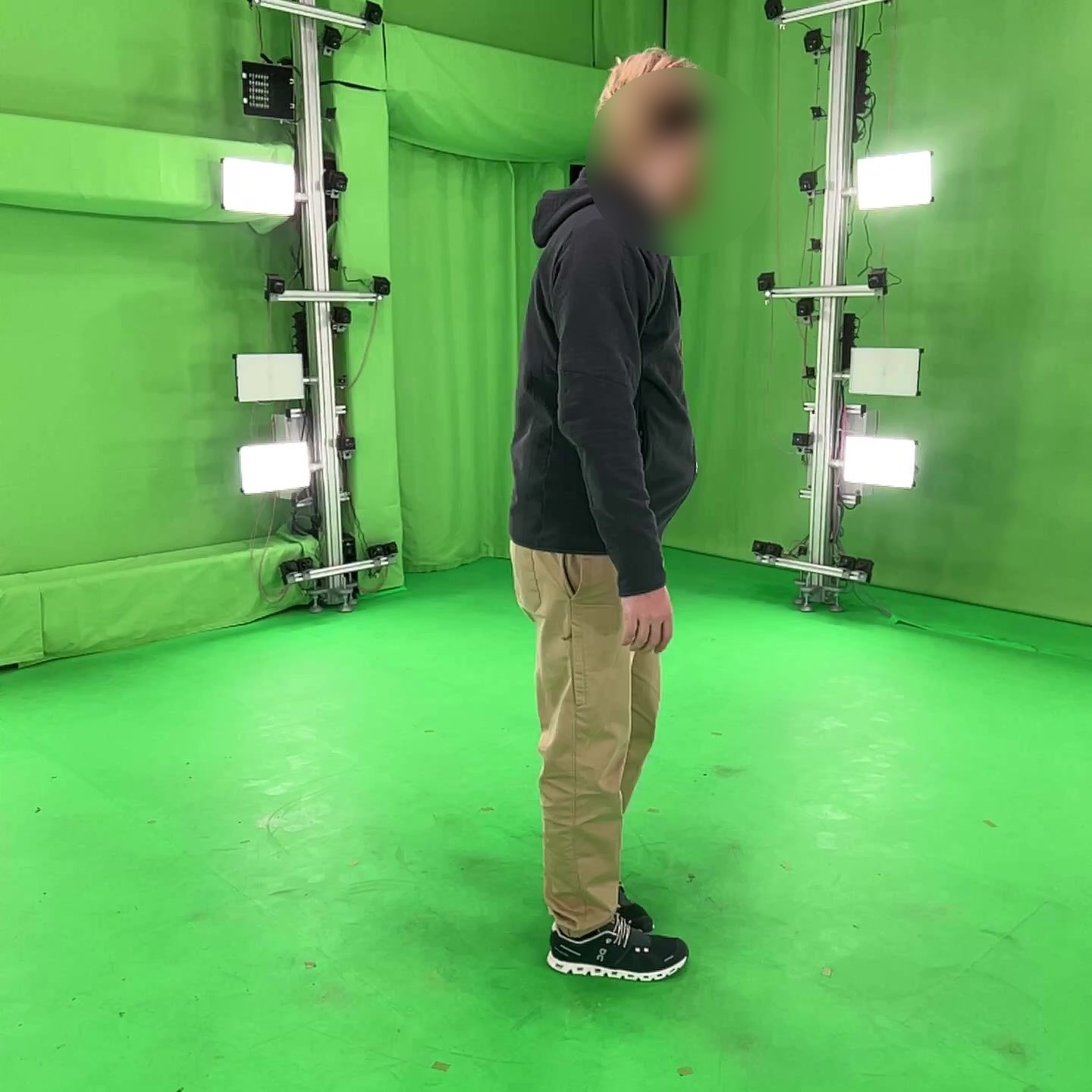}
        \end{subfigure} & 
        \begin{subfigure}{\linewidth}
            \includegraphics[width=\textwidth]{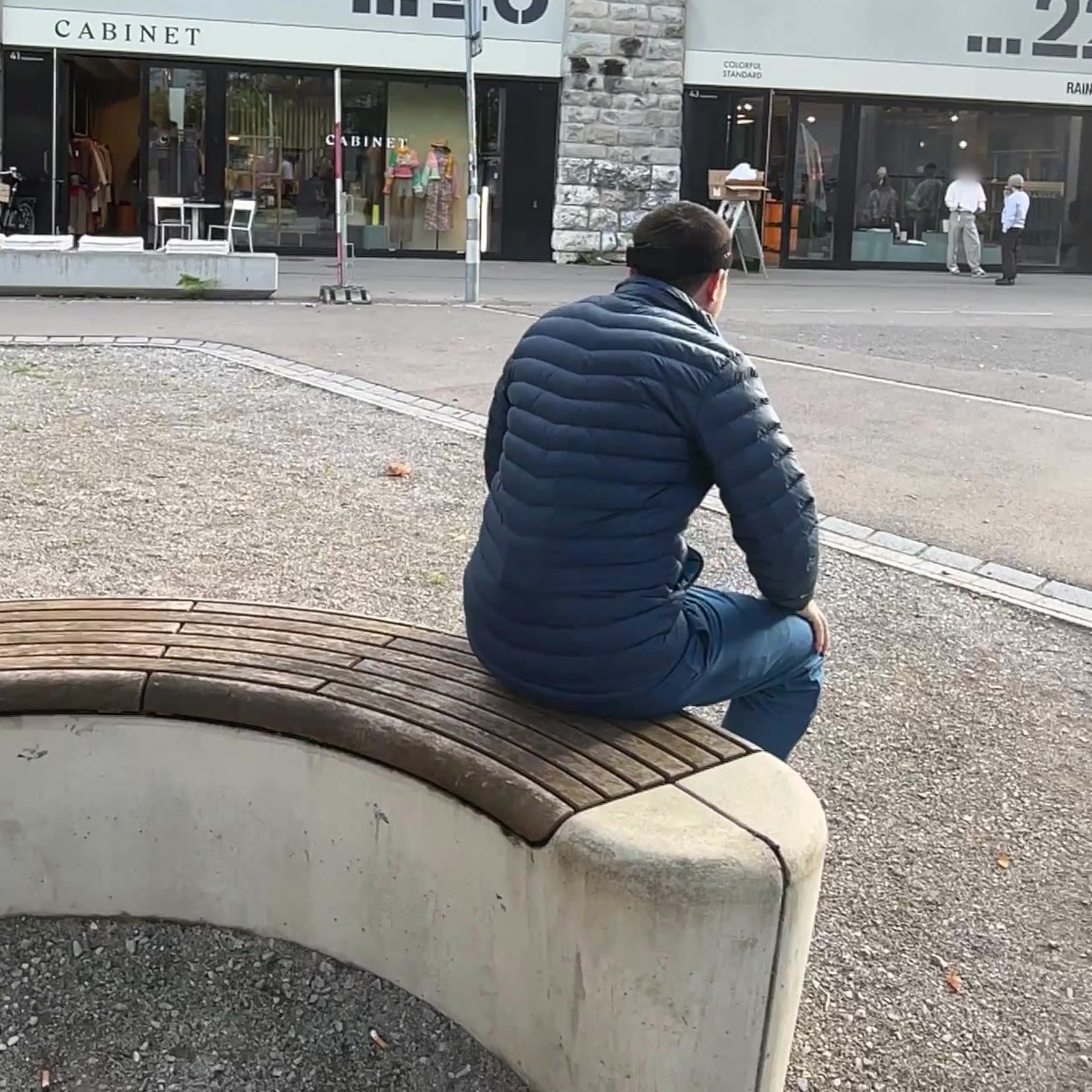}
        \end{subfigure} & 
        \begin{subfigure}{\linewidth}
            \includegraphics[width=\textwidth]{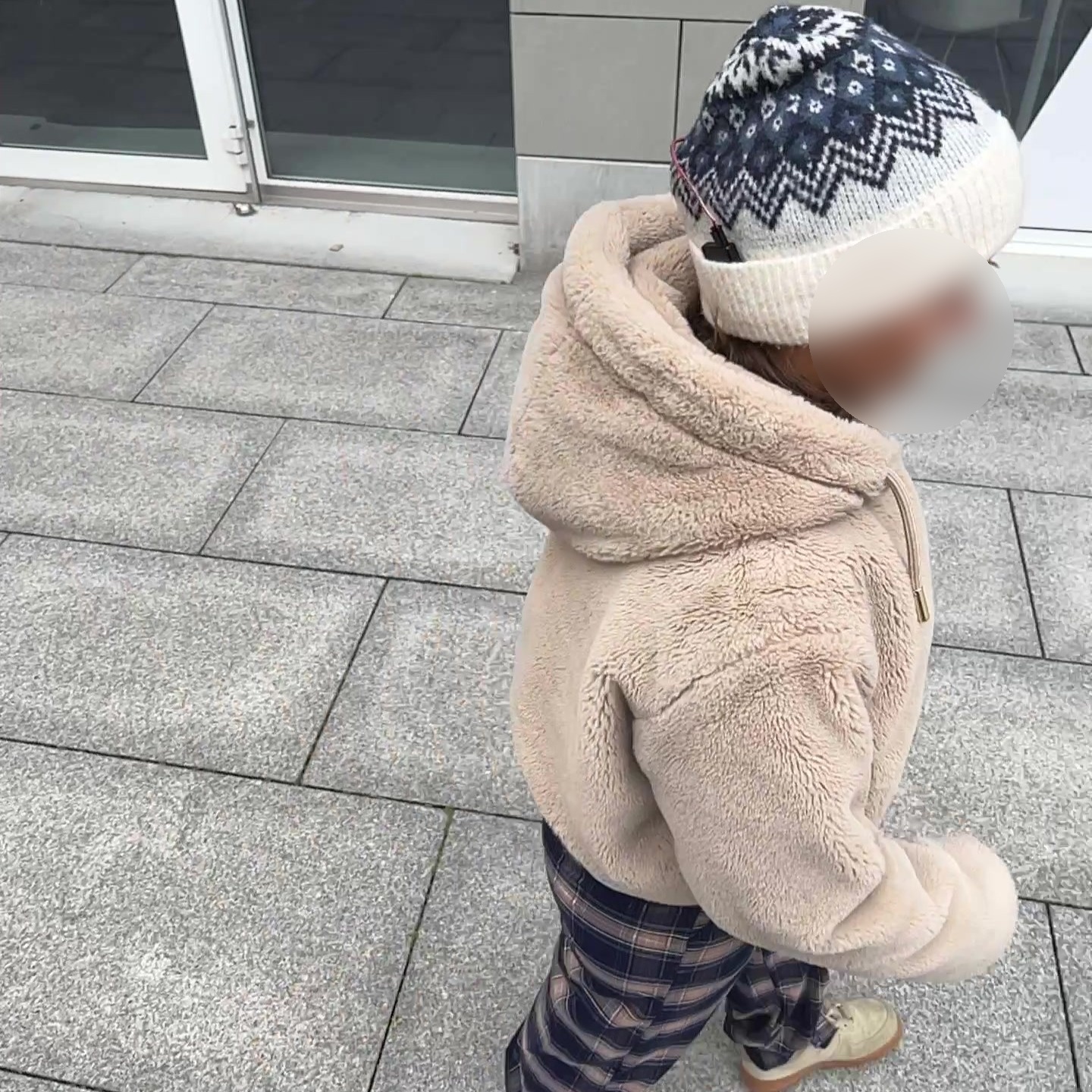}
        \end{subfigure} \\ [2ex]

        \rotatebox[origin=c]{90}{\textbf{Human3R}} & 
        \begin{subfigure}{\linewidth}
            \includegraphics[width=\textwidth]{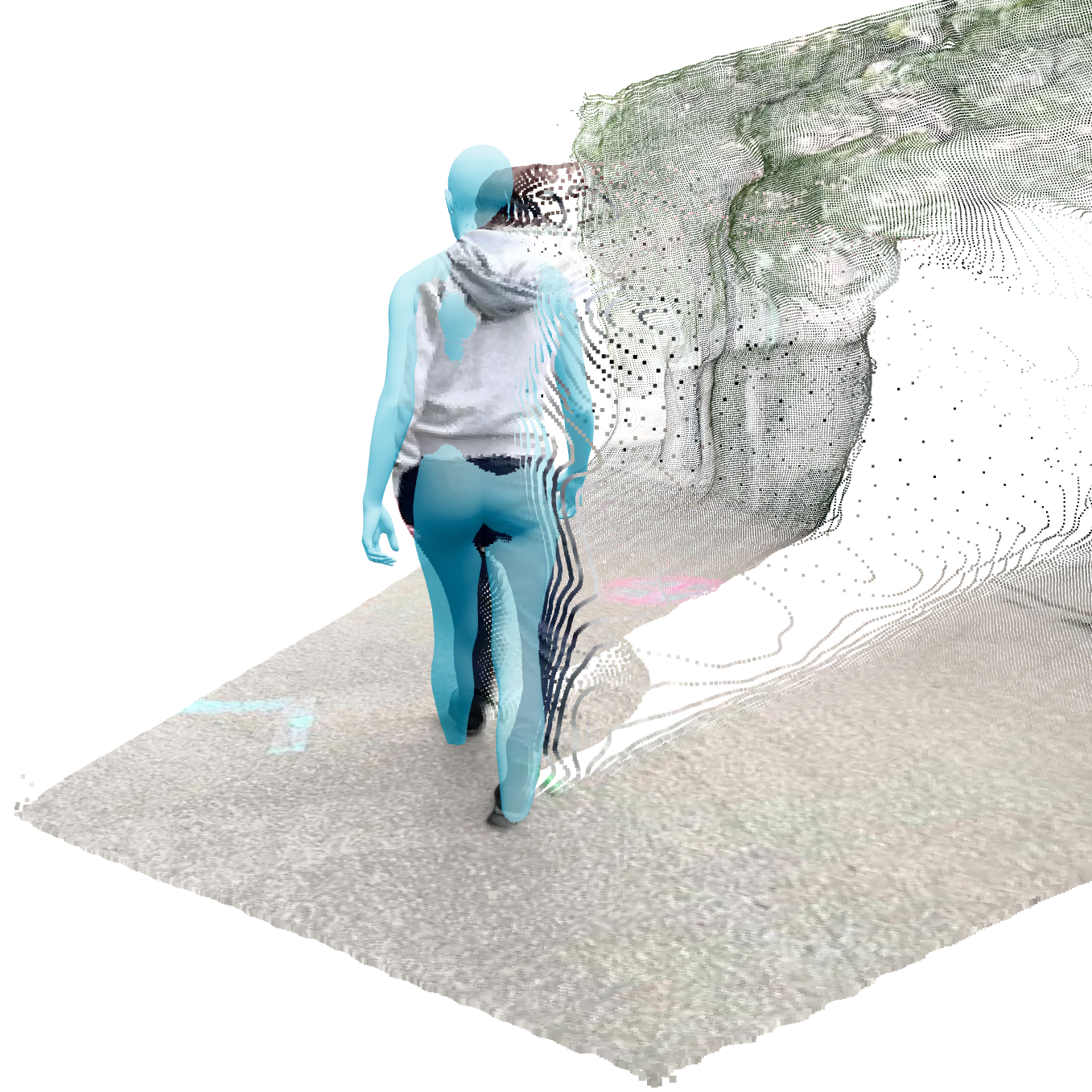}
        \end{subfigure} & 
        \begin{subfigure}{\linewidth}
            \includegraphics[width=\textwidth]{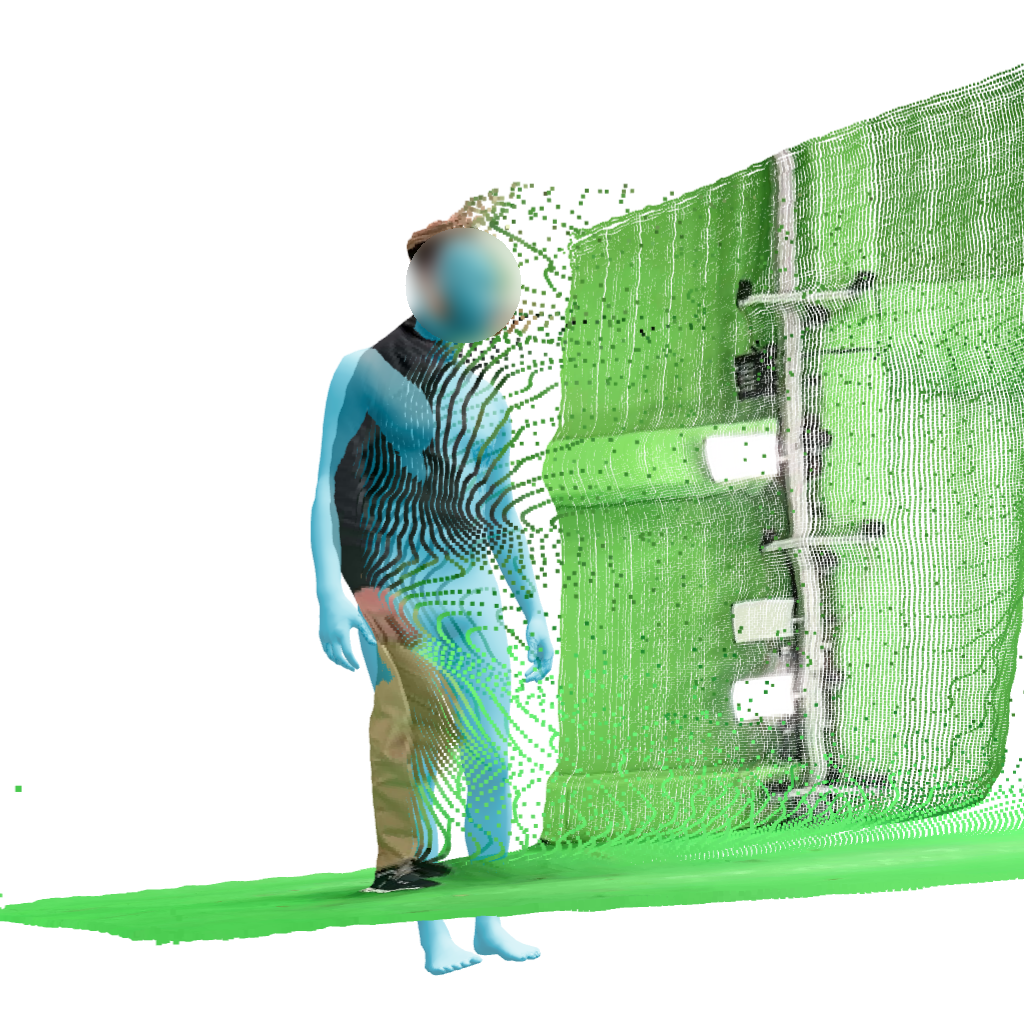}
        \end{subfigure} & 
        \begin{subfigure}{\linewidth}
            \includegraphics[width=\textwidth]{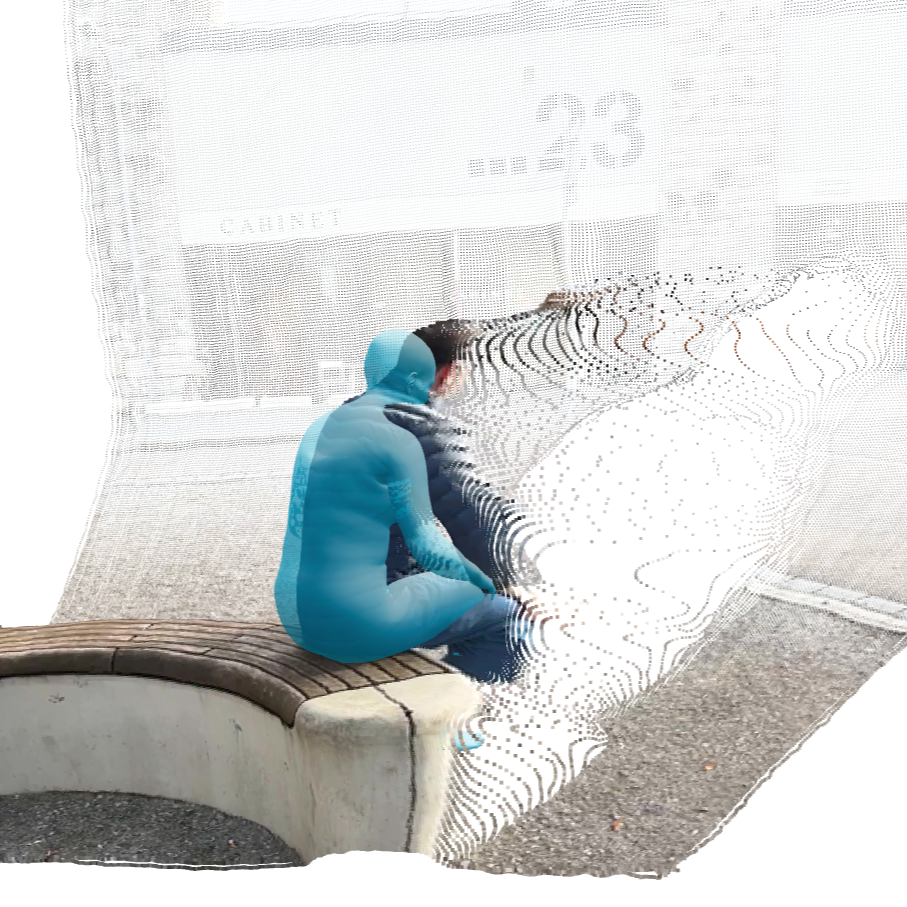}
        \end{subfigure} & 
        \begin{subfigure}{\linewidth}
            \includegraphics[width=\textwidth]{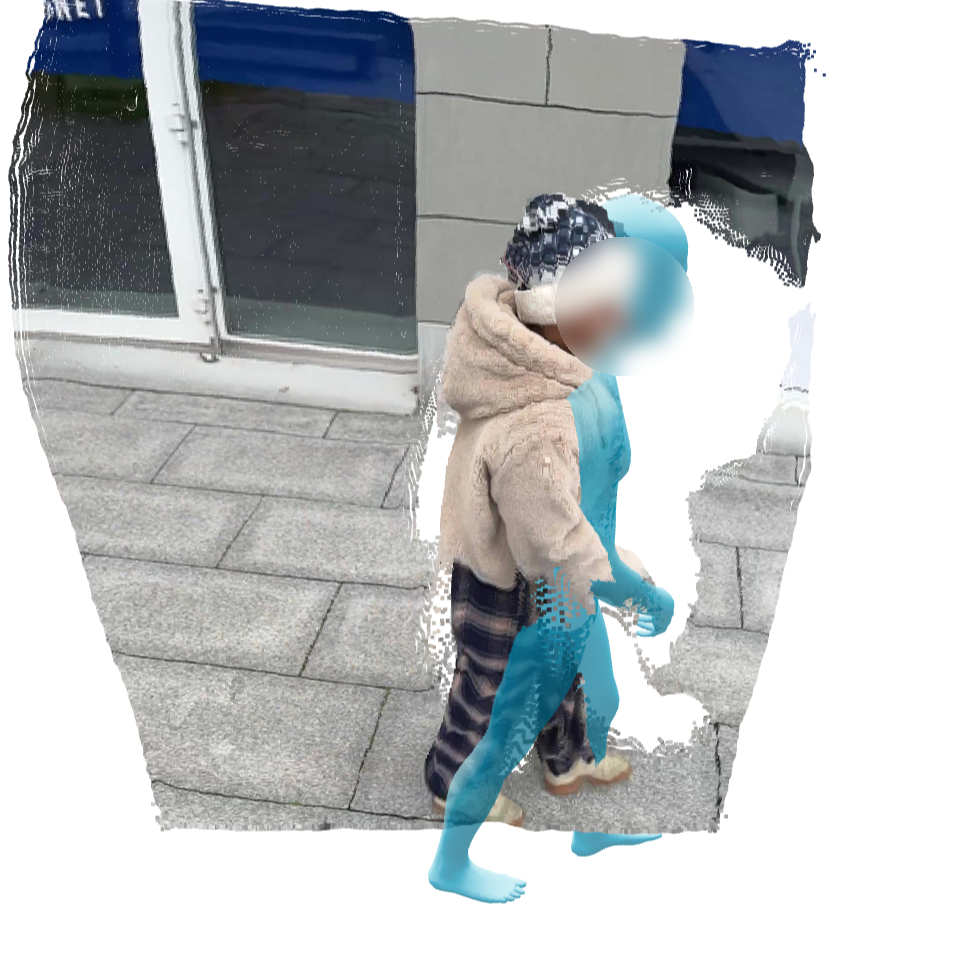}
        \end{subfigure} \\ [2ex]

        \rotatebox[origin=c]{90}{\textbf{\METHOD}} & 
        \begin{subfigure}{\linewidth}
            \includegraphics[width=\textwidth]{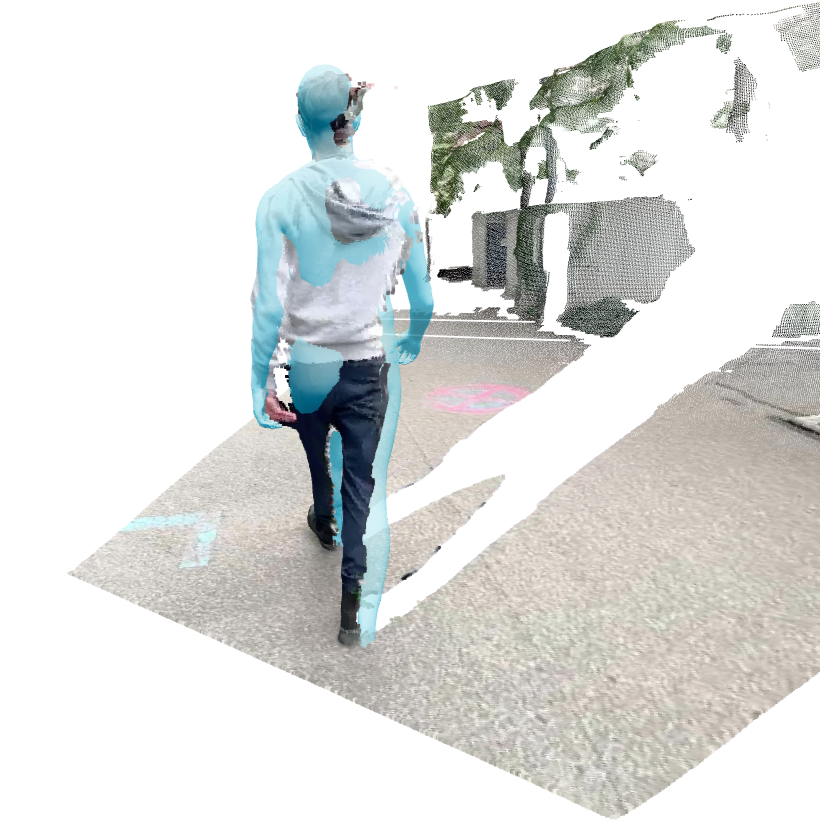}
        \end{subfigure} & 
        \begin{subfigure}{\linewidth}
            \includegraphics[width=\textwidth]{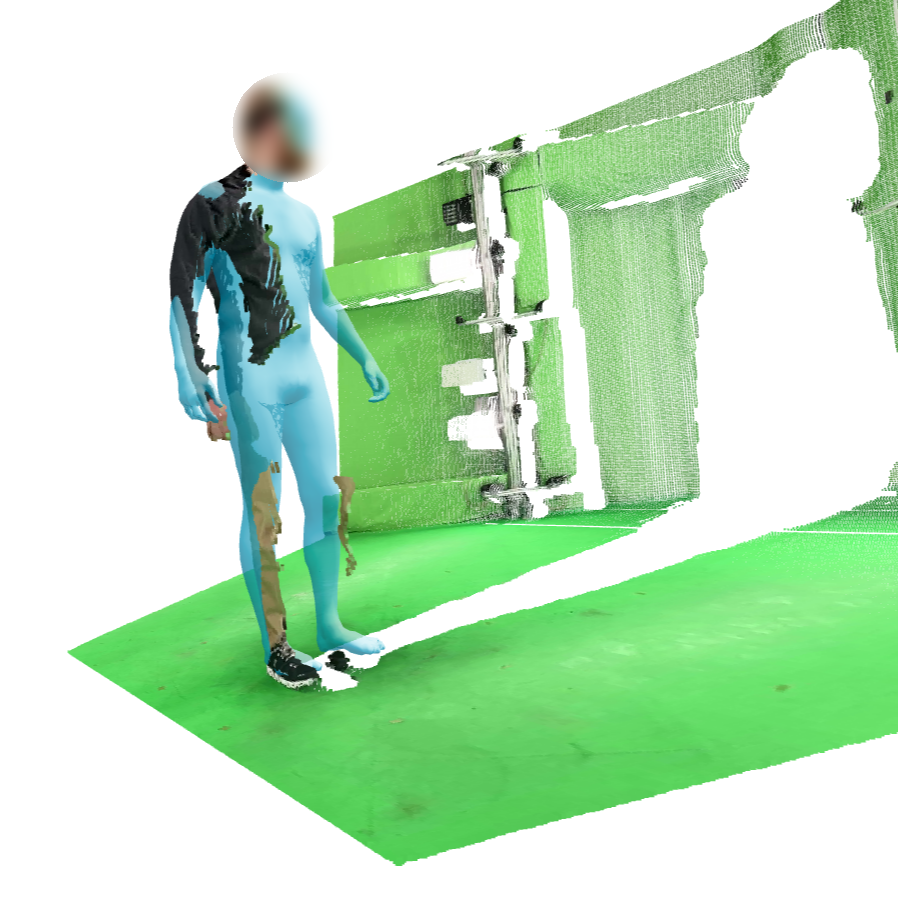}
        \end{subfigure} & 
        \begin{subfigure}{\linewidth}
            \includegraphics[width=\textwidth]{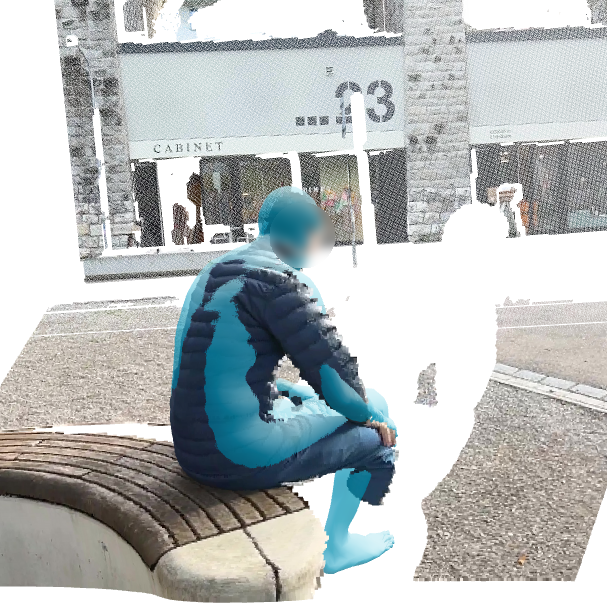}
        \end{subfigure} & 
        \begin{subfigure}{\linewidth}
            \includegraphics[width=\textwidth]{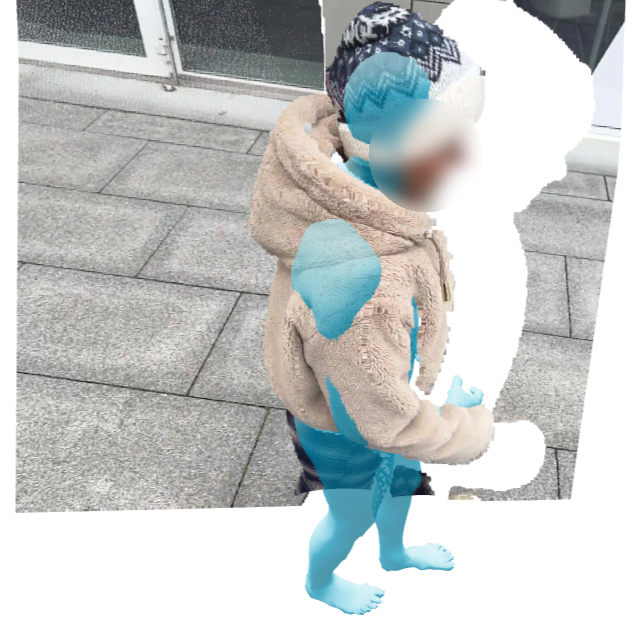}
        \end{subfigure} \\
        
    \end{tabular}
    
    \caption{\textbf{Qualitative Comparison on EMDB2.} While Human3R often produces human meshes that are spatially inconsistent with the environment, our approach ensures the mesh is accurately grounded and aligned with the dense scene reconstruction. Each row shows a different video sequence with the reference image, the Human3R reconstruction, and our full method (\METHOD). Qualitative comparisons using additional reference images are included in the supplementary material.}
    \label{fig:qualitative}
\end{figure}

\subsection{Global Human Motion Estimation}
We evaluate the performance of our method in global human motion estimation against current state-of-the-art online approaches, as summarized in Table \ref{tab:global_eval}. Our method demonstrates superior accuracy in world-coordinate reconstruction across both the EMDB-2 and RICH datasets.

On the EMDB-2 dataset, our approach improves upon the previous best-performing methods by a significant margin in both WA-MPJPE and W-MPJPE, while maintaining a highly comparable RTE, indicating stable global positioning.
In the RICH dataset, we further establish a new state-of-the-art, demonstrating consistent performance gains despite the limited camera movement characteristic of these sequences. Notably, all results are achieved at a lower input resolution of 518, compared to the 672 and 896 used by Human3R variants, highlighting the efficiency of our sliding-window architecture.

These quantitative gains are further reflected in the qualitative comparisons in Figure \ref{fig:qualitative} and in the supplementary material.
Unlike Human3R, which often produces human meshes that are spatially inconsistent with the environment, our method generates predictions that are consistently aligned with the reconstructed scene geometry. This visual grounding confirms the efficacy of our Temporal Alignment in providing physically plausible global reconstructions.
The benefit of scene consistency is further evidenced by jitter evaluation, which quantifies temporal smoothness via the third-order finite difference of joint positions (measured in $10^1 m/s^3$). Our method achieves a significantly lower jitter value of 167.6, compared to 232.1 for Human3R. This substantial reduction confirms that our pipeline produces more stable and temporally coherent motion trajectories, effectively bridging the gap between per-frame accuracy and global physical plausibility.

Beyond reconstruction accuracy, we evaluate the computational efficiency of our framework relative to Human3R. We measure the processing speed in frames per second (FPS) using a single NVIDIA A100 GPU. Our pipeline achieves a runtime of 2.92 FPS, slightly outpacing Human3R's 2.85 FPS. These results demonstrate that the incorporation of a sliding-window mechanism and test-time alignment does not compromise the throughput of the system. While the sliding window introduces a marginal algorithmic latency—inherent to the accumulation of $k$ frames—the overall processing speed remains well-suited for online applications.

\begin{table}[!t]
\centering

\caption{\textbf{Local Human Mesh Evaluation.} Since input resolution strongly affects local mesh quality, we compare \METHOD with the closest-resolution Human3R variant (Human3R-LR at 672) and include Human3R-HR (896) as a high-resolution reference. At resolution 518, \METHOD remains competitive on 3DPW~\cite{3DPW} and EMDB-1~\cite{EMDB}. We report PA-MPJPE, MPJPE, and PVE in millimeters. \textbf{Bold} marks the best result between \METHOD and Human3R-LR.  \textbf{Lower} is better for all metrics.}

\label{tab:local_eval}
\setlength{\tabcolsep}{3pt} 
\begin{tabular}{l c|ccc|ccc}
\toprule
 & \textbf{Input} & \multicolumn{3}{c|}{\textbf{3DPW (14)}} & \multicolumn{3}{c}{\textbf{EMDB-1 (24)}} \\
\textbf{Method} & \textbf{Res.}  & PA-MPJPE & MPJPE &  PVE & PA-MPJPE & MPJPE &  PVE  \\
\midrule
Human3R-LR &  672 & 48.5 & 83.1 & 96.7 & \textbf{54.1} & \textbf{82.9} & \textbf{95.0} \\
\METHOD (Ours)  & 518 & \textbf{48.0} & \textbf{75.6} & \textbf{88.6} & 55.5 & 86.2 & 96.2\\

\hline

Human3R-HR  & 896 & 44.1 & 71.2 & 84.9 & 48.5 & 73.9 & 86.0\\

\bottomrule
\end{tabular}%
\end{table}

\subsection{Local Human Mesh Evaluation}
Since local evaluation metrics are calculated following pelvis alignment, the resulting accuracy is independent of global spatial positioning. For instance, as illustrated in Figure \ref{fig:qualitative}, two methods may yield comparable local accuracy despite a significant misalignment between the reconstructed human and the scene. Prior research has established that local accuracy is heavily correlated with input image resolution~\cite{baradel2024multi}. While our model is currently constrained to a resolution of 518 due to the \SpaTrack backbone, our multi-view framework effectively compensates for this limitation. As shown in Table \ref{tab:local_eval}, our method achieves a competitive accuracy within the similar resolution category despite utilizing a lower resolution (518) compared to the Human3R-LR baseline (672). 
Note that we still achieve state-of-the-art accuracy compared to both Human3R-LR and HR in the global human motion estimation.

To isolate the Human-Specific Encoder's contribution from the explicit use of \SpaTrack's scene reconstruction, we evaluate \METHOD without Temporal Alignment using Metric-PVE. Metric-PVE computes vertex error directly in camera coordinates without pelvis alignment. Unlike pelvis-aligned PVE, it penalizes incorrect metric placement without using the reconstructed scene. \METHOD outperforms Human3R on EMDB-1 (188.8 vs.\ 271.4~mm) and EMDB-2 (191.1 vs.\ 261.0~mm), showing that the encoder effectively extracts human-relevant scene context from the spatiotemporal tokens.

\begin{table}[!t]
\centering
\caption{\textbf{Ablation Study.} Quantitative evaluation of each component of our
Temporal Alignment on the EMDB2. \textbf{Bold} indicates best, \underline{underline} indicates second best. \textbf{Lower} is better for all metrics.}
\label{tab:ablation}
\begin{tabular}{l|cccc}
\toprule
\textbf{Experiment} & WA-MPJPE & W-MPJPE & RTE & Jitter \\
\hline
w/o Scale Align. & 472.4 & 1122.2 & 13.1  & 214.4 \\
w/o Human-Depth Align. & 89.3 & 220.6 & \textbf{2.5}  & 217.2  \\
w/o Temporal Blending & \underline{88.1} & \textbf{214.2} & \textbf{2.5}  &
\underline{187.2} \\
\METHOD & \textbf{87.1} & \underline{215.5} & \textbf{2.5}  & \textbf{167.6}  \\
\bottomrule
\end{tabular}
\end{table}

\subsection{Ablation Study} 
\begin{figure}[!t]                                                                                   
      \centering                                                                  
      \begin{subfigure}[t]{0.55\textwidth}
          \centering
          \resizebox{\textwidth}{!}{
          \begin{tabular}{M{0.22\textwidth} M{0.22\textwidth} M{0.22\textwidth} M{0.22\textwidth}}
          \scriptsize\makecell{Reference \\ Image} & \scriptsize\makecell{w/o \\
  Scale \\ Alignment} & \scriptsize\makecell{w/o \\ Human-Depth \\ Alignment} &
  \scriptsize\METHOD \\ [1ex]

          \includegraphics[width=\linewidth]{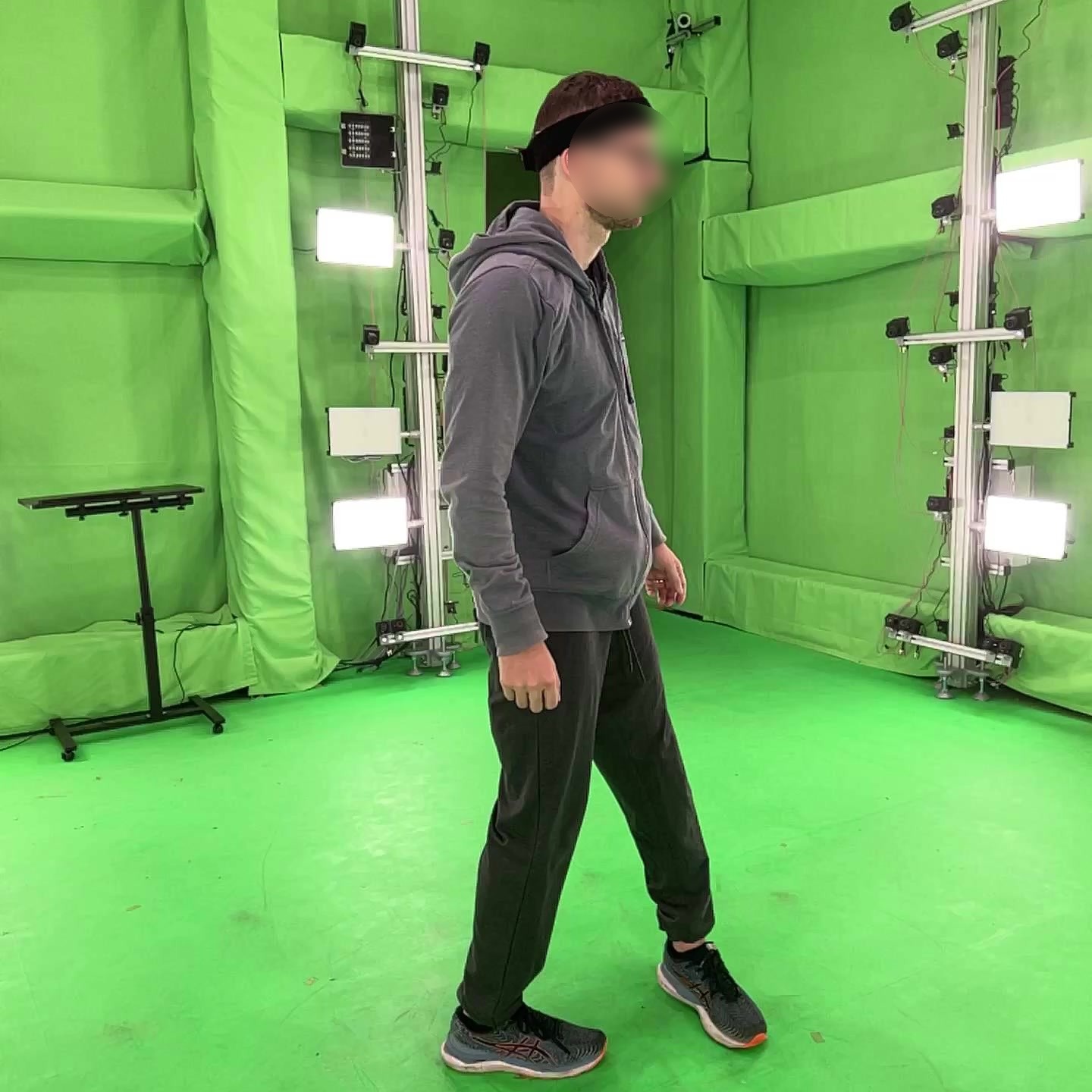} &
          \includegraphics[width=\linewidth]{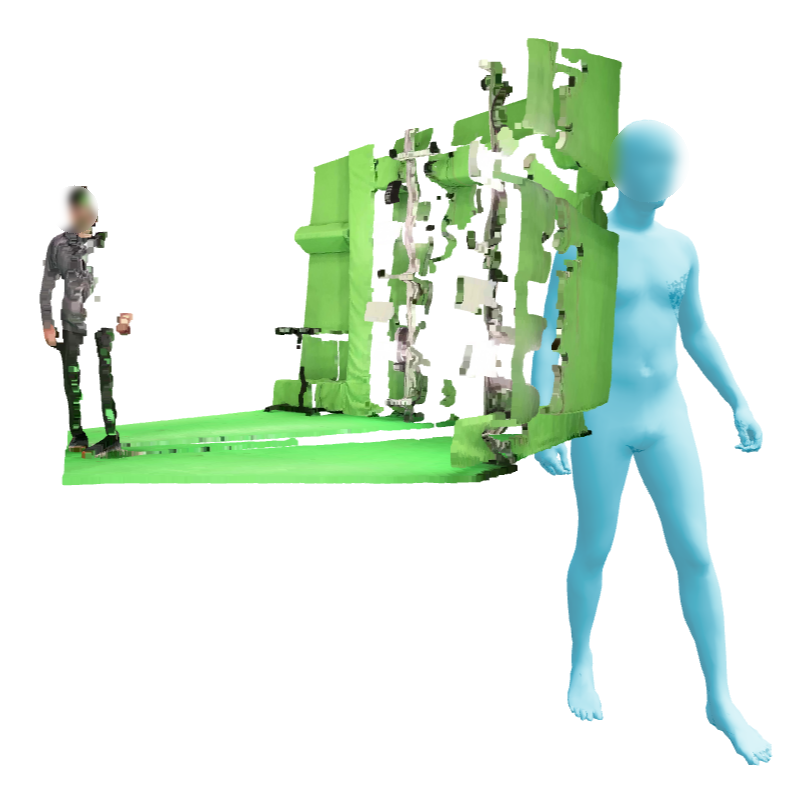} &
          \includegraphics[width=\linewidth]{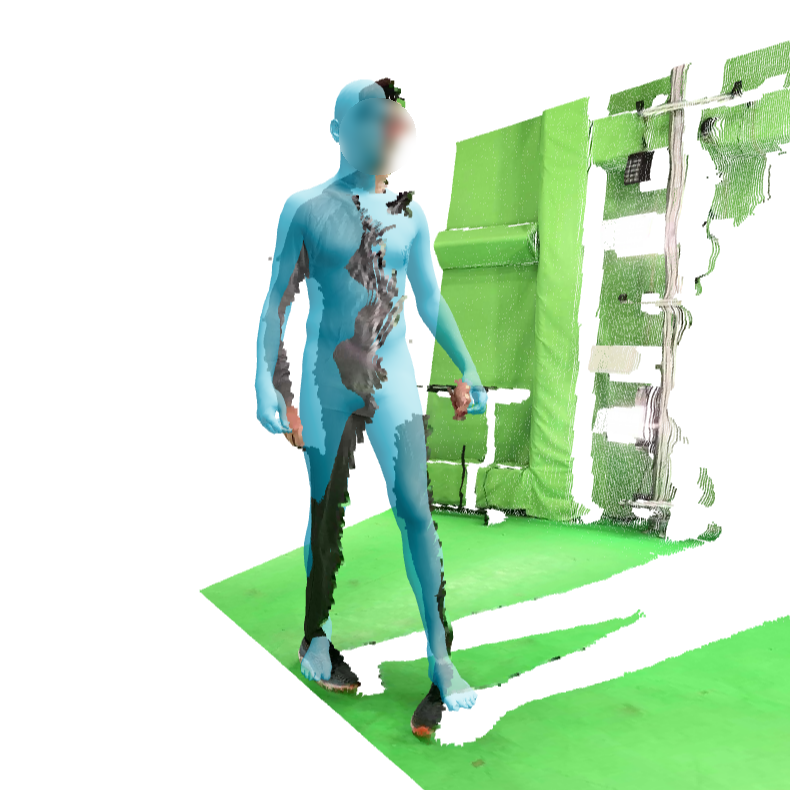} &
          \includegraphics[width=\linewidth]{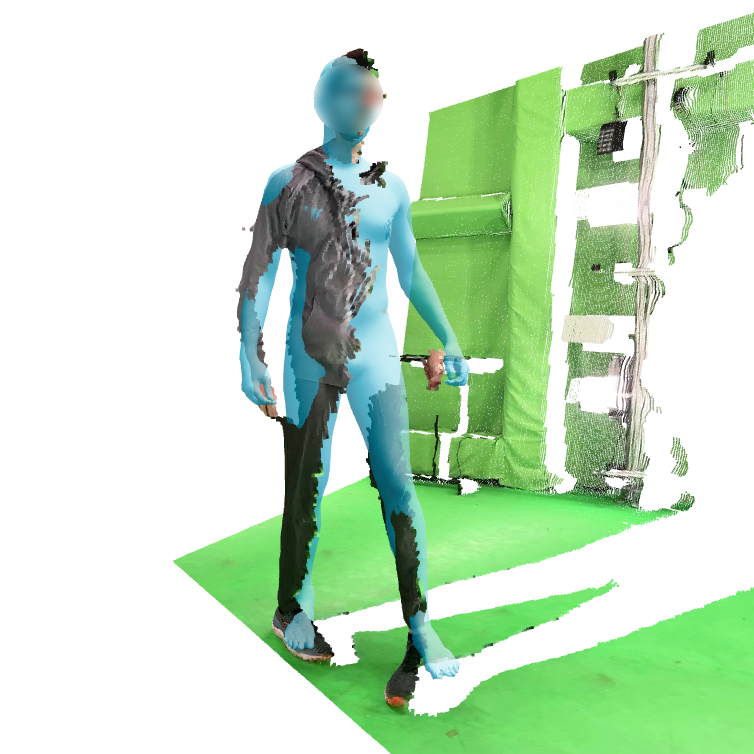} \\ [2ex]

          \includegraphics[width=\linewidth]{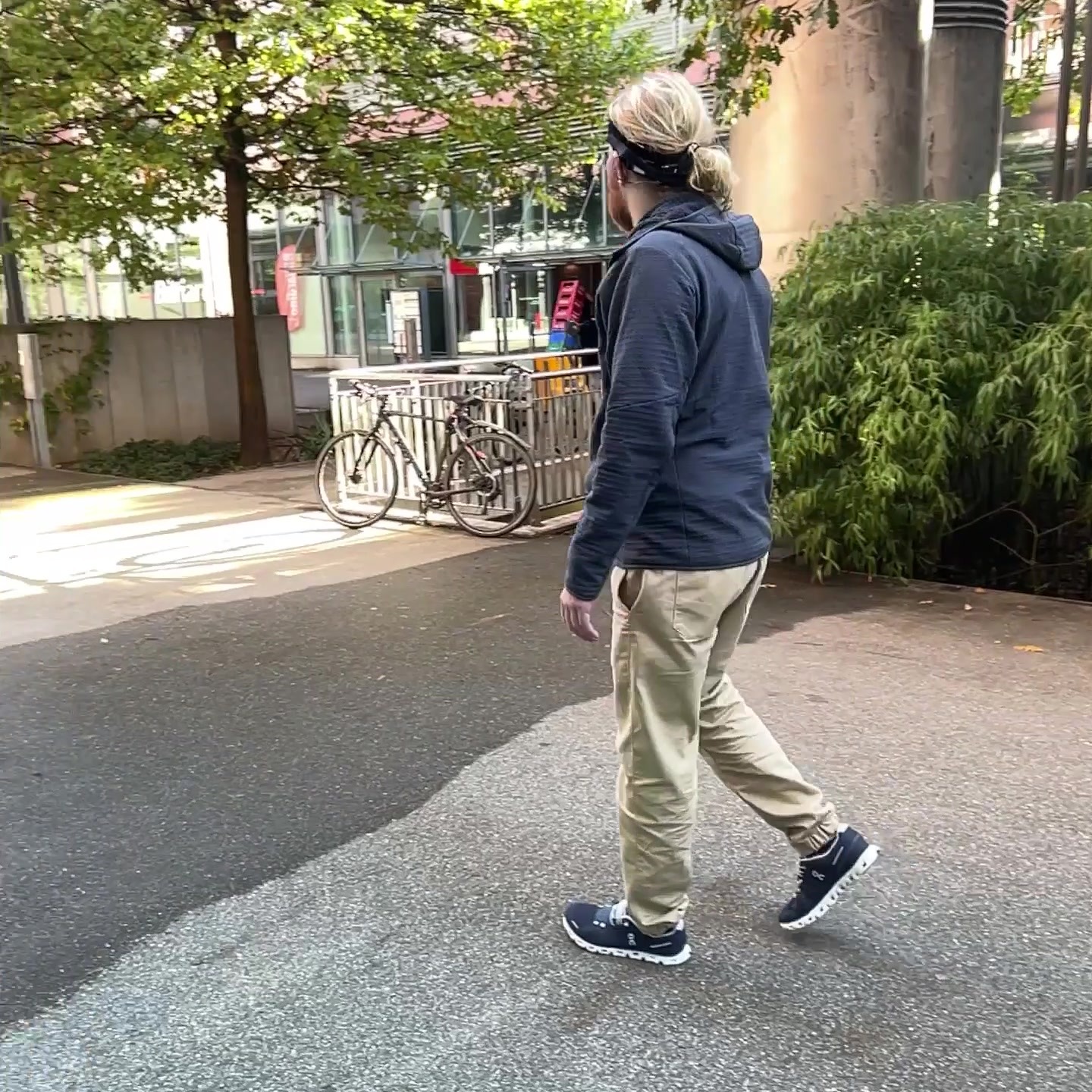} &
          \includegraphics[width=\linewidth]{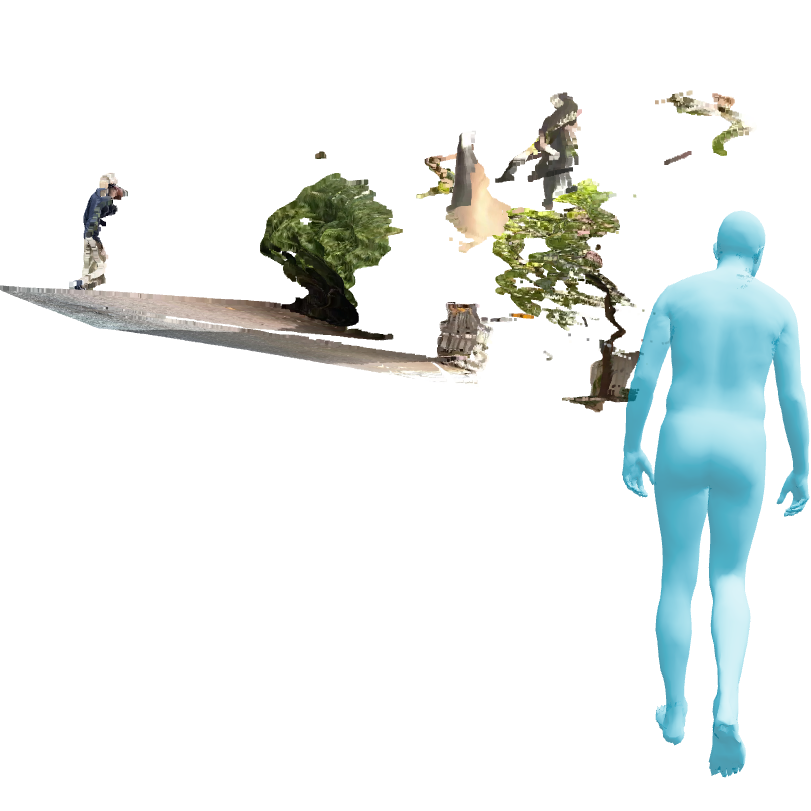} &
          \includegraphics[width=\linewidth]{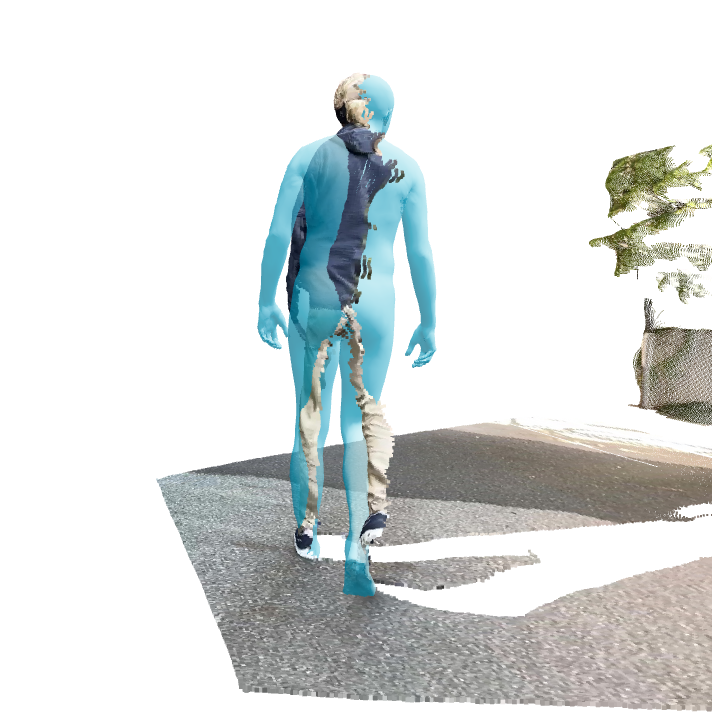} &
          \includegraphics[width=\linewidth]{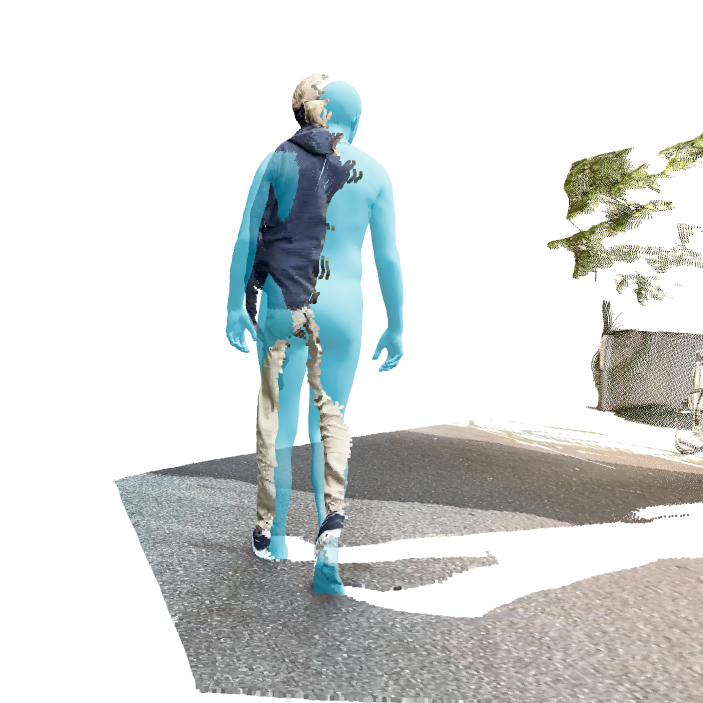} \\ [2ex]

          \includegraphics[width=\linewidth]{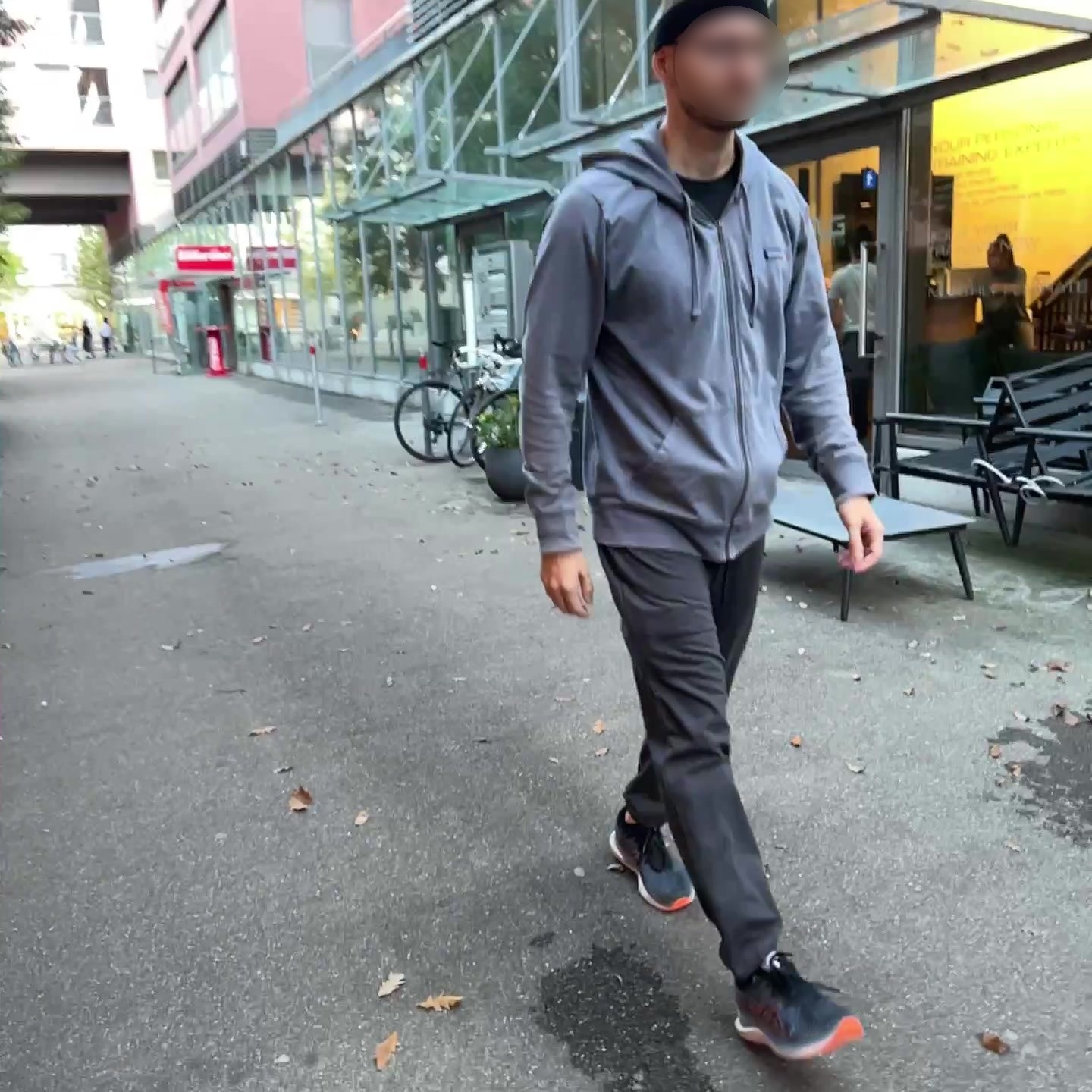} &
          \includegraphics[width=\linewidth]{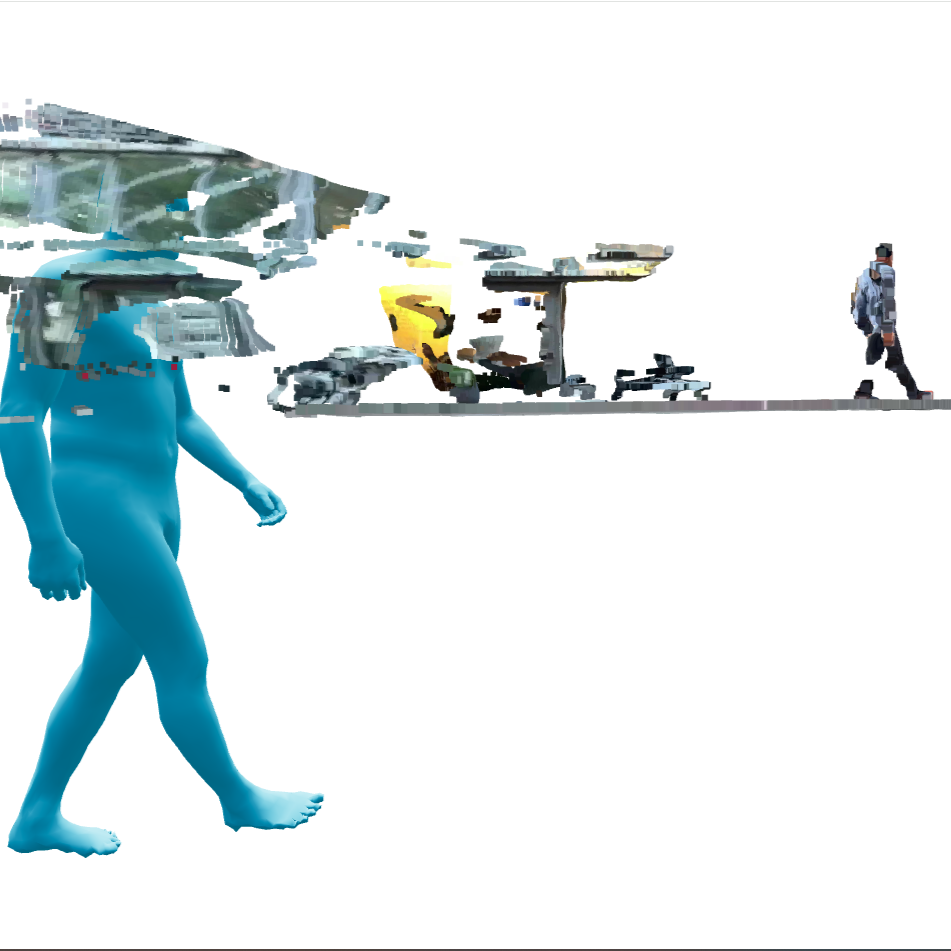} &
          \includegraphics[width=\linewidth]{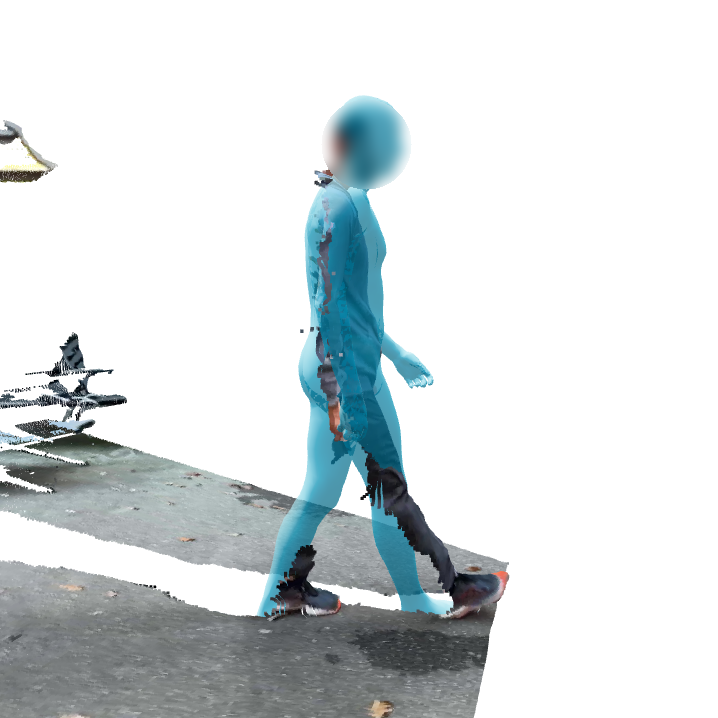} &
          \includegraphics[width=\linewidth]{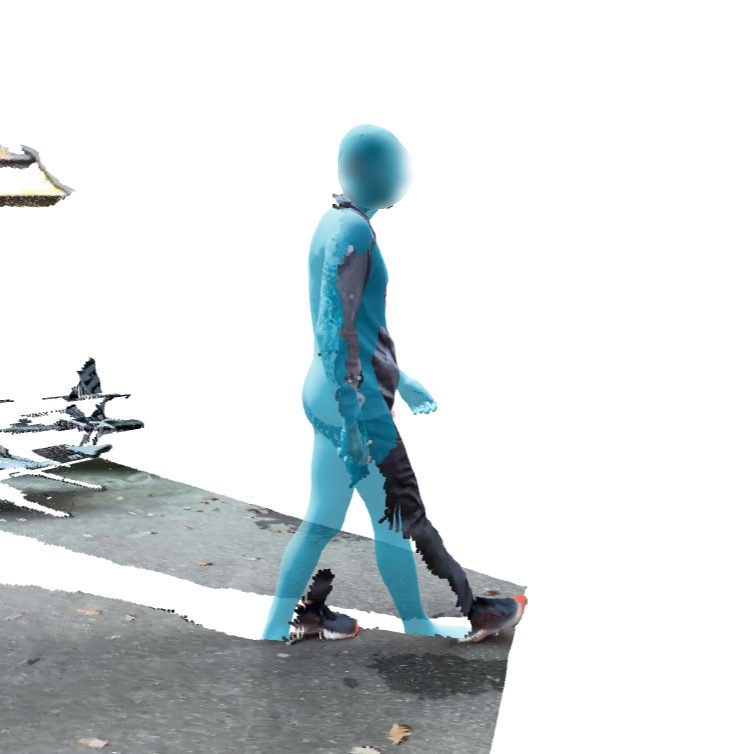} \\
          \end{tabular}
          }
          \caption{Scale and Human-Depth Alignment}
          \label{fig:ablation_align}
      \end{subfigure}
      \hfill
      \begin{subfigure}[t]{0.43\textwidth}
          \centering
          \resizebox{\textwidth}{!}{
          \begin{tabular}{M{0.28\textwidth} M{0.28\textwidth} M{0.28\textwidth}}
          \scriptsize\makecell{Reference \\ Image} & \scriptsize\makecell{w/o \\
  Temporal \\ Blending} & \scriptsize\METHOD \\ [1ex]

          \includegraphics[width=\linewidth]{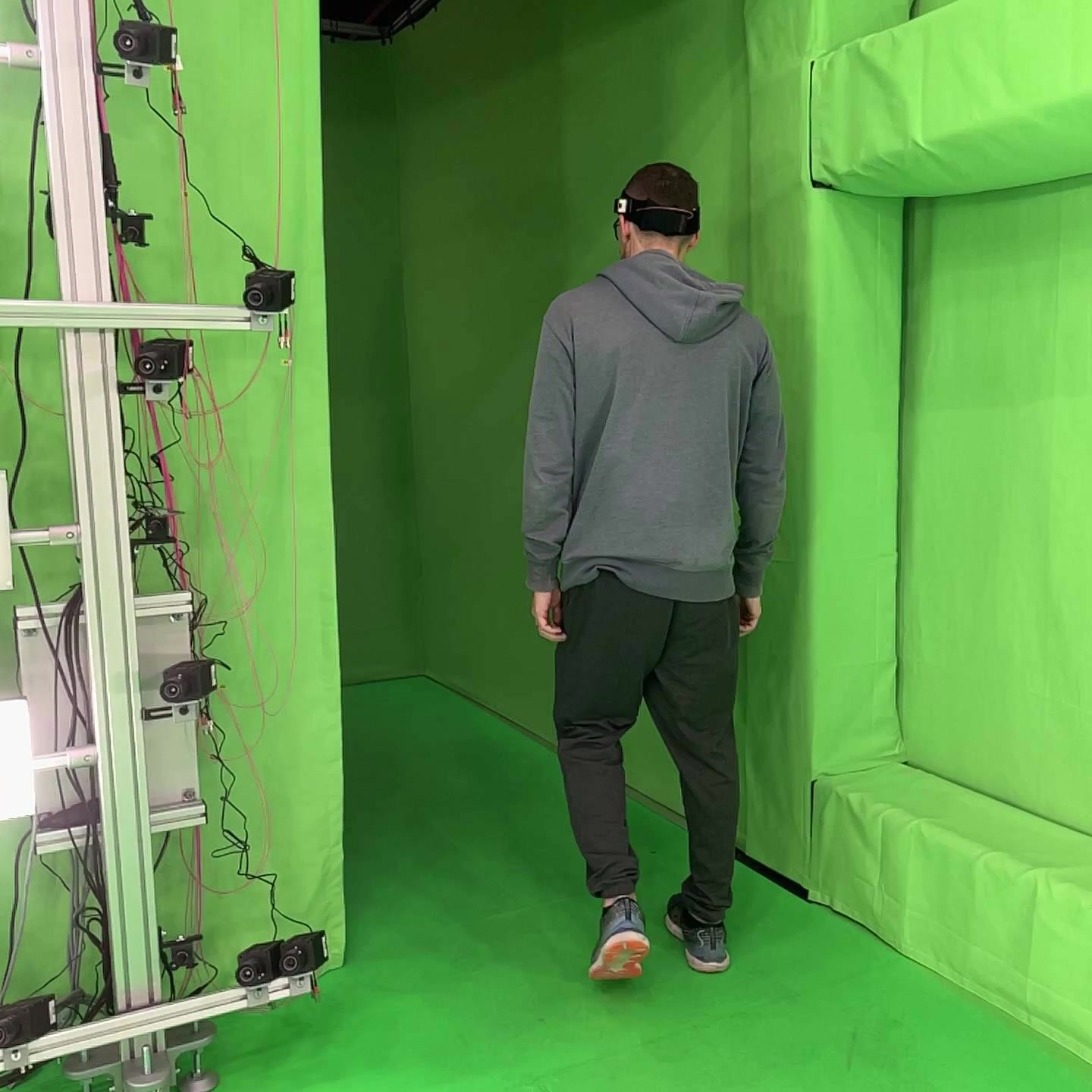} &
          \includegraphics[width=\linewidth]{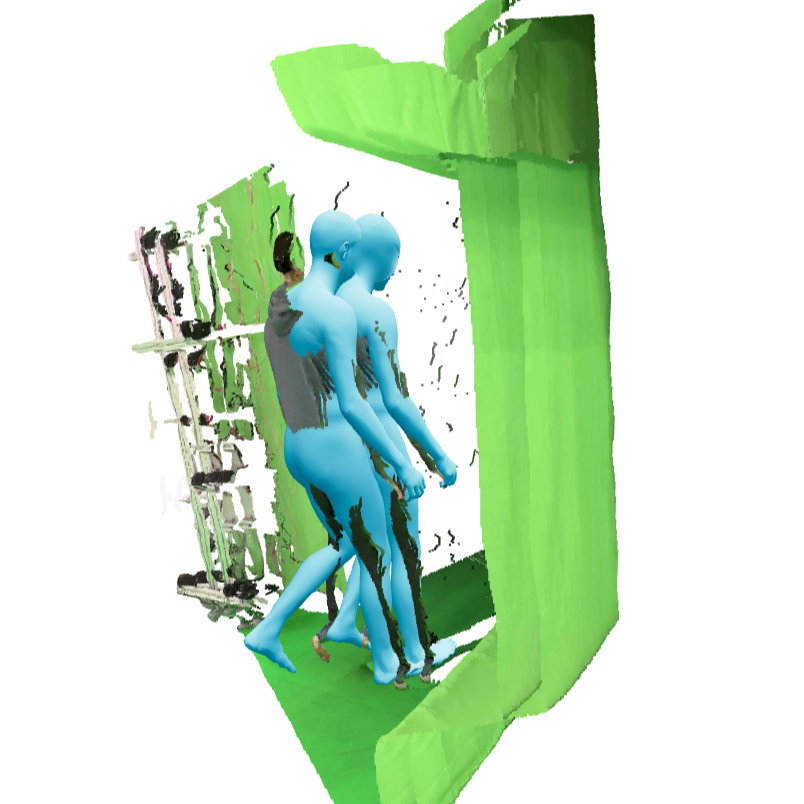} &
          \includegraphics[width=\linewidth]{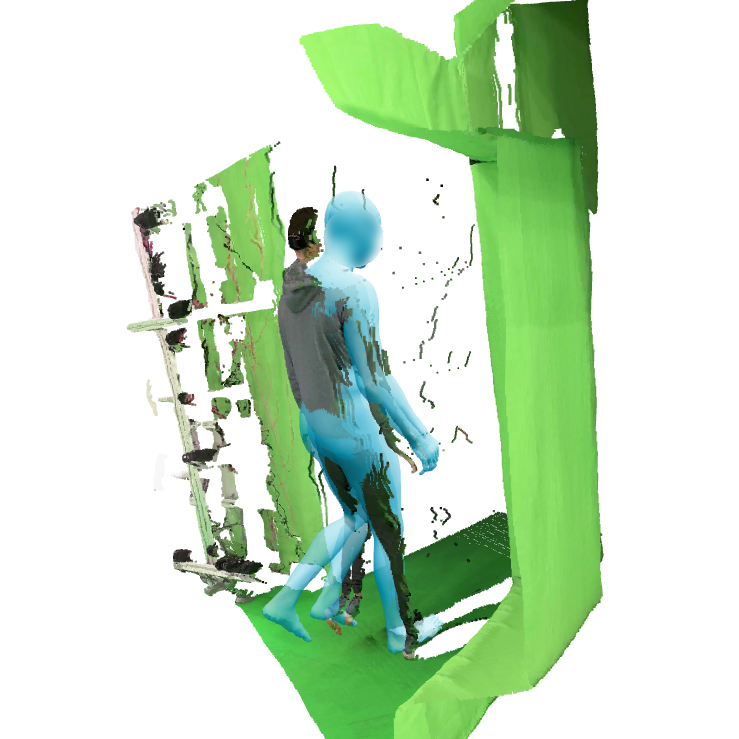} \\ [2ex]

          \includegraphics[width=\linewidth]{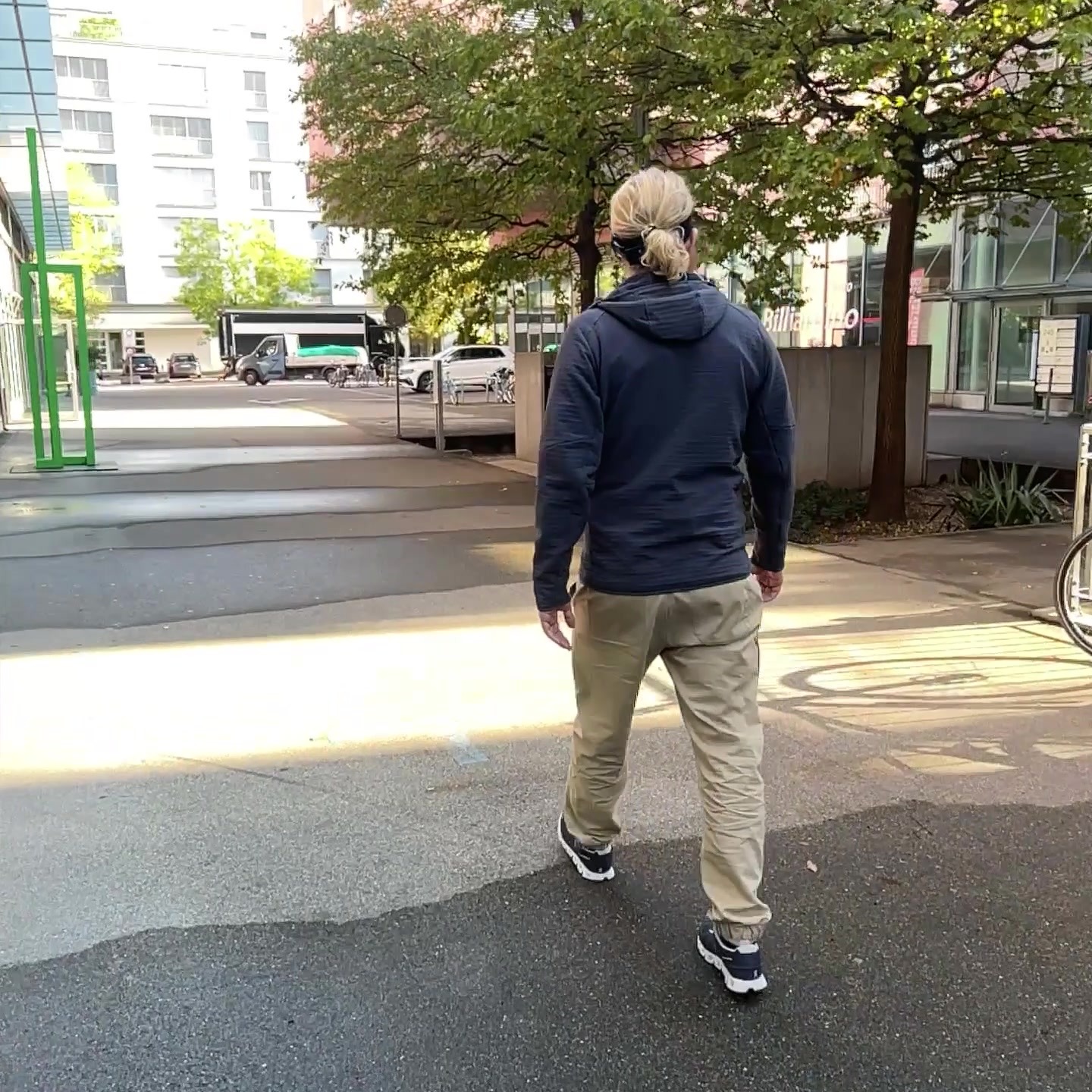} &
          \includegraphics[width=\linewidth]{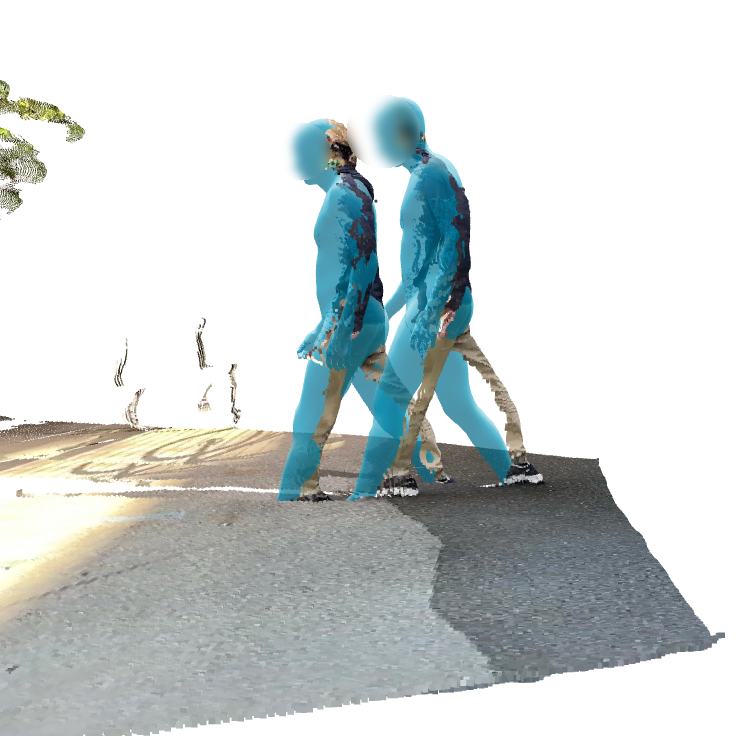} &
          \includegraphics[width=\linewidth]{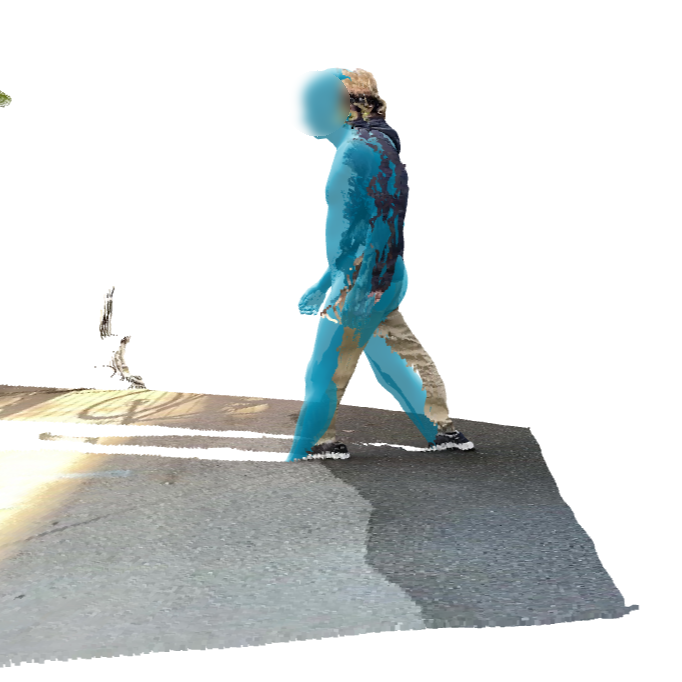} \\ [2ex]

          \includegraphics[width=\linewidth]{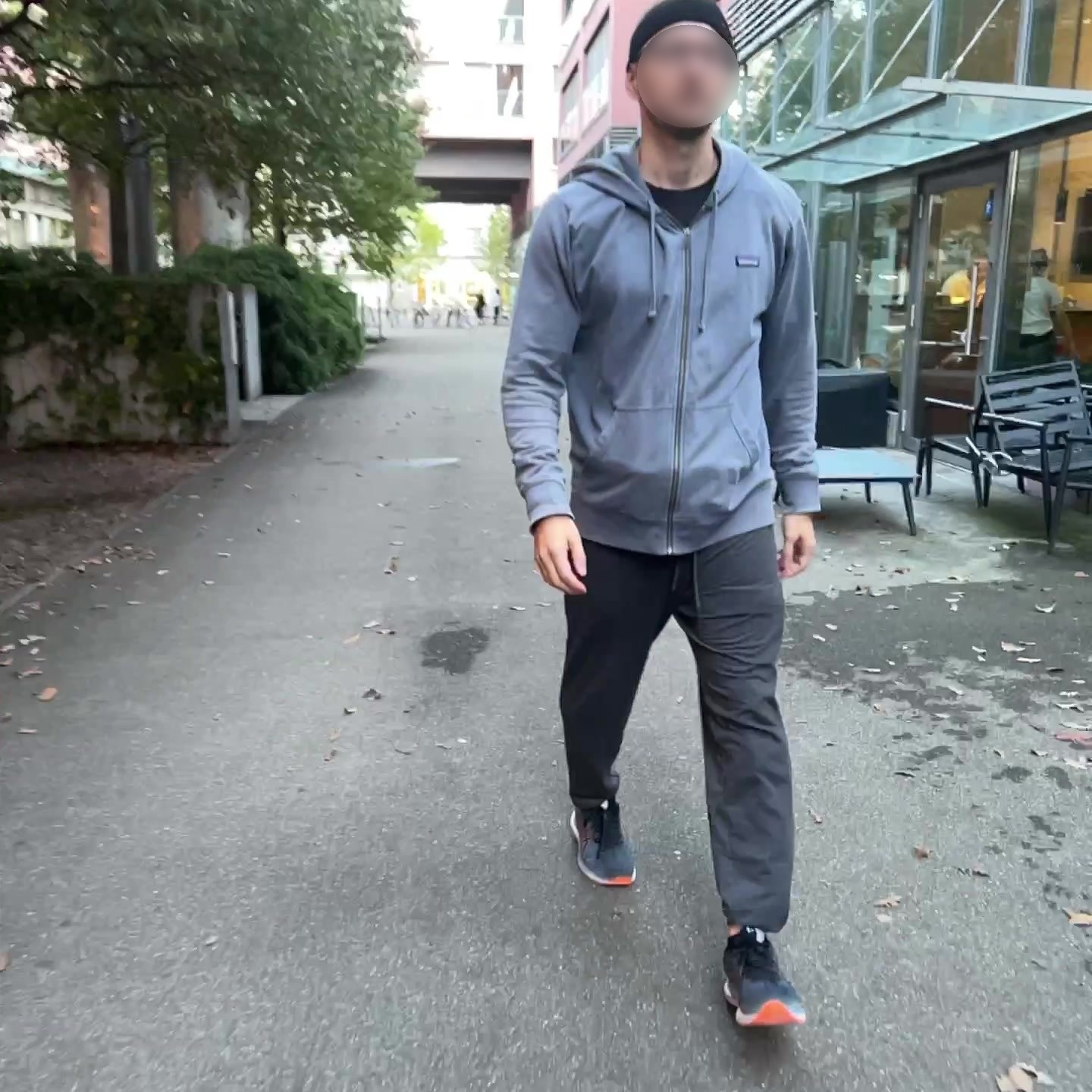} &
          \includegraphics[width=\linewidth]{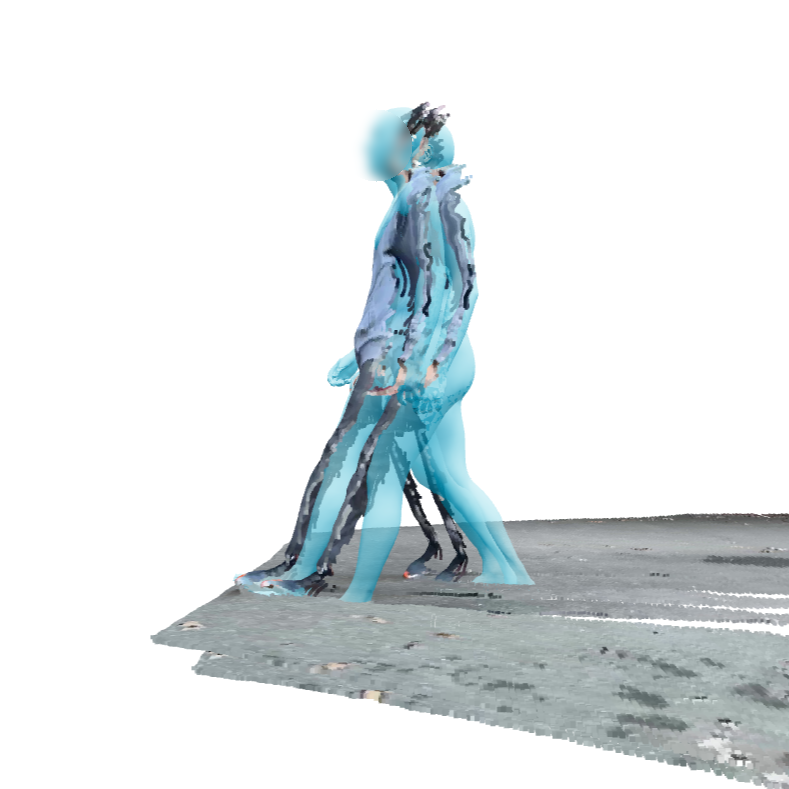} &
          \includegraphics[width=\linewidth]{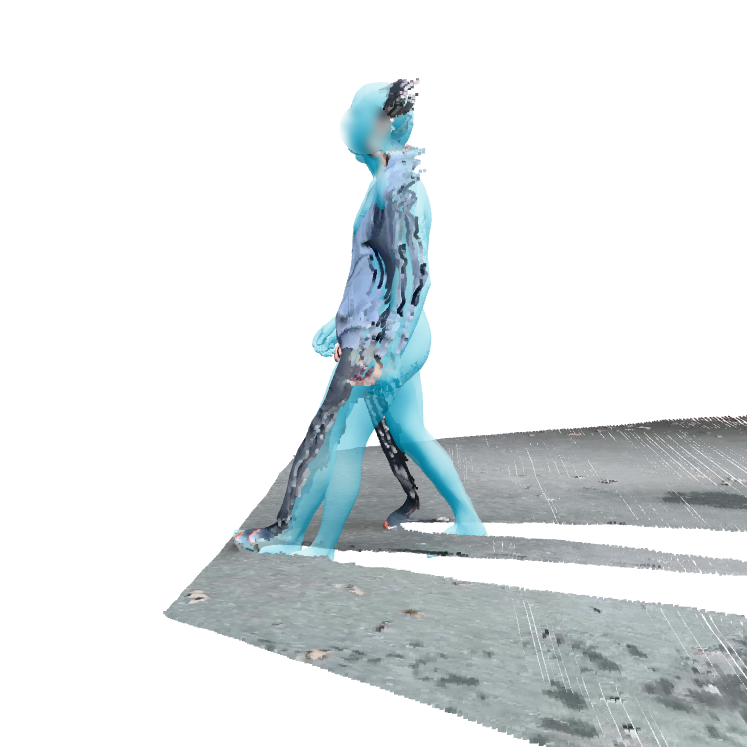} \\
          \end{tabular}
          }
          \caption{Temporal Blending}
          \label{fig:ablation_blending}
      \end{subfigure}
      \caption{\textbf{Ablation Study.} Qualitative ablations of the main components of our Temporal Alignment. (a) Scale Alignment establishes a metric relationship between the scene and human mesh, while Human-Depth Alignment improves local grounding between the mesh and reconstructed scene. (b) Temporal Blending reduces discontinuities across sliding-window boundaries, shown using reconstructions of consecutive frames around a window transition. Each row shows a different video sequence with the reference image, ablated variants, and our full method (\METHOD).}
      \label{fig:ablation}
  \end{figure}

We conduct an ablation study to evaluate the contribution of each component in our Temporal Alignment pipeline. Specifically, we assess the impact of removing Scale Alignment, Temporal Blending, and Human-Depth Alignment. Quantitative results are reported in Table~\ref{tab:ablation}, with qualitative comparisons shown in Fig.~\ref{fig:ablation_align}, Fig.~\ref{fig:ablation_blending}, and the supplementary videos.

First, Scale Alignment is a fundamental requirement for our reconstruction. Without this step (Fig.~\ref{fig:ablation_align}), no consistent metric relationship exists between the scene geometry and the human mesh, leading to significant degradation in global accuracy.
While the removal of Human-Depth Alignment and Temporal Blending yields comparable results in terms of our primary evaluation metrics (WA-MPJPE, W-MPJPE, and RTE), their absence introduces significant qualitative inconsistencies. Specifically, excluding Human-Depth Alignment results in spatial misalignment with the reconstructed scene (Fig.~\ref{fig:ablation_align}), while omitting Temporal Blending leads to temporal artifacts between consecutive frames (Fig.~\ref{fig:ablation_blending}). This impact is quantitatively reflected in the jitter evaluation.

\subsection{Implementation details}
We freeze all weights of the \SpaTrack baseline during training to preserve its pre-trained spatial representations. The model is optimized using Adam with a learning rate of $1 \times 10^{-4}$ and a batch size of 2, sampling 24 frames per sequence at each iteration. Training runs for 150 epochs on 2 NVIDIA A100 GPUs, while evaluation is performed on a single GPU. The loss weights are set to $\lambda_{\text{BCE}}=10$, $\lambda_{\Delta}=1$, $\lambda_{\text{rot}}=0.1$,  $\lambda_{\beta}=1$, $\lambda_{t}=1$, $\lambda_{d}=1$, $\lambda_{J}^{\text{3D}}=100$,  $\lambda_{V}^{\text{3D}}=100$, $\lambda_{J}^{\text{2D}}=1$, $\lambda_{V}^{\text{2D}}=1$. 
At inference, we process sequences with a sliding window of 32 frames and a 7-frame overlap. We also reduce the number of \SpaTrack iterations from 4 to 2, which significantly decreases runtime while maintaining the accuracy of the reconstructed camera trajectories.

\section{Conclusion}
We have presented \METHOD, a unified framework for recovering global human body meshes within dense 3D scene reconstructions from monocular video. Our key insight is that repurposing the rich spatiotemporal representations of a pre-trained video tracking backbone provides a powerful geometric substrate for joint human-scene understanding. By extending a frozen SpatialTrackerV2 with a learned Human-Specific Encoder, our method inherits dense 4D priors that naturally couple dynamic foreground and static background, enabling scene-grounded human mesh recovery without requiring separate SfM or SLAM pipelines.

Our sliding-window design with test-time Temporal Alignment bridges the gap between the accuracy of optimization-based methods and the efficiency of online systems. Extensive experiments on EMDB-2 and RICH demonstrate that \METHOD achieves state-of-the-art global human motion estimation, with notably lower temporal jitter than Human3R, all while operating at a lower input resolution and comparable frame rate.

\METHOD's main limitation is the resolution of our pipeline, currently constrained by the SpatialTrackerV2 backbone to 518 pixels, which limits local pose accuracy compared to methods operating at higher resolutions. Addressing this constraint through high-resolution feature infusion into the human-specific encoder is a promising direction for future work.

Our Temporal Alignment also depends on reliable overlap between adjacent windows and valid human-scene depth correspondences. Heavy occlusion, fast motion, or noisy depth estimates of the human body can make the alignment unstable, leading to residual window-boundary artifacts or imperfect human-scene grounding. Improving the alignment with uncertainty estimates is an important direction for future work.


\section*{Acknowledgements}
Research at the Weizmann Institute was partially supported by the MBZUAI-WIS Joint Program for Artificial Intelligence Research, by Minerva, by the Israeli Council for Higher Education (CHE) via the Weizmann Data Science Research Center, and by research grants from the Estates of Tully and Michele Plesser and the Anita James Rosen and Harry Schutzman Foundations.


%
%
\bibliographystyle{splncs04}
\bibliography{main}

@String(IJCV  = {Int. J. Comput. Vis.})

@String(CVPR  = {IEEE Conf. Comput. Vis. Pattern Recog.})

@String(ICCV  = {Int. Conf. Comput. Vis.})

@String(ECCV  = {Eur. Conf. Comput. Vis.})

@String(NeurIPS = {Adv. Neural Inform. Process. Syst.})

@String(ICLR  = {Int. Conf. Learn. Represent.})

@String(TOG   = {ACM Trans. Graph.})

@String(IJCV  = {IJCV})

@String(CVPR  = {CVPR})

@String(ICCV  = {ICCV})

@String(ECCV  = {ECCV})

@String(NeurIPS = {NeurIPS})

@String(ICLR  = {ICLR})

@String(TOG   = {ACM TOG})

@String(THREEDV = {3DV})

@article{xiao2025spatialtrackerv2,
  title={Spatialtrackerv2: 3d point tracking made easy},
  author={Xiao, Yuxi and Wang, Jianyuan and Xue, Nan and Karaev, Nikita and Makarov, Yuri and Kang, Bingyi and Zhu, Xing and Bao, Hujun and Shen, Yujun and Zhou, Xiaowei},
  journal={arXiv preprint arXiv:2507.12462},
  year={2025}
}

@inproceedings{baradel2024multi,
  title={Multi-hmr: Multi-person whole-body human mesh recovery in a single shot},
  author={Baradel, Fabien and Armando, Matthieu and Galaaoui, Salma and Br{\'e}gier, Romain and Weinzaepfel, Philippe and Rogez, Gr{\'e}gory and Lucas, Thomas},
  booktitle={European Conference on Computer Vision},
  pages={202--218},
  year={2024},
  organization={Springer}
}

@article{liu2025josh,
  title   = {Joint Optimization for 4D Human-Scene Reconstruction in the Wild},
  author  = {Liu, Zhizheng and Lin, Joe and Wu, Wayne and Zhou, Bolei},
  journal = {arXiv preprint arXiv:2501.02158},
  year    = {2025}
}

@inproceedings{wang2025vggt,
  title     = {VGGT: Visual Geometry Grounded Transformer},
  author    = {Wang, Jianyuan and Chen, Minghao and Karaev, Nikita and Vedaldi, Andrea and Rupprecht, Christian and Novotny, David},
  booktitle = {Proceedings of the IEEE/CVF Conference on Computer Vision and Pattern Recognition (CVPR)},
  year      = {2025}
}

@inproceedings{wang2025cut3r,
  title        = {{CUT3R}: Continuous 3D Perception Model with Persistent State},
  author       = {Wang, Qianqian and Zhang, Yifei and Holynski, Aleksander and Efros, Alexei A. and Kanazawa, Angjoo},
  booktitle    = CVPR,
  year         = {2025}
}

@inproceedings{wang2024dust3r,
  title     = {DUSt3R: Geometric 3D Vision Made Easy},
  author    = {Wang, Shuzhe and Leroy, Vincent and Cabon, Yohann and Chidlovskii, Boris and Revaud, Jerome},
  booktitle = {Proceedings of the IEEE/CVF Conference on Computer Vision and Pattern Recognition (CVPR)},
  year      = {2024}
}

@inproceedings{black2023bedlam,
  title     = {BEDLAM: A Synthetic Dataset of Bodies Exhibiting Detailed Lifelike Animated Motion},
  author    = {Black, Michael J. and Patel, Priyanka and Tesch, Joachim and Yang, Jinlong},
  booktitle = {Proceedings of the IEEE/CVF Conference on Computer Vision and Pattern Recognition (CVPR)},
  pages     = {8726--8737},
  year      = {2023}
}

@inproceedings{pavlakos2019smplx,
  title     = {Expressive Body Capture: 3D Hands, Face, and Body from a Single Image},
  author    = {Pavlakos, Georgios and Choutas, Vasileios and Ghorbani, Nima and Bolkart, Timo and Osman, Ahmed A. and Tzionas, Dimitrios and Black, Michael J.},
  booktitle = {Proceedings of the IEEE/CVF Conference on Computer Vision and Pattern Recognition (CVPR)},
  year      = {2019}
}

@article{loper2015smpl,
  title   = {SMPL: A Skinned Multi-Person Linear Model},
  author  = {Loper, Matthew and Mahmood, Naureen and Romero, Javier and Pons-Moll, Gerard and Black, Michael J.},
  journal = {ACM Transactions on Graphics (TOG)},
  volume  = {34},
  number  = {6},
  year    = {2015}
}

@inproceedings{yuan2021glamr,
  title={{GLAMR}: Global Occlusion-Aware Human Mesh Recovery with Dynamic Cameras},
  author={Yuan, Ye and Iqbal, Umar and Molchanov, Pavlo and Kitani, Kris and Kautz, Jan},
  booktitle=CVPR,
  pages={11028--11039},
  year={2022}
}

@article{chen2025human3r,
  title={Human3r: Everyone everywhere all at once},
  author={Chen, Yue and Chen, Xingyu and Xue, Yuxuan and Chen, Anpei and Xiu, Yuliang and Pons-Moll, Gerard},
  journal={arXiv preprint arXiv:2510.06219},
  year={2025}
}

@inproceedings{kaufmann2023emdb,
  title={Emdb: The electromagnetic database of global 3d human pose and shape in the wild},
  author={Kaufmann, Manuel and Song, Jie and Guo, Chen and Shen, Kaiyue and Jiang, Tianjian and Tang, Chengcheng and Z{\'a}rate, Juan Jos{\'e} and Hilliges, Otmar},
  booktitle={Proceedings of the IEEE/CVF International Conference on Computer Vision},
  pages={14632--14643},
  year={2023}
}

@inproceedings{huang2022capturing,
  title={Capturing and inferring dense full-body human-scene contact},
  author={Huang, Chun-Hao P and Yi, Hongwei and H{\"o}schle, Markus and Safroshkin, Matvey and Alexiadis, Tsvetelina and Polikovsky, Senya and Scharstein, Daniel and Black, Michael J},
  booktitle={Proceedings of the IEEE/CVF Conference on Computer Vision and Pattern Recognition},
  pages={13274--13285},
  year={2022}
}

@inproceedings{von2018recovering,
  title={Recovering accurate 3d human pose in the wild using imus and a moving camera},
  author={Von Marcard, Timo and Henschel, Roberto and Black, Michael J and Rosenhahn, Bodo and Pons-Moll, Gerard},
  booktitle={Proceedings of the European conference on computer vision (ECCV)},
  pages={601--617},
  year={2018}
}

@inproceedings{HuMoR,
  title={Humor: 3d human motion model for robust pose estimation},
  author={Rempe, Davis and Birdal, Tolga and Hertzmann, Aaron and Yang, Jimei and Sridhar, Srinath and Guibas, Leonidas J},
  booktitle={Proceedings of the IEEE/CVF international conference on computer vision},
  pages={11488--11499},
  year={2021}
}

@inproceedings{D&D,
  title={D \&d: Learning human dynamics from dynamic camera},
  author={Li, Jiefeng and Bian, Siyuan and Xu, Chao and Liu, Gang and Yu, Gang and Lu, Cewu},
  booktitle={European Conference on Computer Vision},
  pages={479--496},
  year={2022},
  organization={Springer}
}

@inproceedings{PACE,
  title={PACE: Human and Camera Motion Estimation from in-the-wild Videos},
  author={Kocabas, Muhammed and Yuan, Ye and Molchanov, Pavlo and Guo, Yunrong and Black, Michael J and Hilliges, Otmar and Kautz, Jan and Iqbal, Umar},
  booktitle={2024 International Conference on 3D Vision (3DV)},
  pages={397--408},
  year={2024},
  organization={IEEE}
}

@inproceedings{SLAHMR,
  title={Decoupling human and camera motion from videos in the wild},
  author={Ye, Vickie and Pavlakos, Georgios and Malik, Jitendra and Kanazawa, Angjoo},
  booktitle=CVPR,
  year={2023}
}

@inproceedings{COIN,
  title={Coin: Control-inpainting diffusion prior for human and camera motion estimation},
  author={Li, Jiefeng and Yuan, Ye and Rempe, Davis and Zhang, Haotian and Molchanov, Pavlo and Lu, Cewu and Kautz, Jan and Iqbal, Umar},
  booktitle=ECCV,
  year={2024}
}

@inproceedings{GVHMR,
  title={World-grounded human motion recovery via gravity-view coordinates},
  author={Shen, Zehong and Pi, Huaijin and Xia, Yan and Cen, Zhi and Peng, Sida and Hu, Zechen and Bao, Hujun and Hu, Ruizhen and Zhou, Xiaowei},
  booktitle={SIGGRAPH Asia},
  year={2024}
}

@inproceedings{TRAM,
  title={TRAM: Global Trajectory and Motion of 3D Humans from in-the-wild Videos},
  author={Wang, Yufu and Wang, Ziyun and Liu, Lingjie and Daniilidis, Kostas},
  booktitle=ECCV,
  year={2024}
}

@inproceedings{SynCHMR,
  title={Synergistic global-space camera and human reconstruction from videos},
  author={Zhao, Yizhou and Wang, Tuanfeng Yang and Raj, Bhiksha and Xu, Min and Yang, Jimei and Huang, Chun-Hao Paul},
  booktitle={Proceedings of the IEEE/CVF Conference on Computer Vision and Pattern Recognition},
  pages={1216--1226},
  year={2024}
}

@inproceedings{TRACE,
  title={Trace: 5d temporal regression of avatars with dynamic cameras in 3d environments},
  author={Sun, Yu and Bao, Qian and Liu, Wu and Mei, Tao and Black, Michael J},
  booktitle=CVPR,
  year={2023}
}

@inproceedings{WHAM,
  title={Wham: Reconstructing world-grounded humans with accurate 3d motion},
  author={Shin, Soyong and Kim, Juyong and Halilaj, Eni and Black, Michael J},
  booktitle=CVPR,
  year={2024}
}

@inproceedings{CLIFF,
  title={Cliff: Carrying location information in full frames into human pose and shape estimation},
  author={Li, Zhihao and Liu, Jianzhuang and Zhang, Zhensong and Xu, Songcen and Yan, Youliang},
  booktitle=ECCV,
  year={2022}
}

@inproceedings{HMR,
  title={End-to-end recovery of human shape and pose},
  author={Kanazawa, Angjoo and Black, Michael J and Jacobs, David W and Malik, Jitendra},
  booktitle={Proceedings of the IEEE conference on computer vision and pattern recognition},
  pages={7122--7131},
  year={2018}
}

@inproceedings{HMR2,
  title={Humans in 4d: Reconstructing and tracking humans with transformers},
  author={Goel, Shubham and Pavlakos, Georgios and Rajasegaran, Jathushan and Kanazawa, Angjoo and Malik, Jitendra},
  booktitle=ICCV,
  year={2023}
}

@inproceedings{TokenHMR,
  title={Tokenhmr: Advancing human mesh recovery with a tokenized pose representation},
  author={Dwivedi, Sai Kumar and Sun, Yu and Patel, Priyanka and Feng, Yao and Black, Michael J},
  booktitle=CVPR,
  year={2024}
}

@inproceedings{CameraHMR,
  title={Camerahmr: Aligning people with perspective},
  author={Patel, Priyanka and Black, Michael J},
  booktitle=THREEDV,
  year={2025}
}

@inproceedings{BEV,
  title={Putting people in their place: Monocular regression of 3d people in depth},
  author={Sun, Yu and Liu, Wu and Bao, Qian and Fu, Yili and Mei, Tao and Black, Michael J},
  booktitle=CVPR,
  year={2022}
}

@article{hamst3r,
  title={HAMSt3R: Human-Aware Multi-view Stereo 3D Reconstruction},
  author={Rojas, Sara and Armando, Matthieu and Ghamen, Bernard and Weinzaepfel, Philippe and Leroy, Vincent and Rogez, Gregory},
  journal={arXiv preprint arXiv:2508.16433},
  year={2025}
}

@article{humancalib,
  title={Humans as a Calibration Pattern: Dynamic 3D Scene Reconstruction from Unsynchronized and Uncalibrated Videos},
  author={Choi, Changwoon and Kim, Jeongjun and Cha, Geonho and Kim, Minkwan and Wee, Dongyoon and Kim, Young Min},
  journal={arXiv preprint arXiv:2412.19089},
  year={2024}
}

@inproceedings{hsfm,
  title={Reconstructing people, places, and cameras},
  author={M{\"u}ller, Lea and Choi, Hongsuk and Zhang, Anthony and Yi, Brent and Malik, Jitendra and Kanazawa, Angjoo},
  booktitle={Proceedings of the Computer Vision and Pattern Recognition Conference},
  pages={21948--21958},
  year={2025}
}

@inproceedings{DEVA,
  title={Tracking anything with decoupled video segmentation},
  author={Cheng, Ho Kei and Oh, Seoung Wug and Price, Brian and Schwing, Alexander and Lee, Joon-Young},
  booktitle={Proceedings of the IEEE/CVF International Conference on Computer Vision},
  pages={1316--1326},
  year={2023}
}

@article{SAM2,
  title={Sam 2: Segment anything in images and videos},
  author={Ravi, Nikhila and Gabeur, Valentin and Hu, Yuan-Ting and Hu, Ronghang and Ryali, Chaitanya and Ma, Tengyu and Khedr, Haitham and R{\"a}dle, Roman and Rolland, Chloe and Gustafson, Laura and others},
  journal={arXiv preprint arXiv:2408.00714},
  year={2024}
}

@inproceedings{vpt,
  title={Visual prompt tuning},
  author={Jia, Menglin and Tang, Luming and Chen, Bor-Chun and Cardie, Claire and Belongie, Serge and Hariharan, Bharath and Lim, Ser-Nam},
  booktitle={European conference on computer vision},
  pages={709--727},
  year={2022},
  organization={Springer}
}

@inproceedings{mast3r,
  author={Vincent Leroy and Yohann Cabon and Jerome Revaud},
  title={Grounding Image Matching in 3D with {MASt3R}},
  booktitle=ECCV,
  year={2024}
}

@inproceedings{monst3r,
  author={Junyi Zhang and Charles Herrmann and Junhwa Hur and Varun Jampani and Trevor Darrell and Forrester Cole and Deqing Sun and Ming-Hsuan Yang},
  title={{MonST3R:} A Simple Approach for Estimating Geometry in the Presence of Motion},
  booktitle=ICLR,
  year={2025}
}

@inproceedings{EMDB,
  title={Emdb: The electromagnetic database of global 3d human pose and shape in the wild},
  author={Kaufmann, Manuel and Song, Jie and Guo, Chen and Shen, Kaiyue and Jiang, Tianjian and Tang, Chengcheng and Z{\'a}rate, Juan Jos{\'e} and Hilliges, Otmar},
  booktitle={Proceedings of the IEEE/CVF International Conference on Computer Vision},
  pages={14632--14643},
  year={2023}
}

@inproceedings{3DPW,
  title={Recovering accurate 3d human pose in the wild using imus and a moving camera},
  author={Von Marcard, Timo and Henschel, Roberto and Black, Michael J and Rosenhahn, Bodo and Pons-Moll, Gerard},
  booktitle={Proceedings of the European conference on computer vision (ECCV)},
  pages={601--617},
  year={2018}
}

@inproceedings{RICH,
  title={Resolving 3D human pose ambiguities with 3D scene constraints},
  author={Hassan, Mohamed and Choutas, Vasileios and Tzionas, Dimitrios and Black, Michael J},
  booktitle={Proceedings of the IEEE/CVF international conference on computer vision},
  pages={2282--2292},
  year={2019}
}

@inproceedings{BEDLAM,
  title={Bedlam: A synthetic dataset of bodies exhibiting detailed lifelike animated motion},
  author={Black, Michael J and Patel, Priyanka and Tesch, Joachim and Yang, Jinlong},
  booktitle={Proceedings of the IEEE/CVF Conference on Computer Vision and Pattern Recognition},
  pages={8726--8737},
  year={2023}
}

@inproceedings{SMPLX,
  title={Expressive body capture: 3d hands, face, and body from a single image},
  author={Pavlakos, Georgios and Choutas, Vasileios and Ghorbani, Nima and Bolkart, Timo and Osman, Ahmed AA and Tzionas, Dimitrios and Black, Michael J},
  booktitle={Proceedings of the IEEE/CVF conference on computer vision and pattern recognition},
  pages={10975--10985},
  year={2019}
}

@inproceedings{keepitSMPL,
  title={Keep it SMPL: Automatic estimation of 3D human pose and shape from a single image},
  author={Bogo, Federica and Kanazawa, Angjoo and Lassner, Christoph and Gehler, Peter and Romero, Javier and Black, Michael J},
  booktitle={European conference on computer vision},
  pages={561--578},
  year={2016},
  organization={Springer}
}

@inproceedings{vibe,
  title={Vibe: Video inference for human body pose and shape estimation},
  author={Kocabas, Muhammed and Athanasiou, Nikos and Black, Michael J},
  booktitle={Proceedings of the IEEE/CVF conference on computer vision and pattern recognition},
  pages={5253--5263},
  year={2020}
}

@inproceedings{pymaf,
  title={Pymaf: 3d human pose and shape regression with pyramidal mesh alignment feedback loop},
  author={Zhang, Hongwen and Tian, Yating and Zhou, Xinchi and Ouyang, Wanli and Liu, Yebin and Wang, Limin and Sun, Zhenan},
  booktitle={Proceedings of the IEEE/CVF international conference on computer vision},
  pages={11446--11456},
  year={2021}
}

@inproceedings{SPIN,
  title={Learning to reconstruct 3D human pose and shape via model-fitting in the loop},
  author={Kolotouros, Nikos and Pavlakos, Georgios and Black, Michael J and Daniilidis, Kostas},
  booktitle={Proceedings of the IEEE/CVF international conference on computer vision},
  pages={2252--2261},
  year={2019}
}

@inproceedings{ROMP,
  title={Monocular, one-stage, regression of multiple 3d people},
  author={Sun, Yu and Bao, Qian and Liu, Wu and Fu, Yili and Black, Michael J and Mei, Tao},
  booktitle={Proceedings of the IEEE/CVF international conference on computer vision},
  pages={11179--11188},
  year={2021}
}

@inproceedings{HMMR,
  title={Learning 3d human dynamics from video},
  author={Kanazawa, Angjoo and Zhang, Jason Y and Felsen, Panna and Malik, Jitendra},
  booktitle={Proceedings of the IEEE/CVF conference on computer vision and pattern recognition},
  pages={5614--5623},
  year={2019}
}

@inproceedings{TCMR,
  title={Beyond static features for temporally consistent 3d human pose and shape from a video},
  author={Choi, Hongsuk and Moon, Gyeongsik and Chang, Ju Yong and Lee, Kyoung Mu},
  booktitle={Proceedings of the IEEE/CVF conference on computer vision and pattern recognition},
  pages={1964--1973},
  year={2021}
}

@inproceedings{MPSNet,
  title={Capturing humans in motion: Temporal-attentive 3D human pose and shape estimation from monocular video},
  author={Wei, Wen-Li and Lin, Jen-Chun and Liu, Tyng-Luh and Liao, Hong-Yuan Mark},
  booktitle={Proceedings of the IEEE/CVF Conference on Computer Vision and Pattern Recognition},
  pages={13211--13220},
  year={2022}
}

@article{SLAM,
  title={Droid-slam: Deep visual slam for monocular, stereo, and rgb-d cameras},
  author={Teed, Zachary and Deng, Jia},
  journal={Advances in neural information processing systems},
  volume={34},
  pages={16558--16569},
  year={2021}
}

@incollection{snavely2006photo,
  title={Photo tourism: exploring photo collections in 3D},
  author={Snavely, Noah and Seitz, Steven M and Szeliski, Richard},
  booktitle={SIGGRAPH},
  year={2006}
}

@inproceedings{PHALP,
  title={Tracking people by predicting 3d appearance, location and pose},
  author={Rajasegaran, Jathushan and Pavlakos, Georgios and Kanazawa, Angjoo and Malik, Jitendra},
  booktitle=CVPR,
  year={2022}
}

@article{sand2008particle,
  title   = {Particle video: Long-range motion estimation using point trajectories},
  author  = {Sand, Peter and Teller, Seth},
  journal = {{IJCV}},
  volume  = {80},
  year    = {2008}
}

@article{karaev2023cotracker,
  title   = {CoTracker: It is Better to Track Together},
  author  = {Nikita Karaev and Ignacio Rocco and Benjamin Graham and Natalia Neverova and Andrea Vedaldi and Christian Rupprecht},
  journal = {Proc. {ECCV}},
  year    = {2024}
}

@article{doersch2023tapir,
  title   = {{TAPIR}: Tracking Any Point with per-frame Initialization and temporal Refinement},
  author  = {Carl Doersch and Yi Yang and Mel Vecerik and Dilara Gokay and Ankush Gupta and Yusuf Aytar and Joao Carreira and Andrew Zisserman},
  year    = {2023},
  volume  = {2306.08637},
  journal = {arXiv}
}

@inproceedings{pips,
  title     = {Particle Video Revisited: Tracking Through Occlusions Using Point Trajectories},
  author    = {Harley, Adam W and Fang, Zhaoyuan and Fragkiadaki, Katerina},
  booktitle = {Proc. {ECCV}},
  year      = {2022}
}

@inproceedings{ranftl21dpt,
  title     = {Vision transformers for dense prediction},
  author    = {Ranftl, Ren{\'e} and Bochkovskiy, Alexey and Koltun, Vladlen},
  booktitle = {Proceedings of the IEEE/CVF international conference on computer vision},
  pages     = {12179--12188},
  year      = {2021}
}

@inproceedings{xiao2024spatialtracker,
  title     = {SpatialTracker: Tracking Any 2D Pixels in 3D Space},
  author    = {Xiao, Yuxi and Wang, Qianqian and Zhang, Shangzhan and Xue, Nan and Peng, Sida and Shen, Yujun and Zhou, Xiaowei},
  booktitle = {Proceedings of the IEEE/CVF Conference on Computer Vision and Pattern Recognition},
  pages     = {20406--20417},
  year      = {2024}
}

@article{depth_anything_v2,
  title={Depth Anything V2},
  author={Yang, Lihe and Kang, Bingyi and Huang, Zilong and Zhao, Zhen and Xu, Xiaogang and Feng, Jiashi and Zhao, Hengshuang},
  journal={arXiv:2406.09414},
  year={2024}
}

@InProceedings{yin23metric3d:,
  author     = {Wei Yin and Chi Zhang and Hao Chen and Zhipeng Cai and Gang
               Yu and Kaixuan Wang and Xiaozhi Chen and Chunhua Shen},
  booktitle  = ICCV,
  title      = {{Metric3D}: Towards Zero-shot Metric {3D} Prediction from A
               Single Image},
  year       = {2023}
}

@InProceedings{teed21droid-slam:,
  author     = {Zachary Teed and Jia Deng},
  booktitle  = NeurIPS,
  title      = {{DROID-SLAM:} Deep Visual {SLAM} for Monocular, Stereo, and
               {RGB-D} Cameras},
  year       = {2021}
}

@InProceedings{schonberger16structure-from-motion,
  author     = {Sch\"{o}nberger, Johannes Lutz and Frahm, Jan-Michael},
  booktitle  = CVPR,
  title      = {Structure-from-Motion Revisited},
  year       = {2016}
}

@Article{mur-artal15orb-slam:,
  author     = {Raul Mur{-}Artal and J. M. M. Montiel and Juan D.
               Tard{\'{o}}s},
  journal    = {IEEE Trans. on Robotics},
  number     = {5},
  title      = {{ORB-SLAM:} {A} Versatile and Accurate Monocular {SLAM}
               System},
  volume     = {31},
  year       = {2015}
}

\section*{Supplementary Material}
\begin{figure*}[t]
    \centering
    \begin{minipage}[t]{0.49\textwidth}
    \centering
    \setlength{\tabcolsep}{2pt}
    \begin{adjustbox}{max width=\linewidth,max totalheight=0.97\textheight,center}
    \begin{tabular}{@{}M{0.30\linewidth} M{0.30\linewidth} M{0.30\linewidth}@{}} 
        \textbf{Ref. Image} & \textbf{Human3R} & \textbf{\METHOD} \\ [1ex]

        \begin{subfigure}{\linewidth}
            \includegraphics[trim={0 180px 0 180px},clip,width=\textwidth]{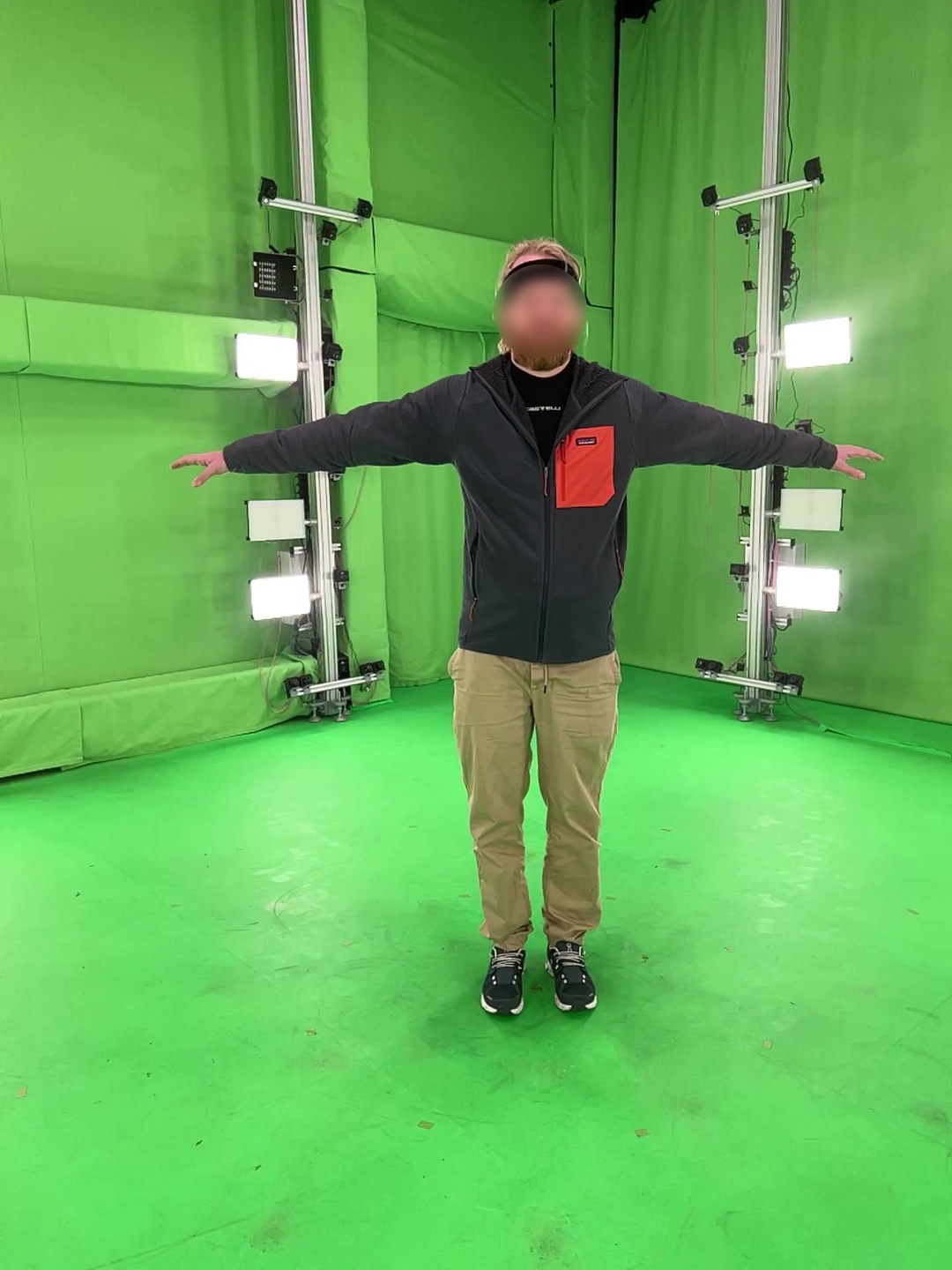}
        \end{subfigure} &
        \begin{subfigure}{\linewidth}
            \includegraphics[trim={225px 112.5px 225px 112.5px},clip,width=\textwidth]{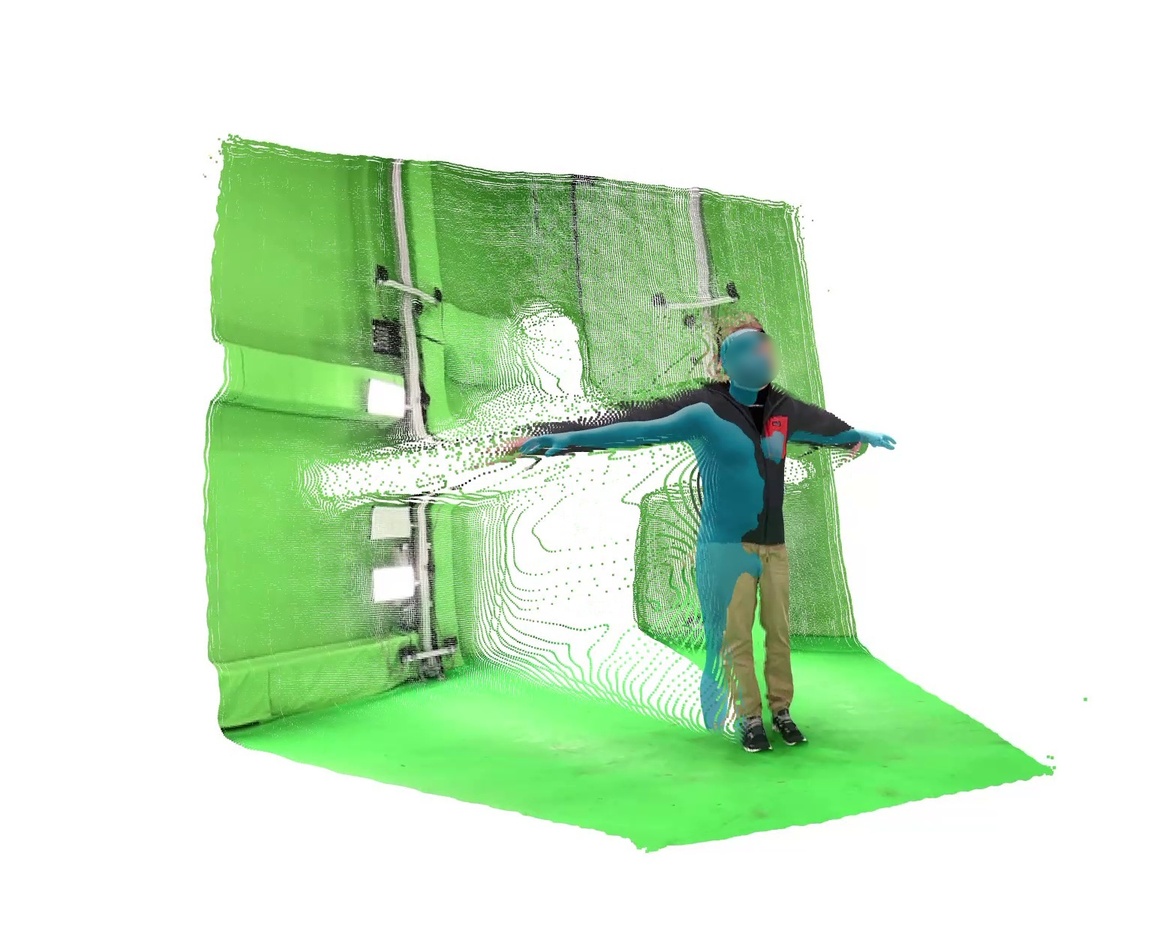}
        \end{subfigure} &
        \begin{subfigure}{\linewidth}
            \includegraphics[trim={225px 37.5px 225px 37.5px},clip,width=\textwidth]{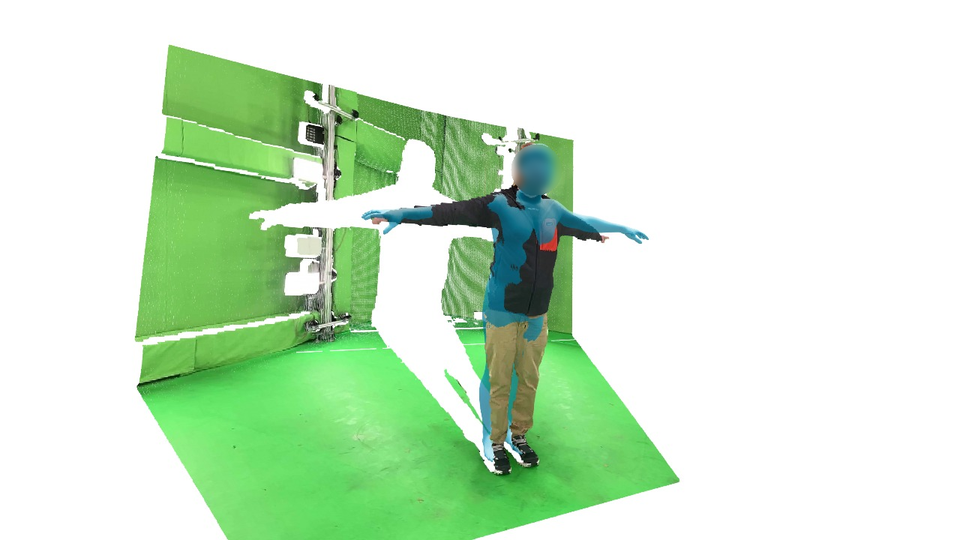}
        \end{subfigure} \\ [1ex]

        \begin{subfigure}{\linewidth}
            \includegraphics[trim={0 180px 0 180px},clip,width=\textwidth]{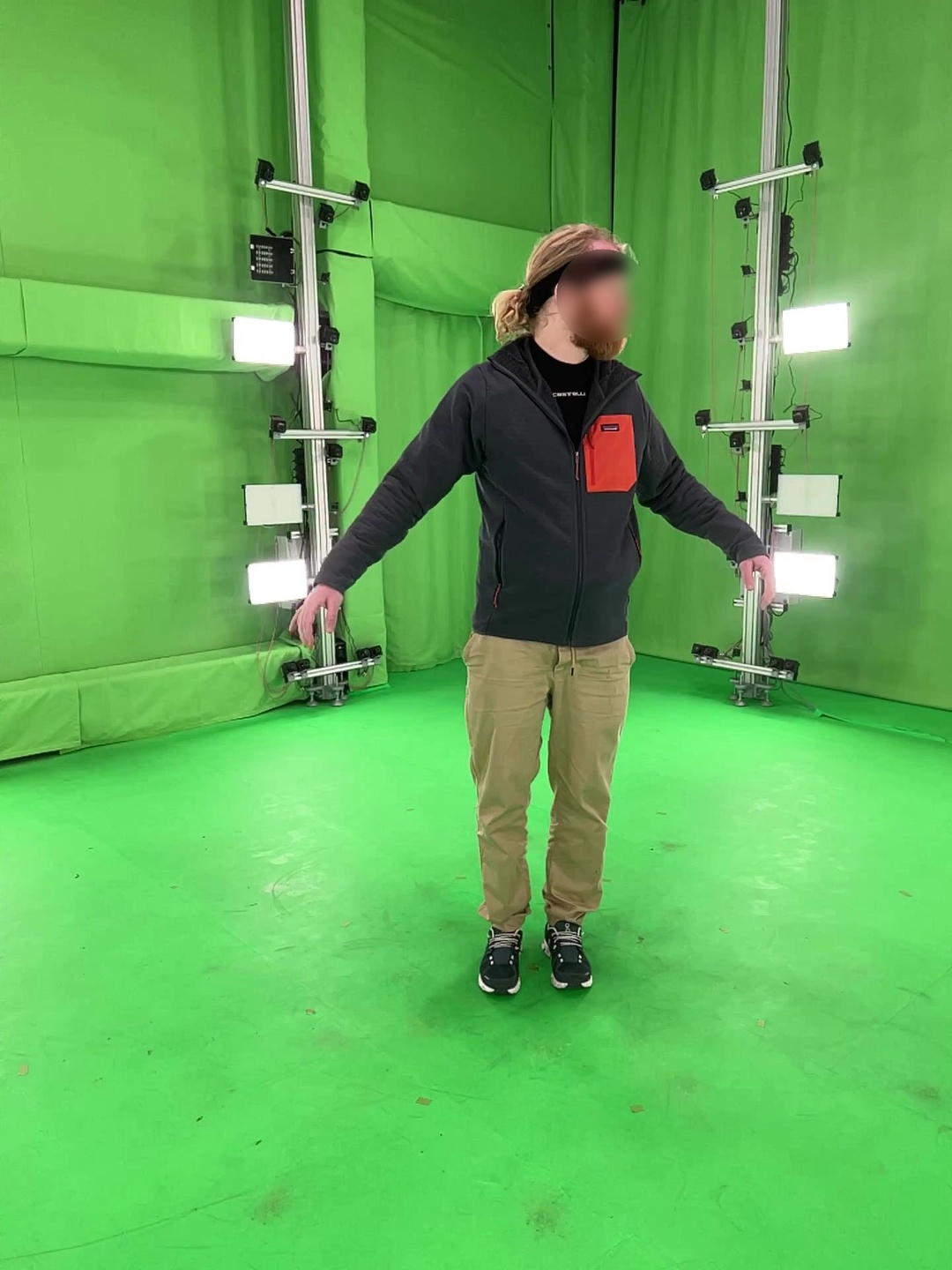}
        \end{subfigure} &
        \begin{subfigure}{\linewidth}
            \includegraphics[trim={225px 112.5px 225px 112.5px},clip,width=\textwidth]{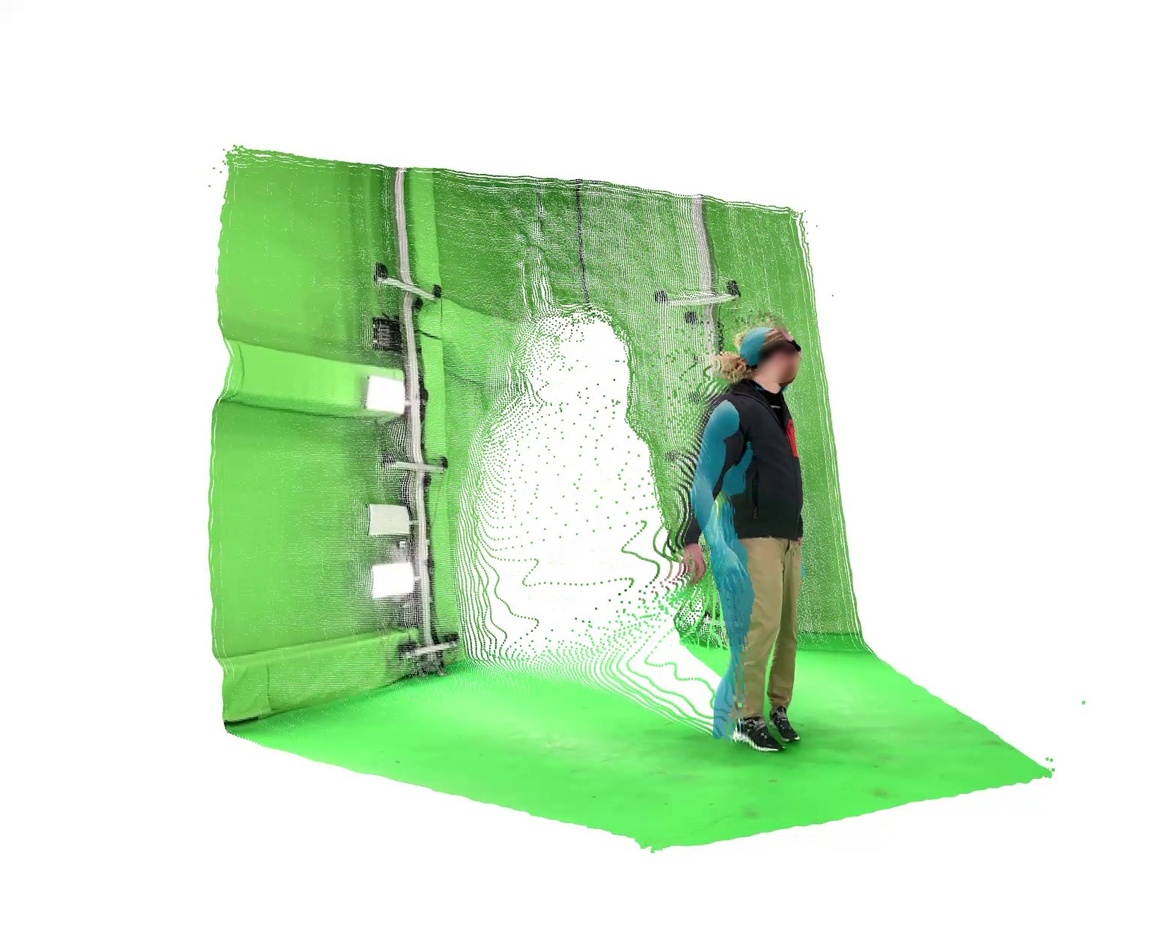}
        \end{subfigure} &
        \begin{subfigure}{\linewidth}
            \includegraphics[trim={225px 37.5px 225px 37.5px},clip,width=\textwidth]{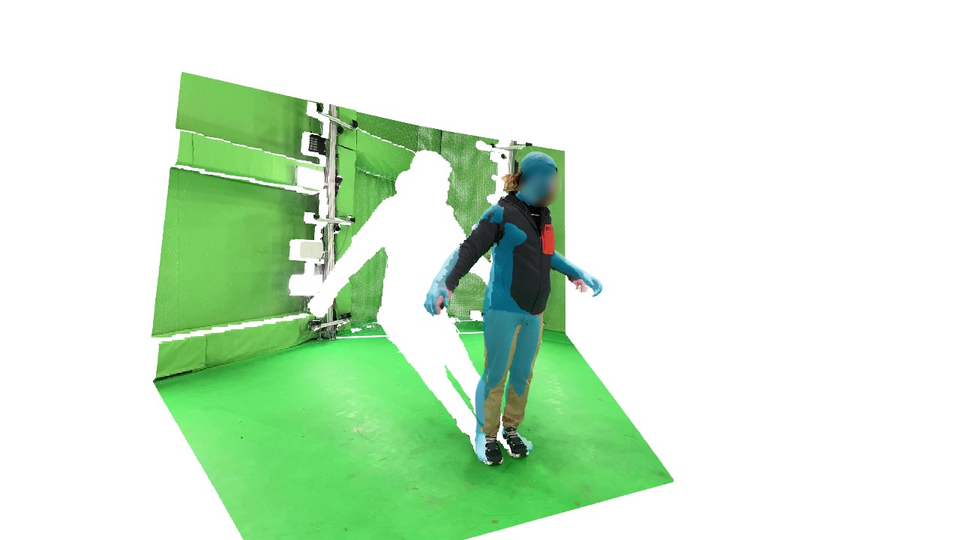}
        \end{subfigure} \\ [1ex]
        
        \begin{subfigure}{\linewidth}
            \includegraphics[trim={0 180px 0 180px},clip,width=\textwidth]{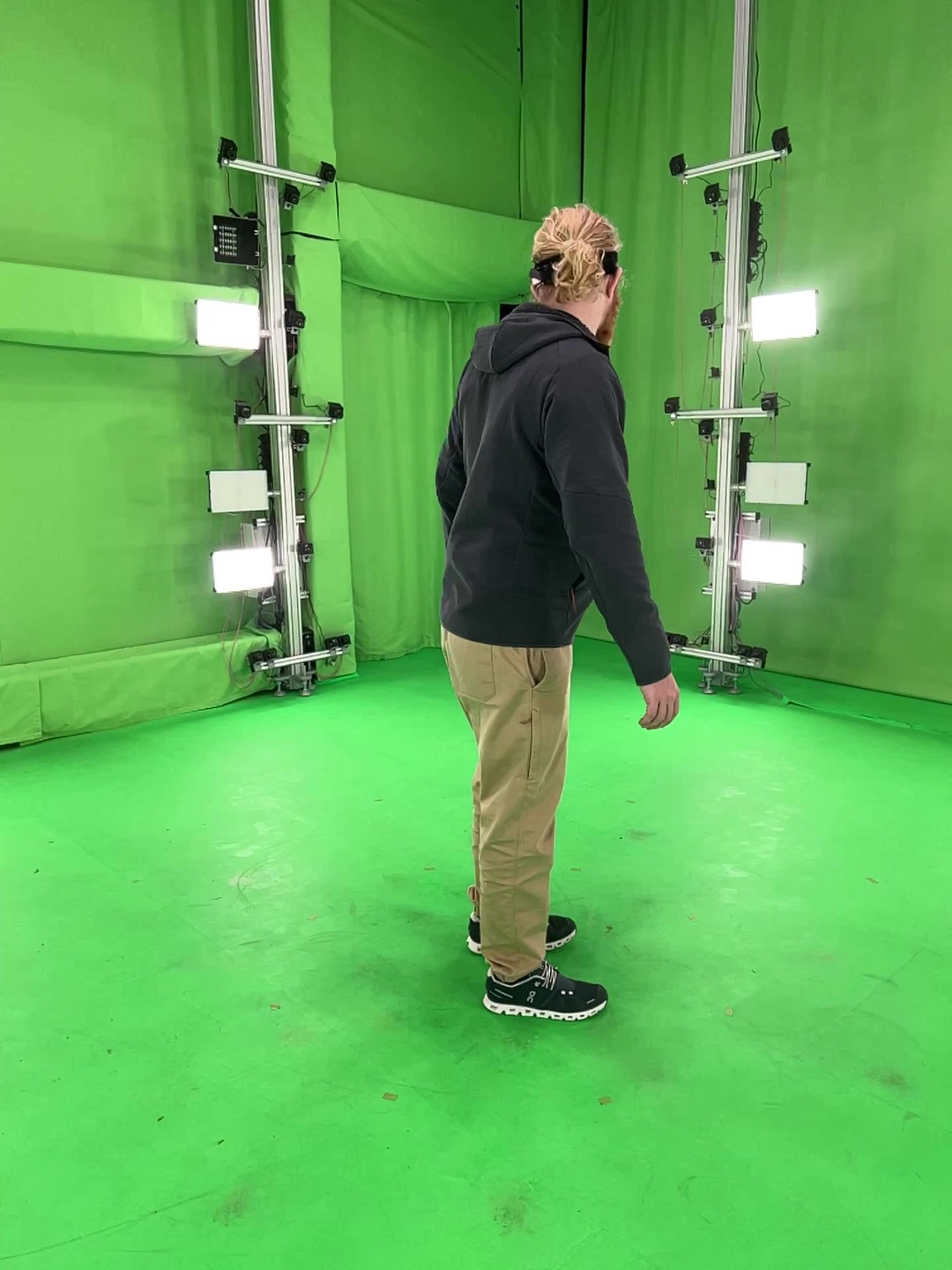}
        \end{subfigure} &
        \begin{subfigure}{\linewidth}
            \includegraphics[trim={225px 112.5px 225px 112.5px},clip,width=\textwidth]{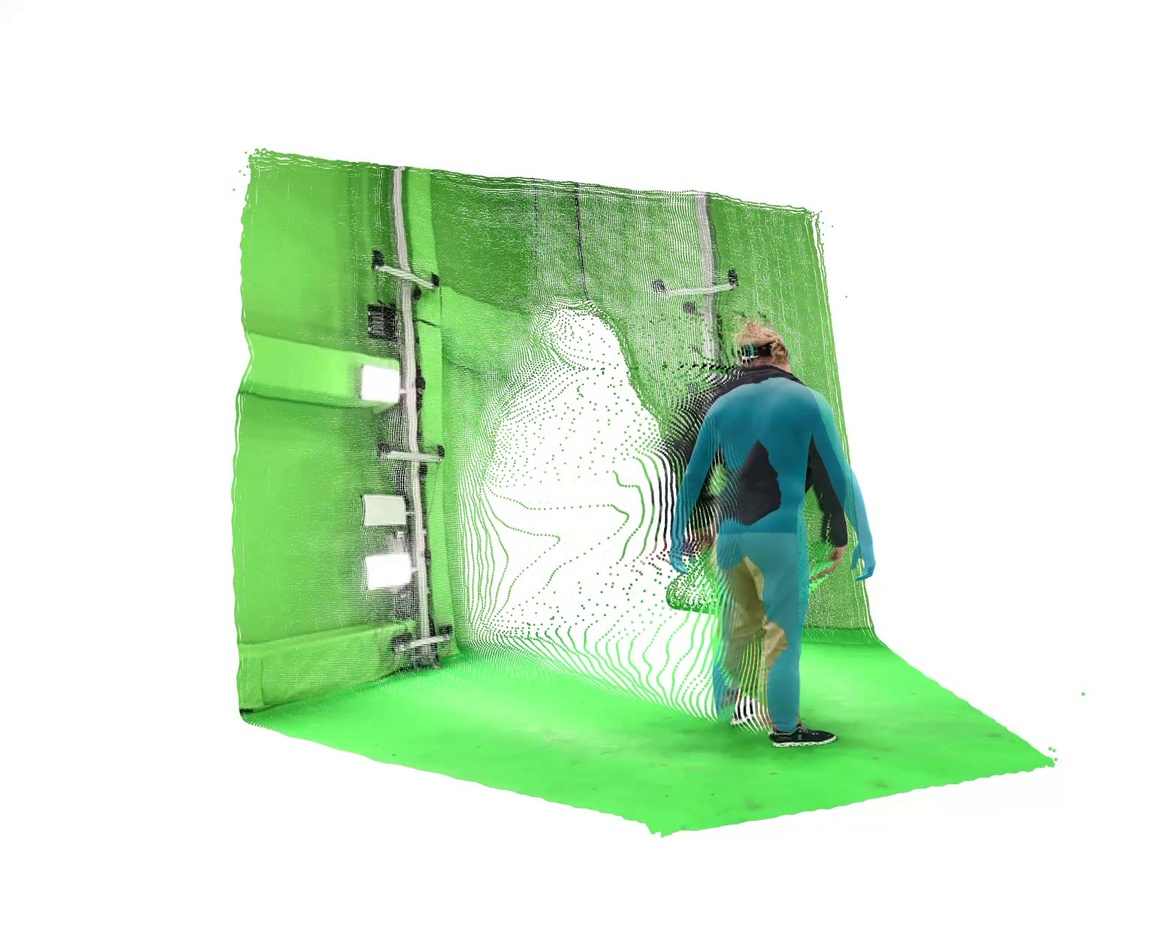}
        \end{subfigure} &
        \begin{subfigure}{\linewidth}
            \includegraphics[trim={225px 37.5px 225px 37.5px},clip,width=\textwidth]{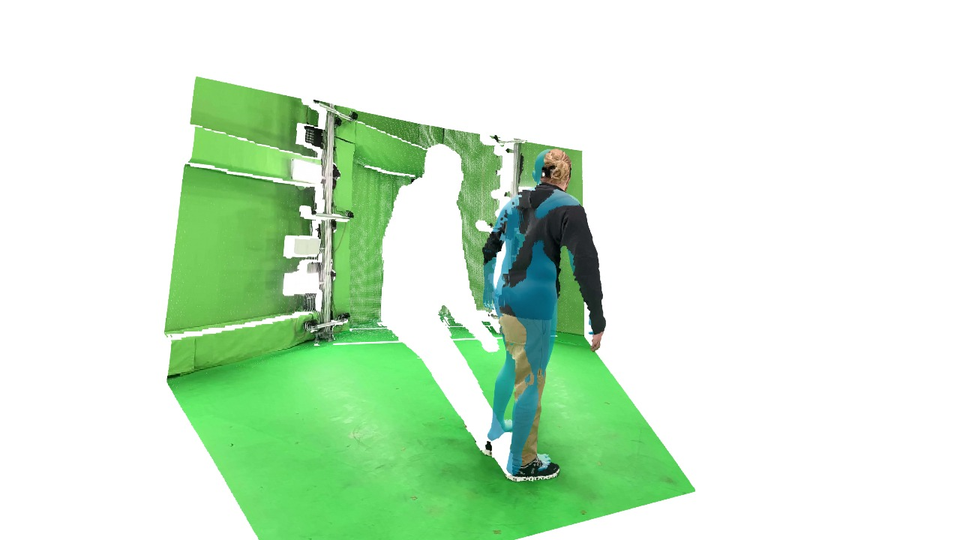}
        \end{subfigure} \\ [1ex]
        
        \begin{subfigure}{\linewidth}
            \includegraphics[trim={0 180px 0 180px},clip,width=\textwidth]{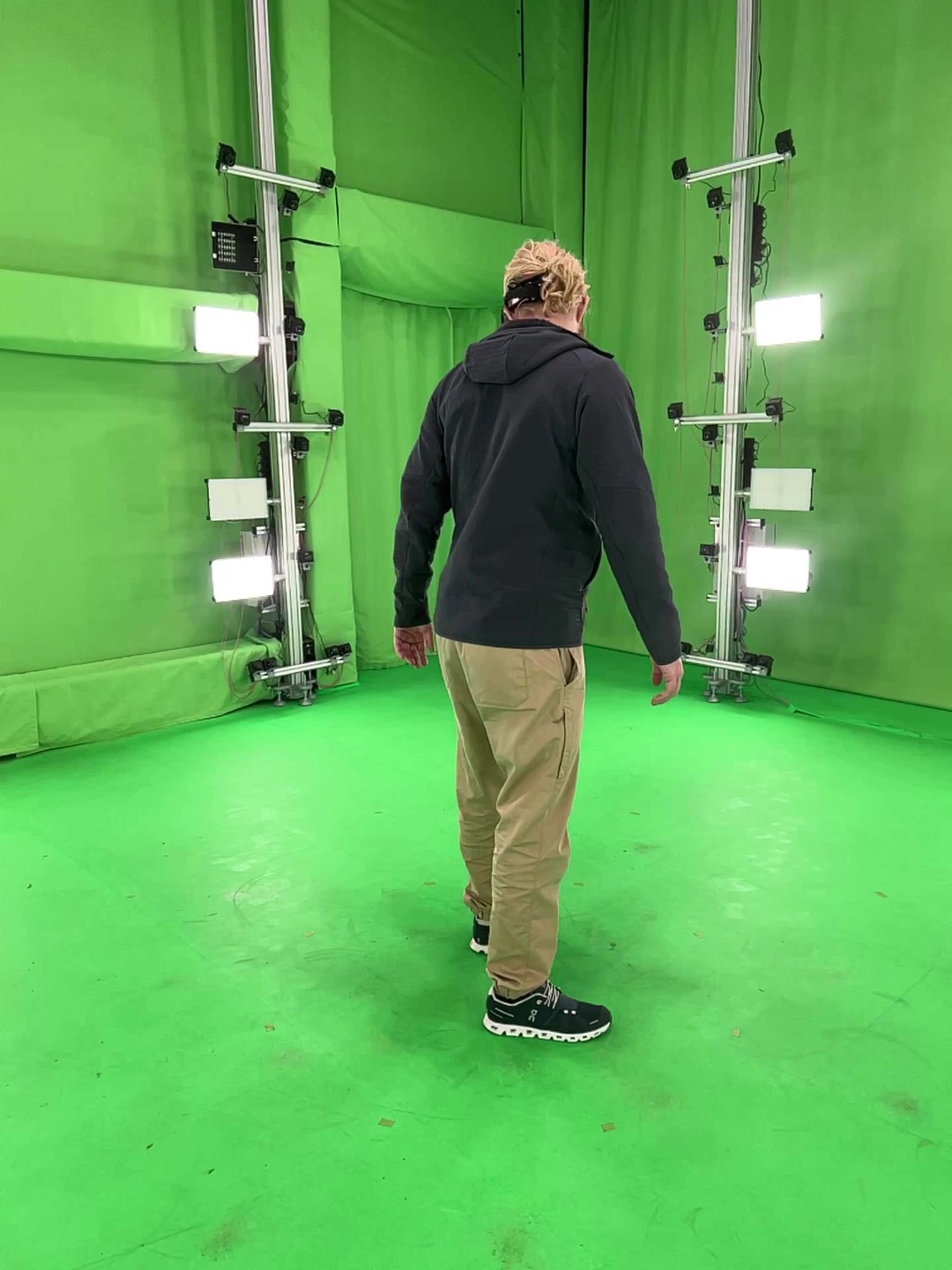}
        \end{subfigure} &
        \begin{subfigure}{\linewidth}
            \includegraphics[trim={225px 112.5px 225px 112.5px},clip,width=\textwidth]{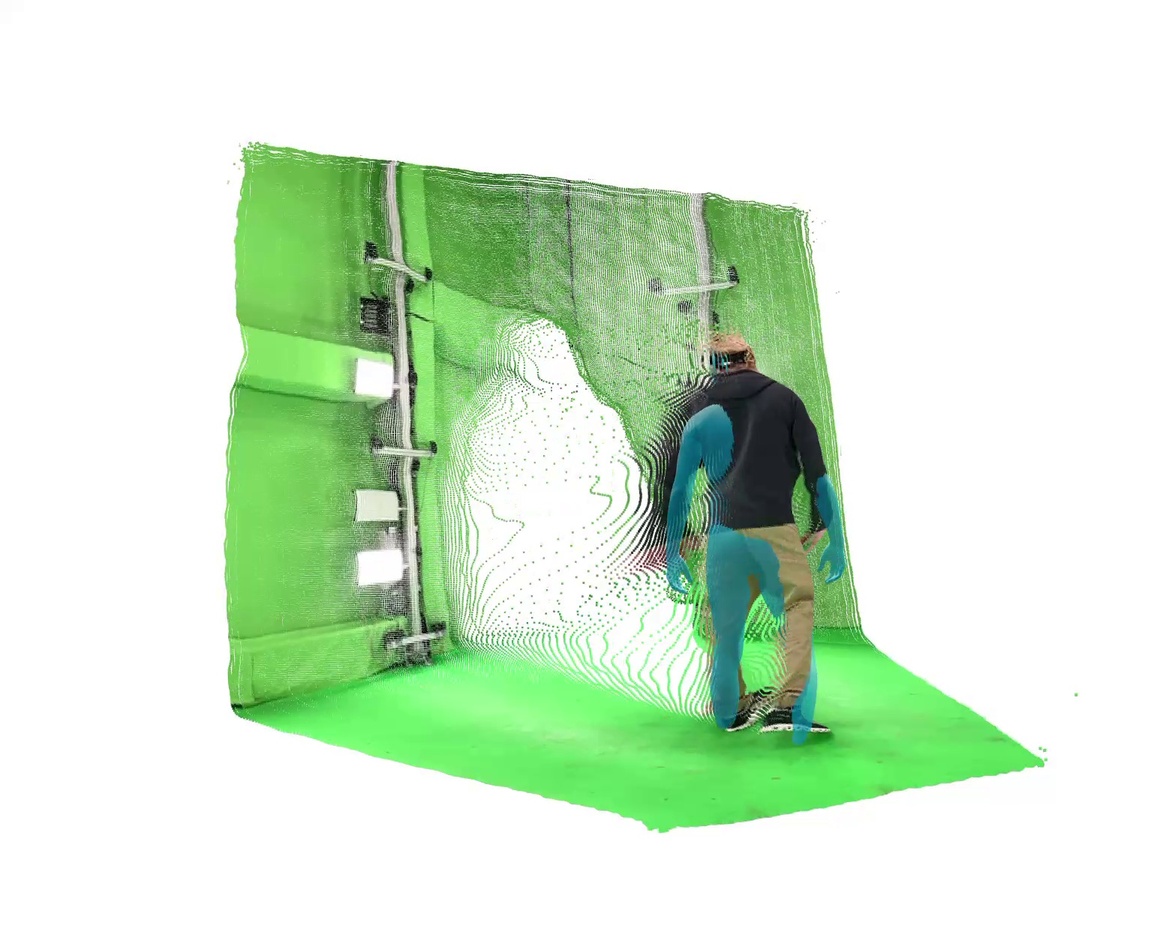}
        \end{subfigure} &
        \begin{subfigure}{\linewidth}
            \includegraphics[trim={225px 37.5px 225px 37.5px},clip,width=\textwidth]{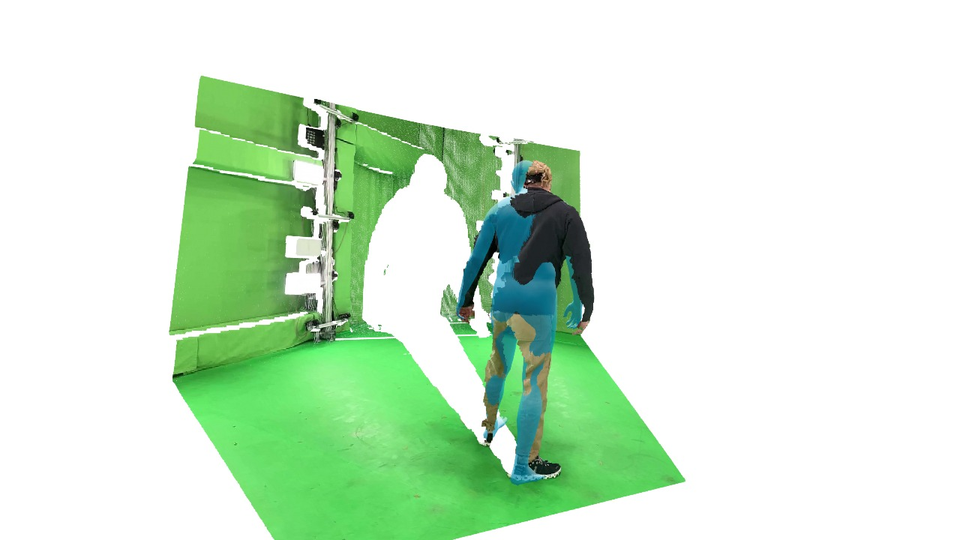}
        \end{subfigure} \\ [1ex]

        \begin{subfigure}{\linewidth}
            \includegraphics[trim={0 180px 0 180px},clip,width=\textwidth]{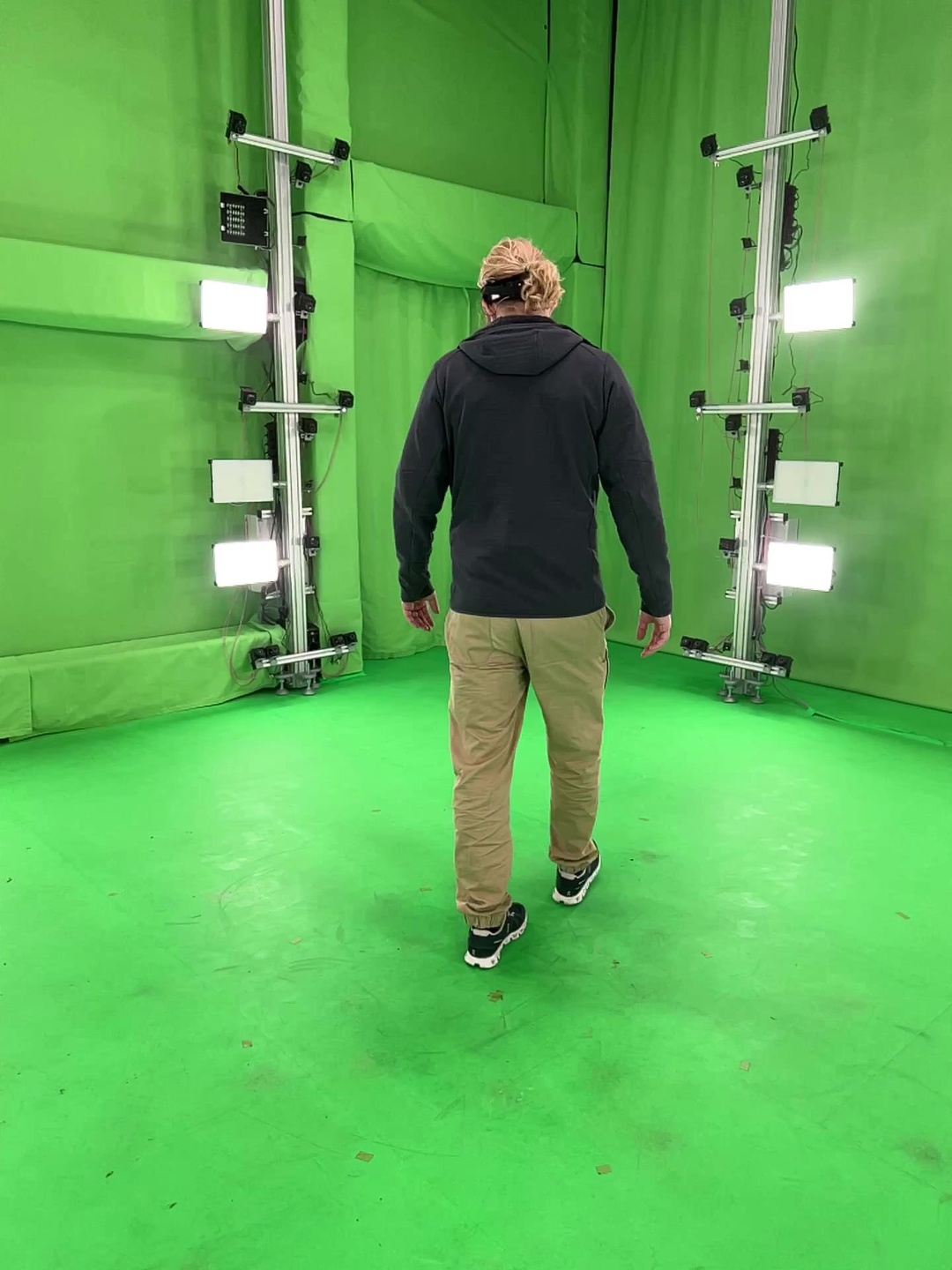}
        \end{subfigure} &
        \begin{subfigure}{\linewidth}
            \includegraphics[trim={262.5px 187.5px 262.5px 187.5px},clip,width=\textwidth]{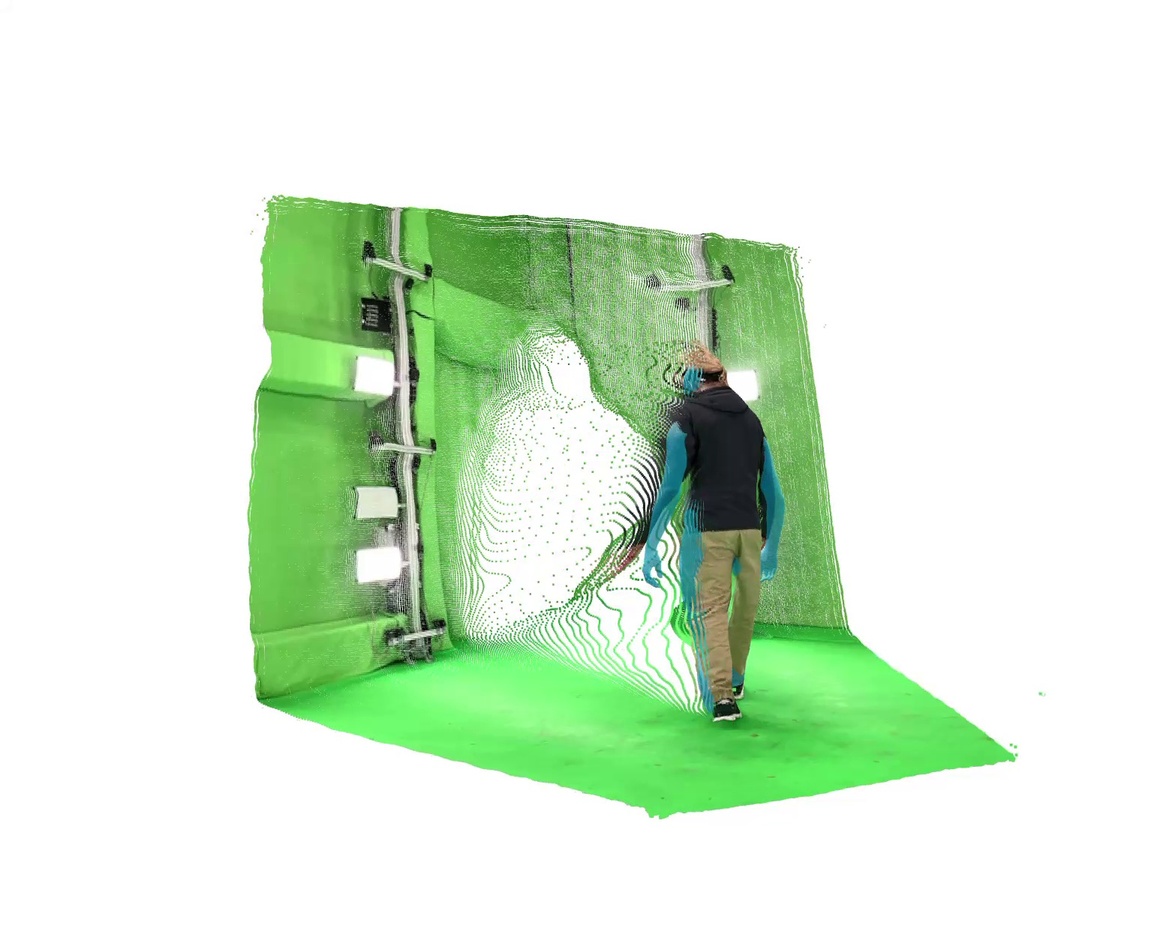}
        \end{subfigure} &
        \begin{subfigure}{\linewidth}
            \includegraphics[trim={262.5px 37.5px 262.5px 37.5px},clip,width=\textwidth]{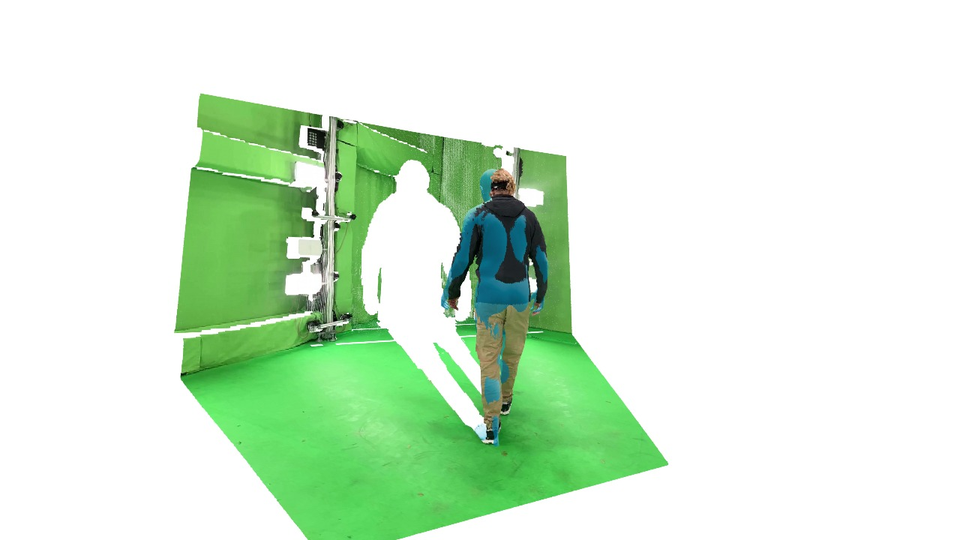}
        \end{subfigure} \\ [1ex]

        \begin{subfigure}{\linewidth}
            \includegraphics[trim={0 180px 0 180px},clip,width=\textwidth]{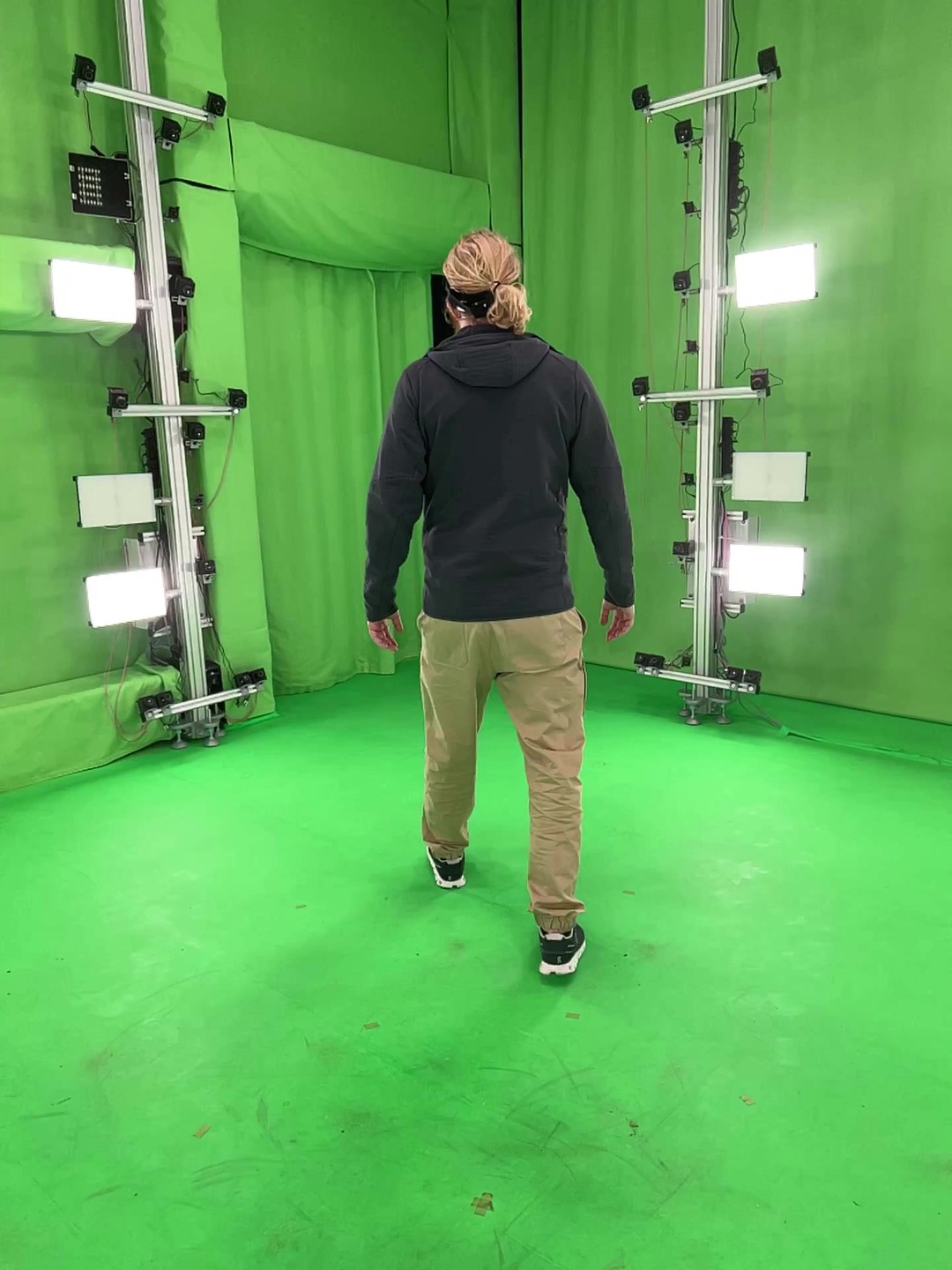}
        \end{subfigure} &
        \begin{subfigure}{\linewidth}
            \includegraphics[trim={300px 225px 300px 225px},clip,width=\textwidth]{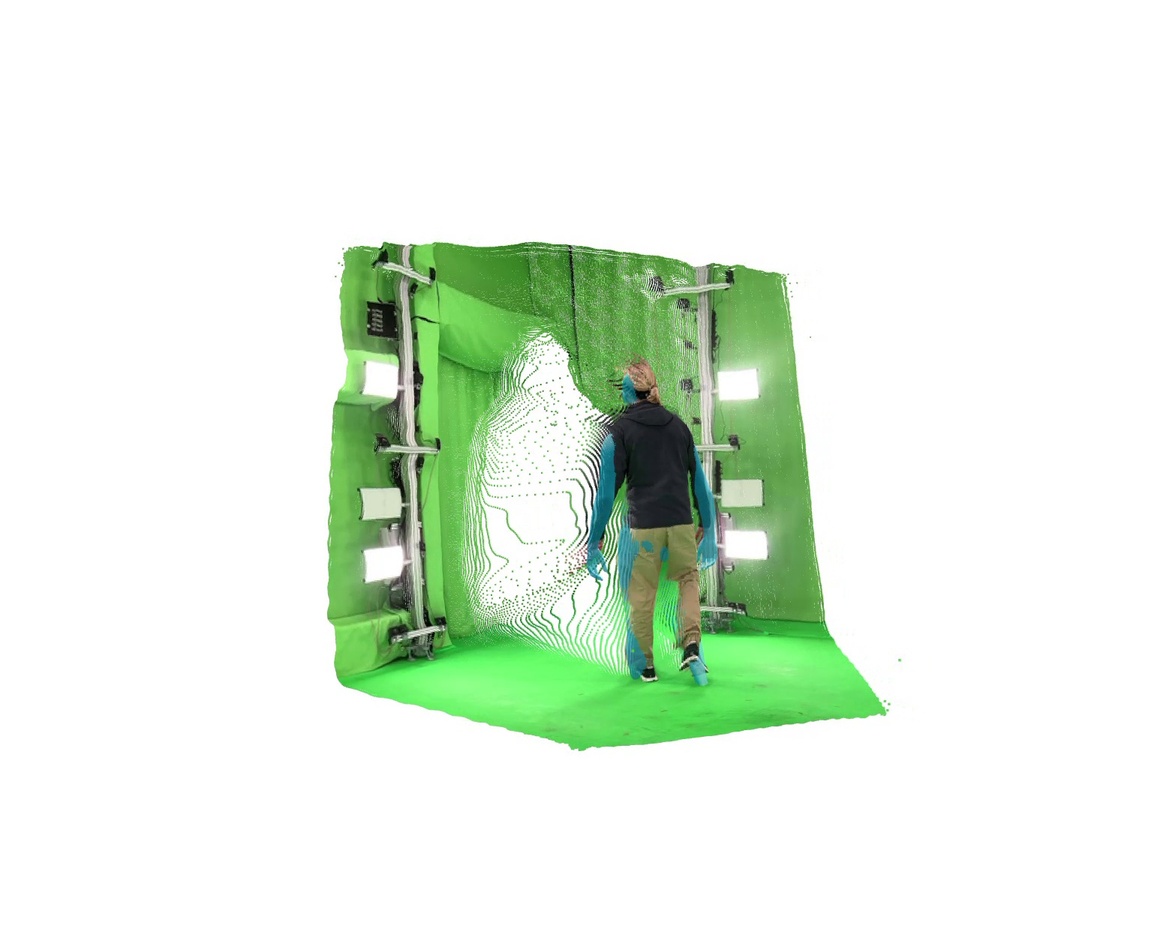}
        \end{subfigure} &
        \begin{subfigure}{\linewidth}
            \includegraphics[trim={300px 112.5px 300px 112.5px},clip,width=\textwidth]{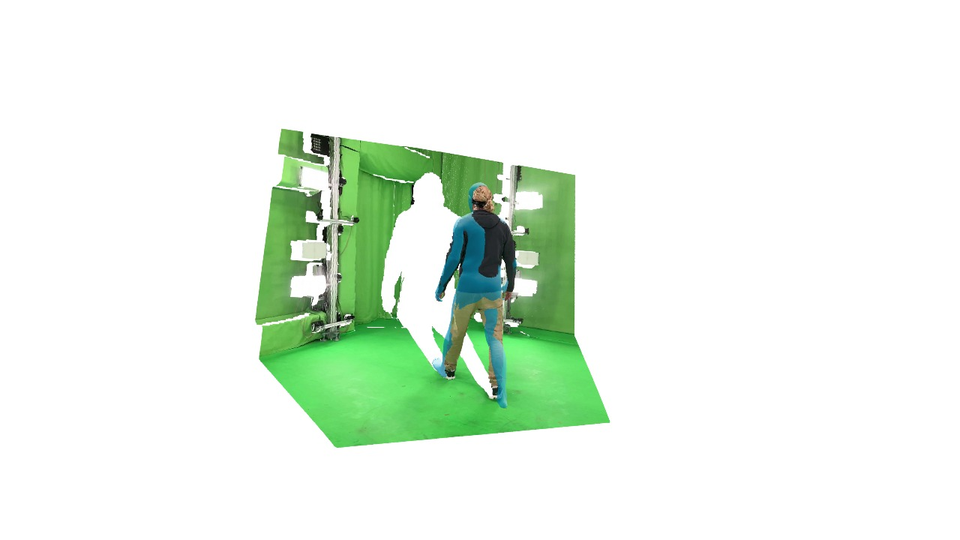}
        \end{subfigure} \\ [1ex]

        \begin{subfigure}{\linewidth}
            \includegraphics[trim={0 180px 0 180px},clip,width=\textwidth]{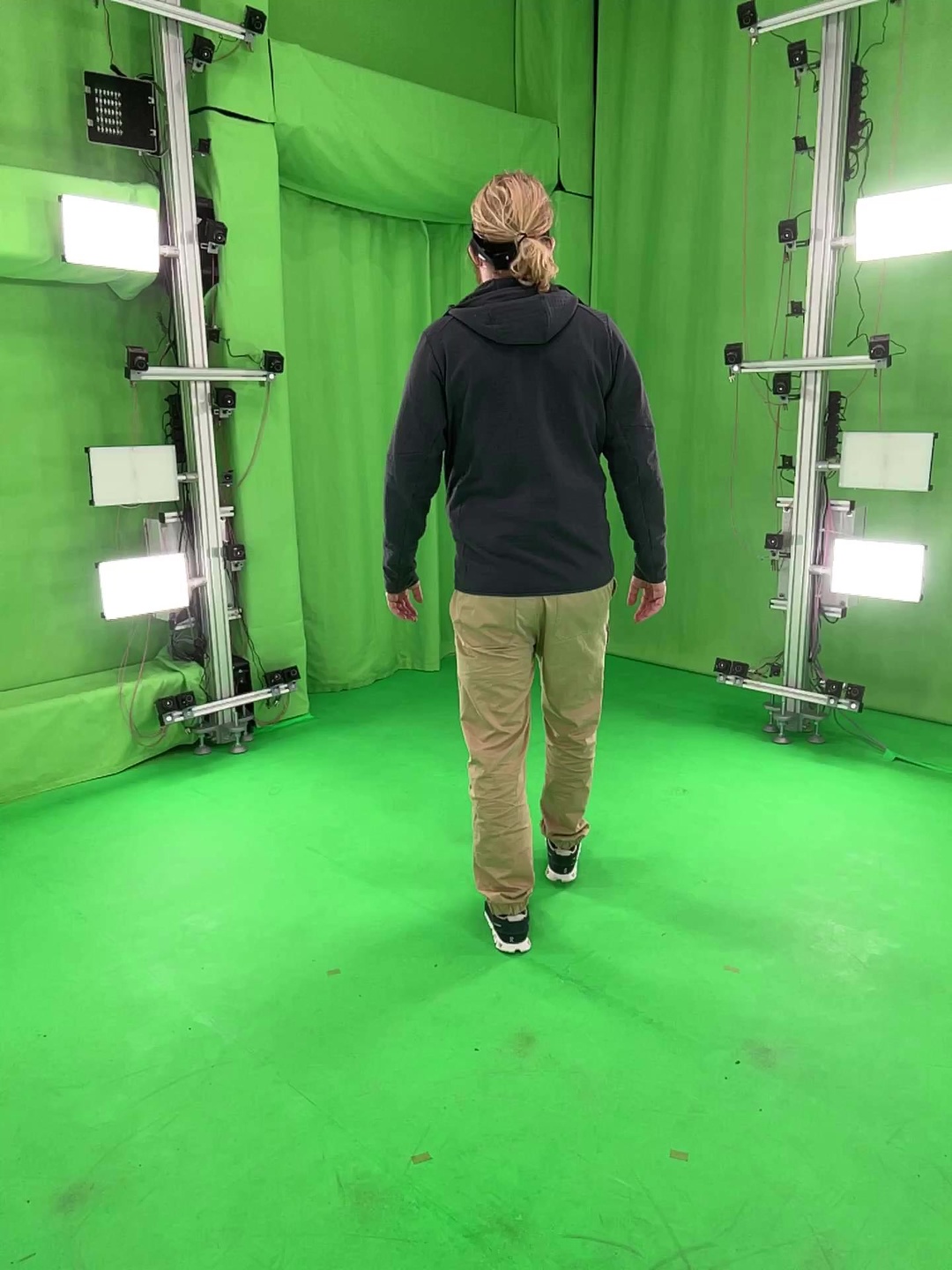}
        \end{subfigure} &
        \begin{subfigure}{\linewidth}
            \includegraphics[trim={337.5px 225px 337.5px 225px},clip,width=\textwidth]{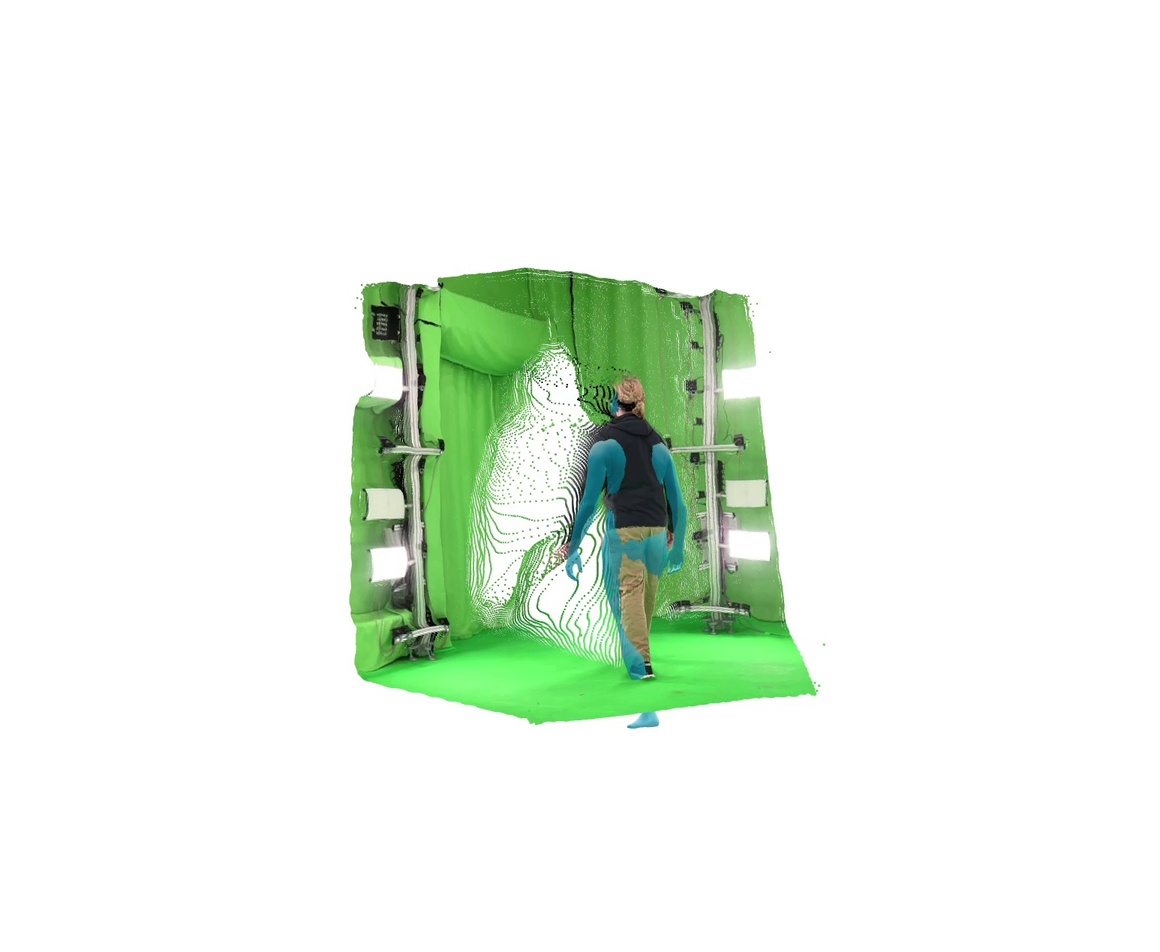}
        \end{subfigure} &
        \begin{subfigure}{\linewidth}
            \includegraphics[trim={318.75px 112.5px 318.75px 112.5px},clip,width=\textwidth]{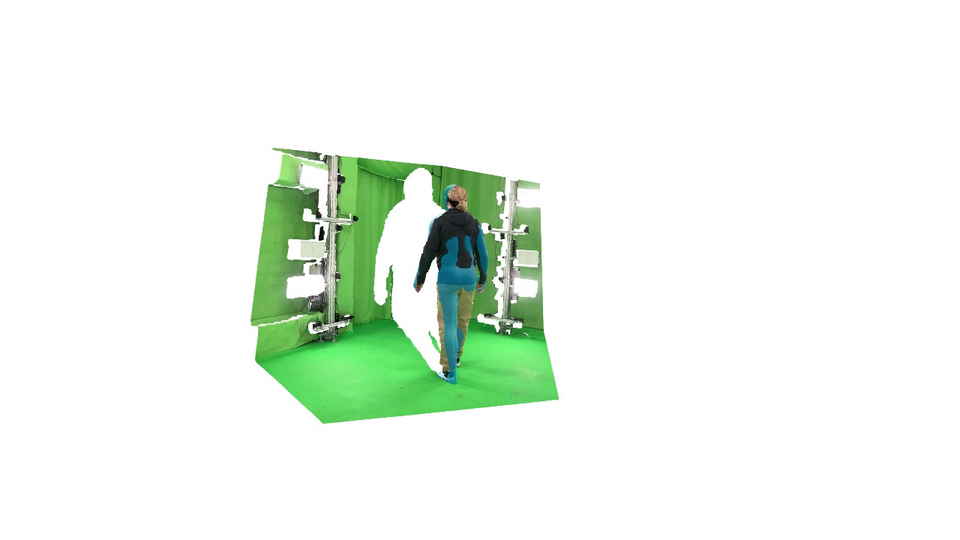}
        \end{subfigure} \\ [1ex]   
    \end{tabular}
    \end{adjustbox}
    
    \label{fig:qualitative_P2_19}
    
    \end{minipage}\hfill
    \begin{minipage}[t]{0.49\textwidth}
    \centering
    \setlength{\tabcolsep}{2pt}
    \begin{adjustbox}{max width=\linewidth,max totalheight=0.97\textheight,center}
    \begin{tabular}{@{}M{0.30\linewidth} M{0.30\linewidth} M{0.30\linewidth}@{}} 
        \textbf{Ref. Image} & \textbf{Human3R} & \textbf{\METHOD} \\ [1ex]

        \begin{subfigure}{\linewidth}
            \includegraphics[trim={0 180px 0 180px},clip,width=\textwidth]{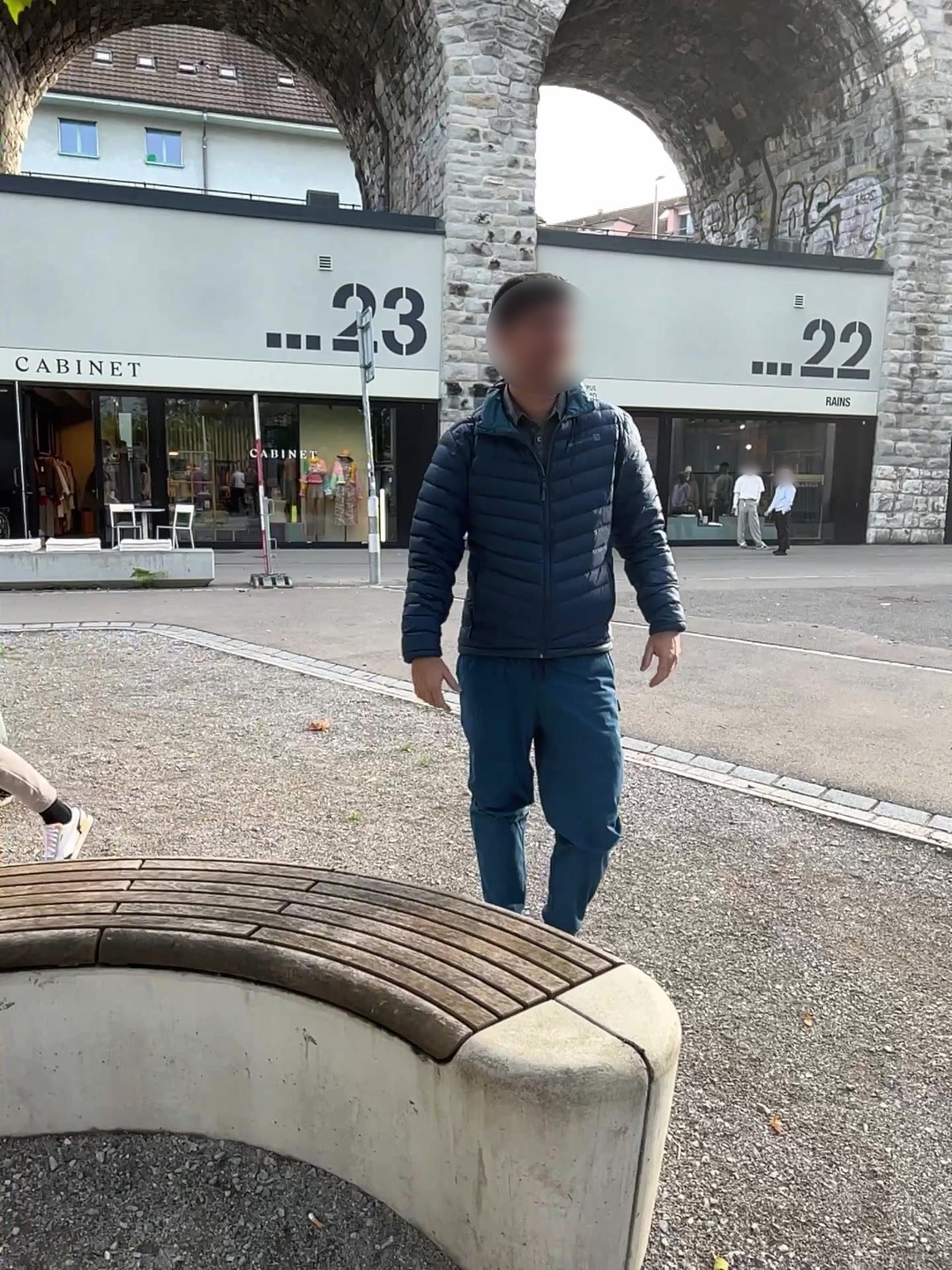}
        \end{subfigure} &
        \begin{subfigure}{\linewidth}
            \includegraphics[trim={0px 0px 0px 0px},clip,width=\textwidth]{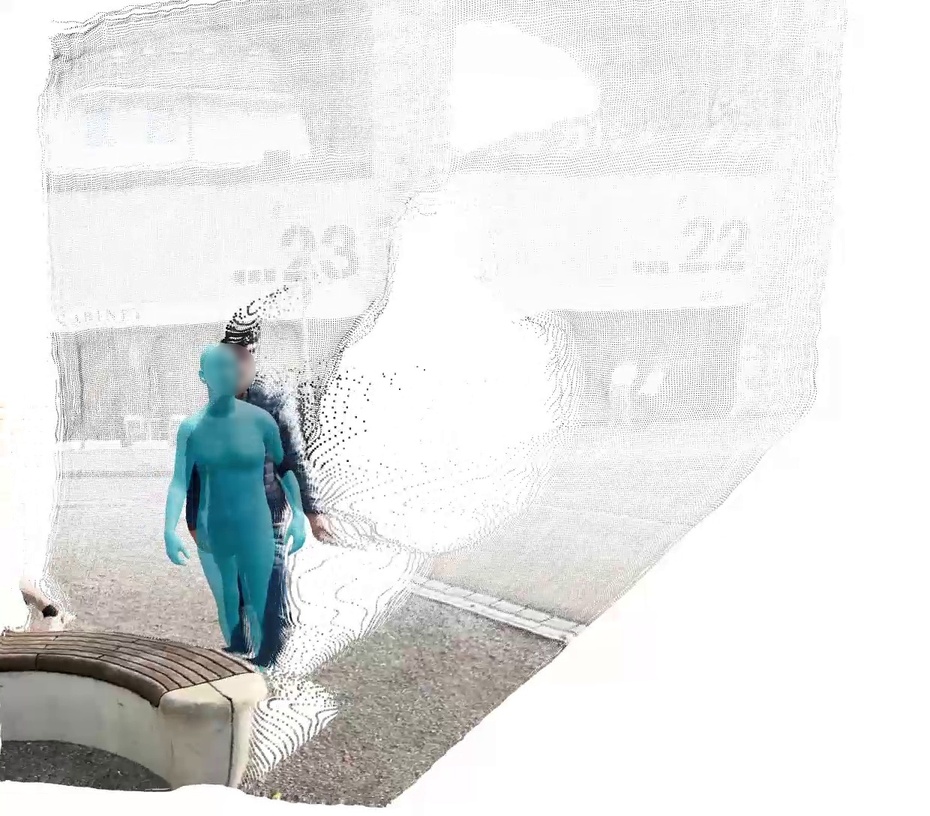}
        \end{subfigure} &
        \begin{subfigure}{\linewidth}
            \includegraphics[trim={0px 0px 375px 0px},clip,width=\textwidth]{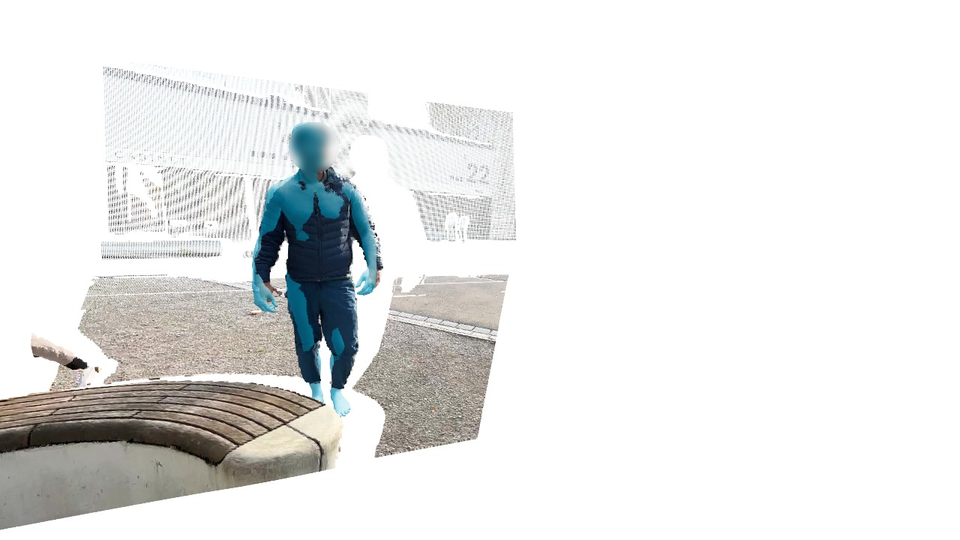}
        \end{subfigure} \\ [1ex]

        \begin{subfigure}{\linewidth}
            \includegraphics[trim={0 180px 0 180px},clip,width=\textwidth]{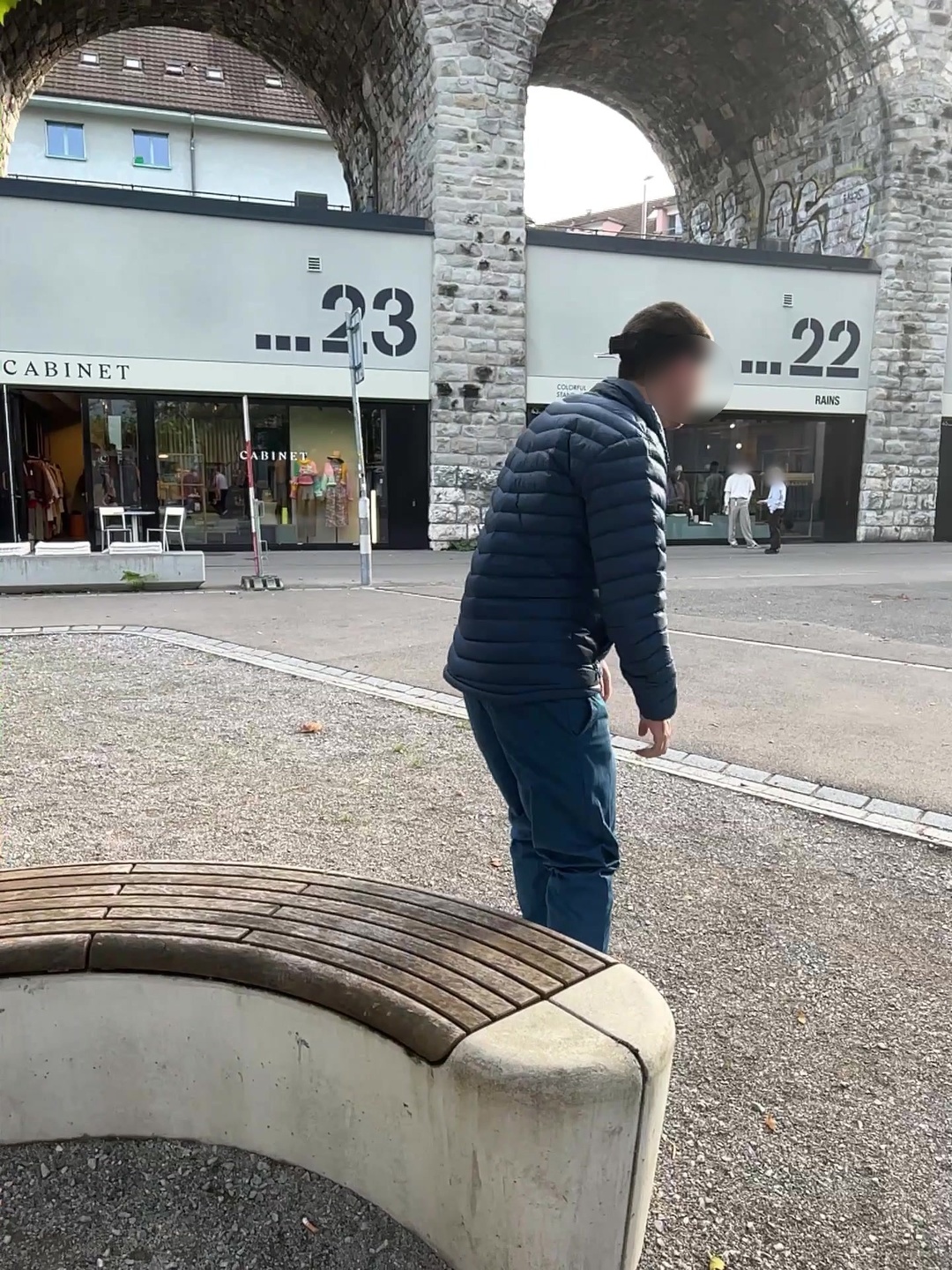}
        \end{subfigure} &
        \begin{subfigure}{\linewidth}
            \includegraphics[trim={0px 0px 0px 0px},clip,width=\textwidth]{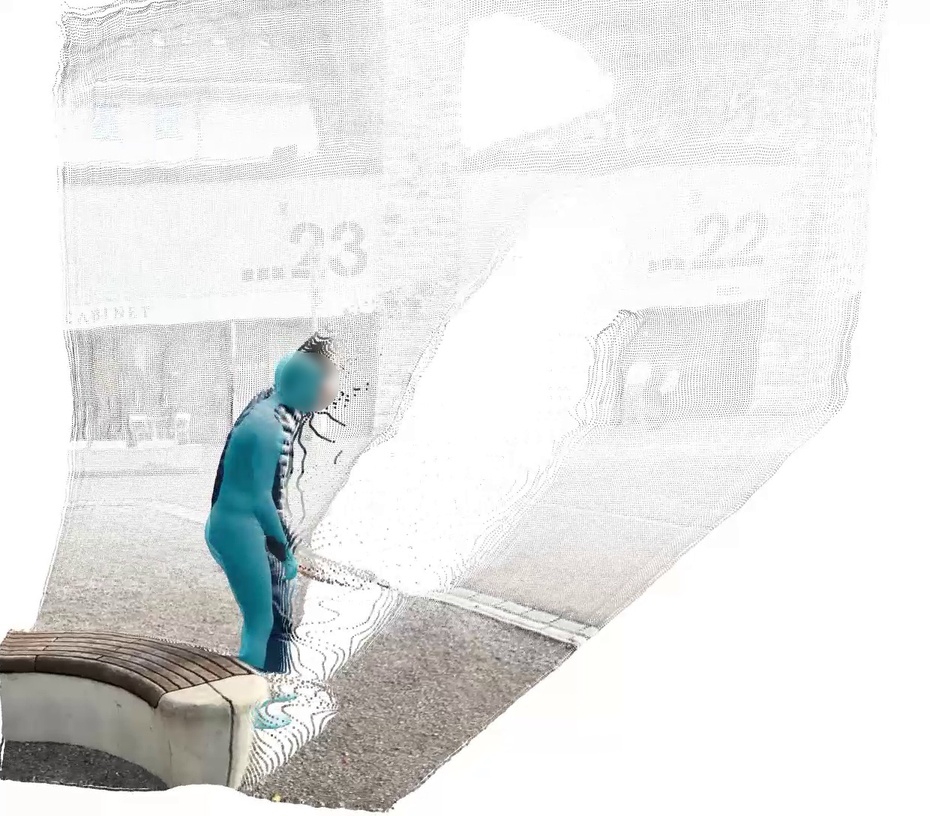}
        \end{subfigure} &
        \begin{subfigure}{\linewidth}
            \includegraphics[trim={0px 0px 375px 0px},clip,width=\textwidth]{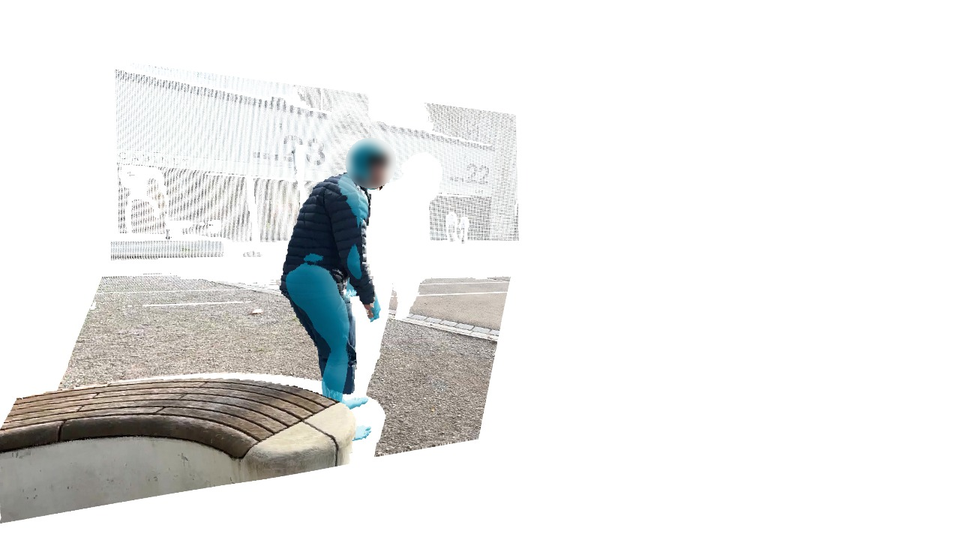}
        \end{subfigure} \\ [1ex]
        
        \begin{subfigure}{\linewidth}
            \includegraphics[trim={0 180px 0 180px},clip,width=\textwidth]{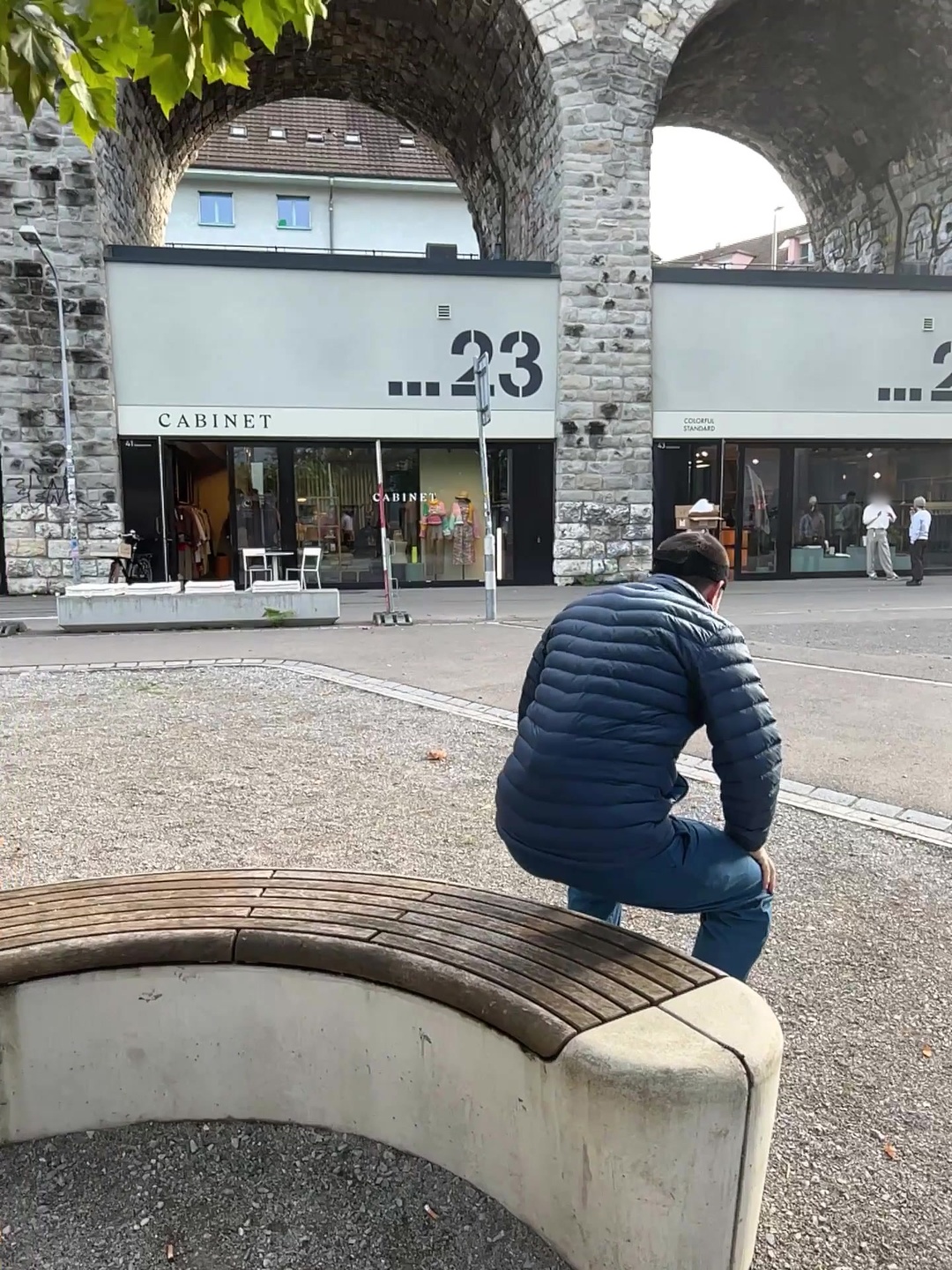}
        \end{subfigure} &
        \begin{subfigure}{\linewidth}
            \includegraphics[trim={0px 0px 0px 0px},clip,width=\textwidth]{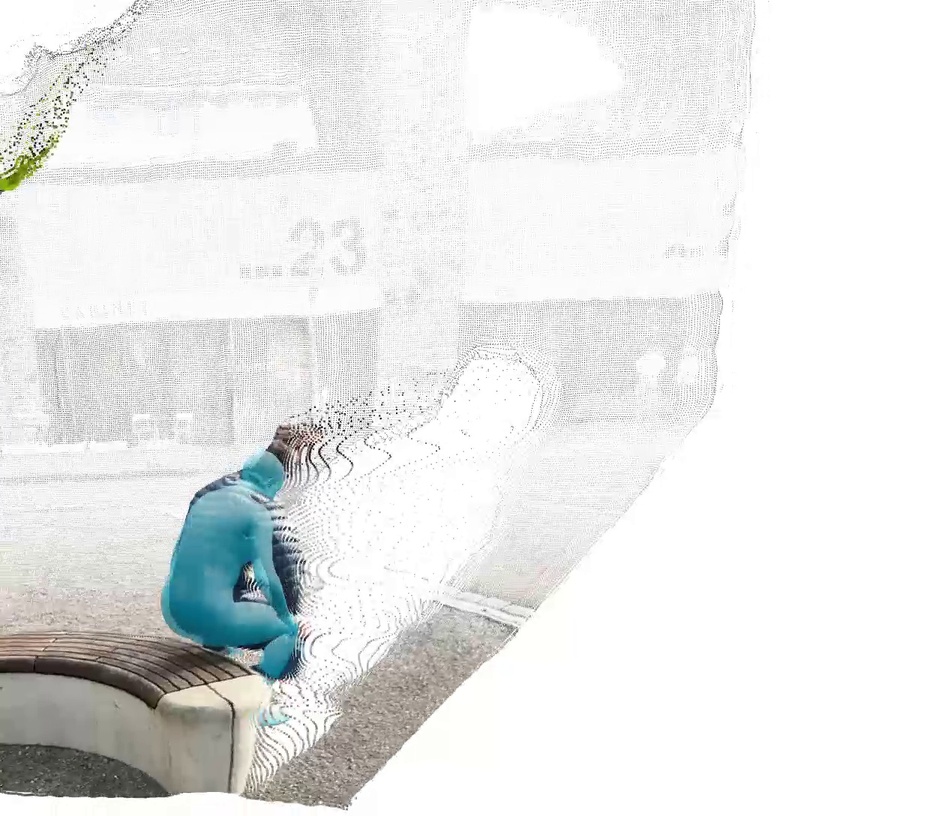}
        \end{subfigure} &
        \begin{subfigure}{\linewidth}
            \includegraphics[trim={0px 0px 375px 0px},clip,width=\textwidth]{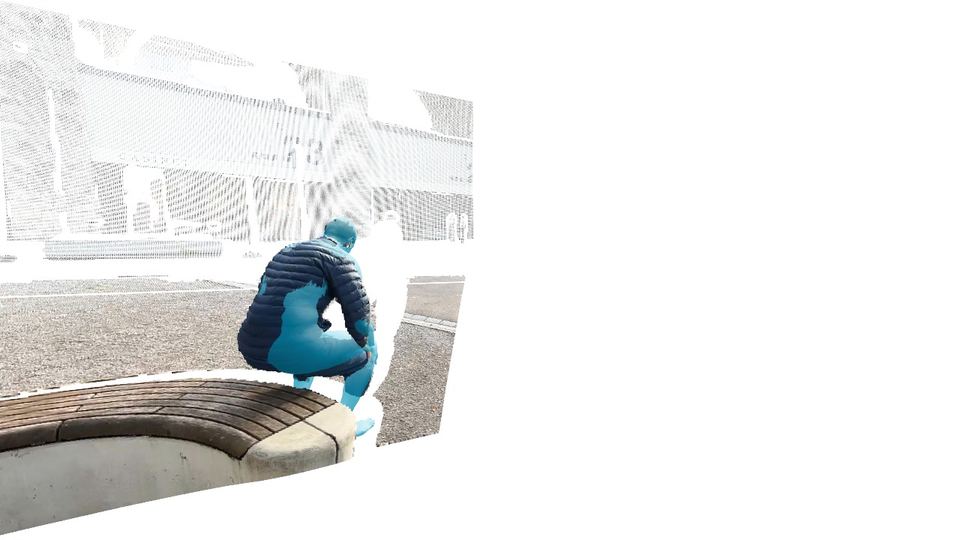}
        \end{subfigure} \\ [1ex]
        
        \begin{subfigure}{\linewidth}
            \includegraphics[trim={0 180px 0 180px},clip,width=\textwidth]{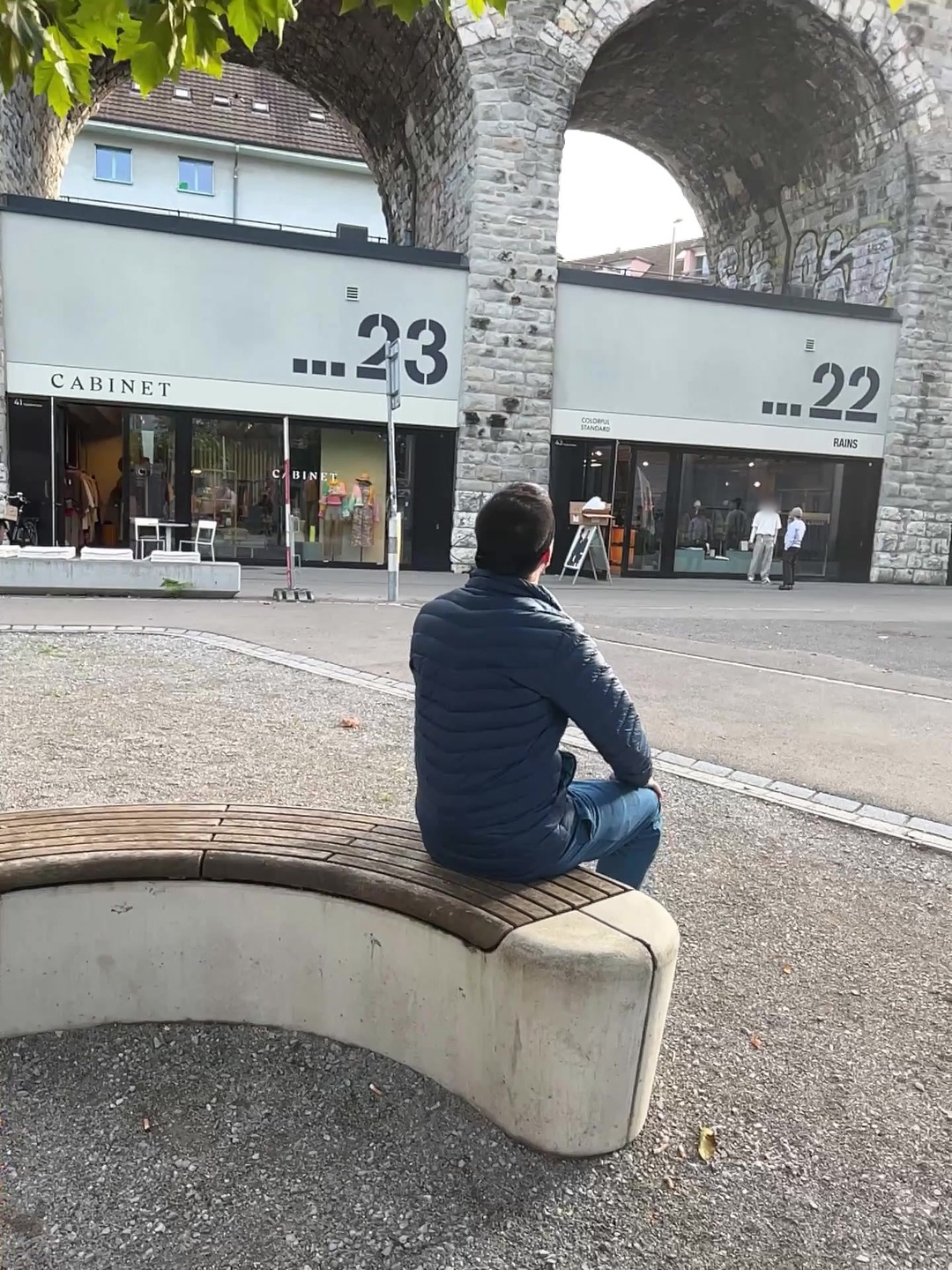}
        \end{subfigure} &
        \begin{subfigure}{\linewidth}
            \includegraphics[trim={0px 0px 0px 0px},clip,width=\textwidth]{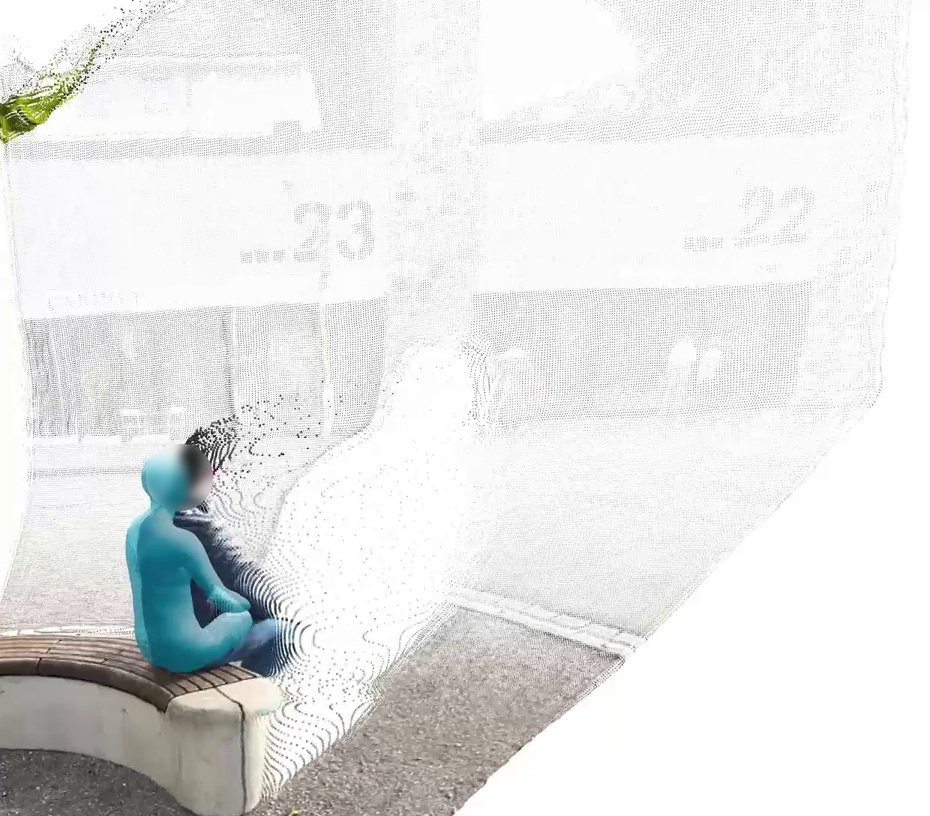}
        \end{subfigure} &
        \begin{subfigure}{\linewidth}
            \includegraphics[trim={0px 0px 375px 0px},clip,width=\textwidth]{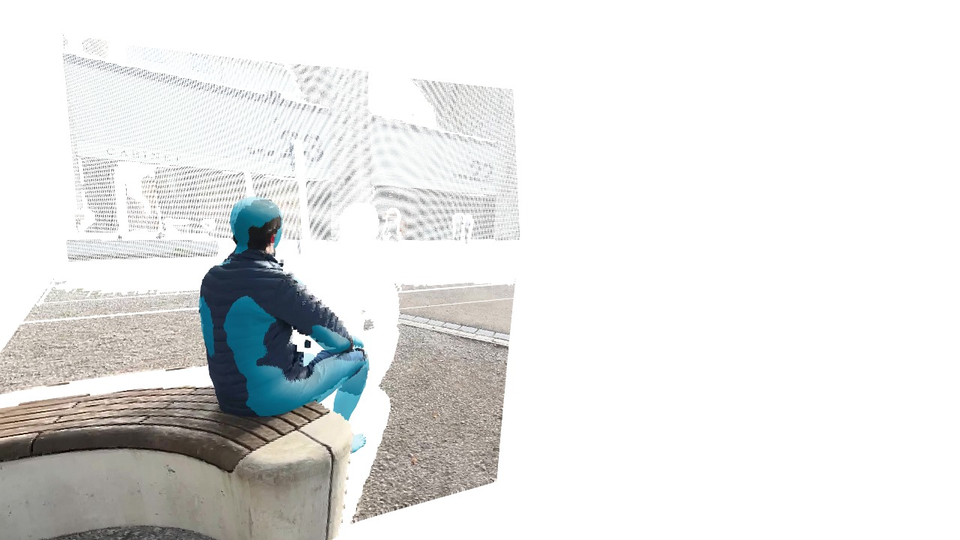}
        \end{subfigure} \\ [1ex]

        \begin{subfigure}{\linewidth}
            \includegraphics[trim={0 180px 0 180px},clip,width=\textwidth]{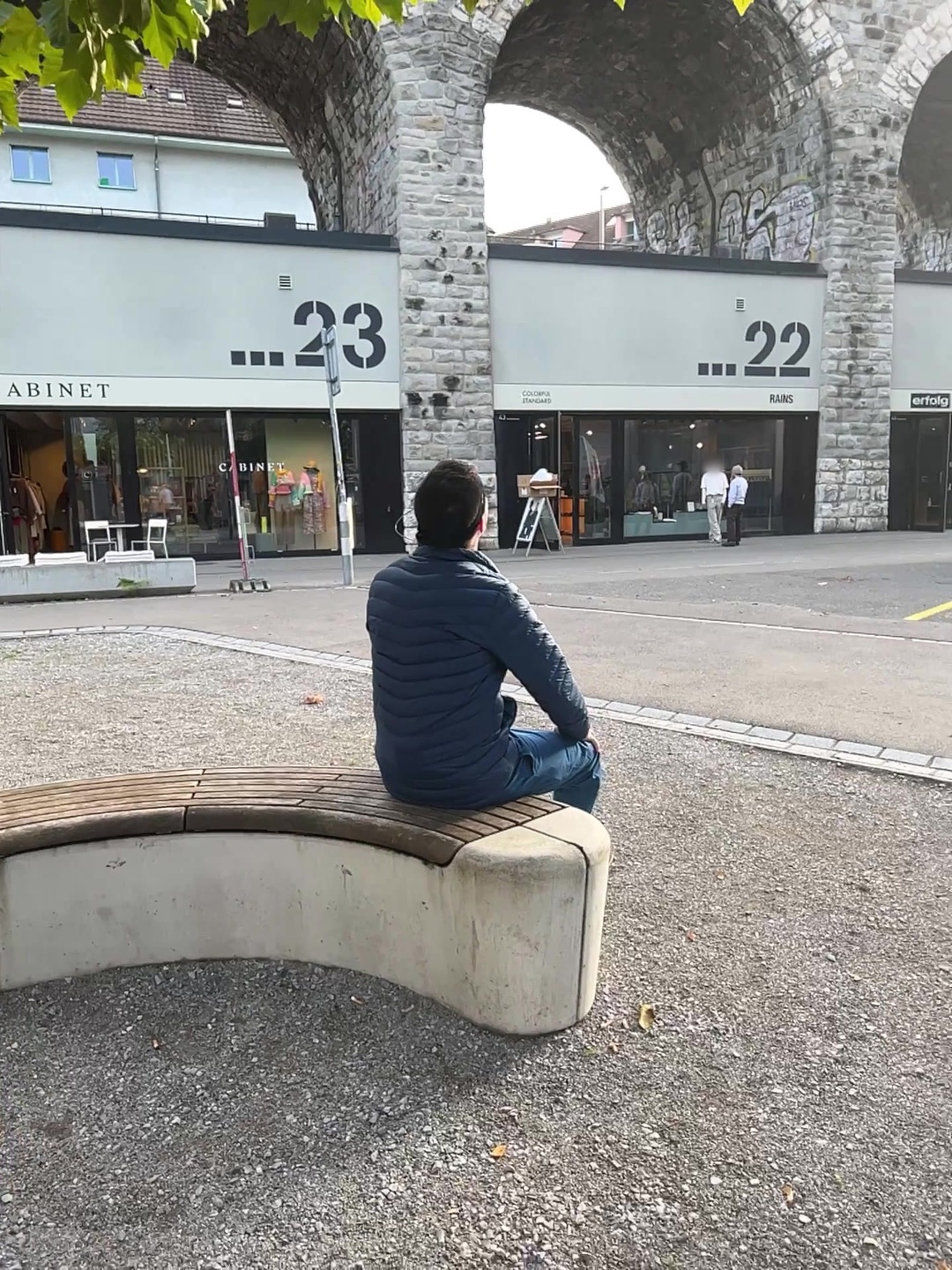}
        \end{subfigure} &
        \begin{subfigure}{\linewidth}
            \includegraphics[trim={0px 0px 0px 0px},clip,width=\textwidth]{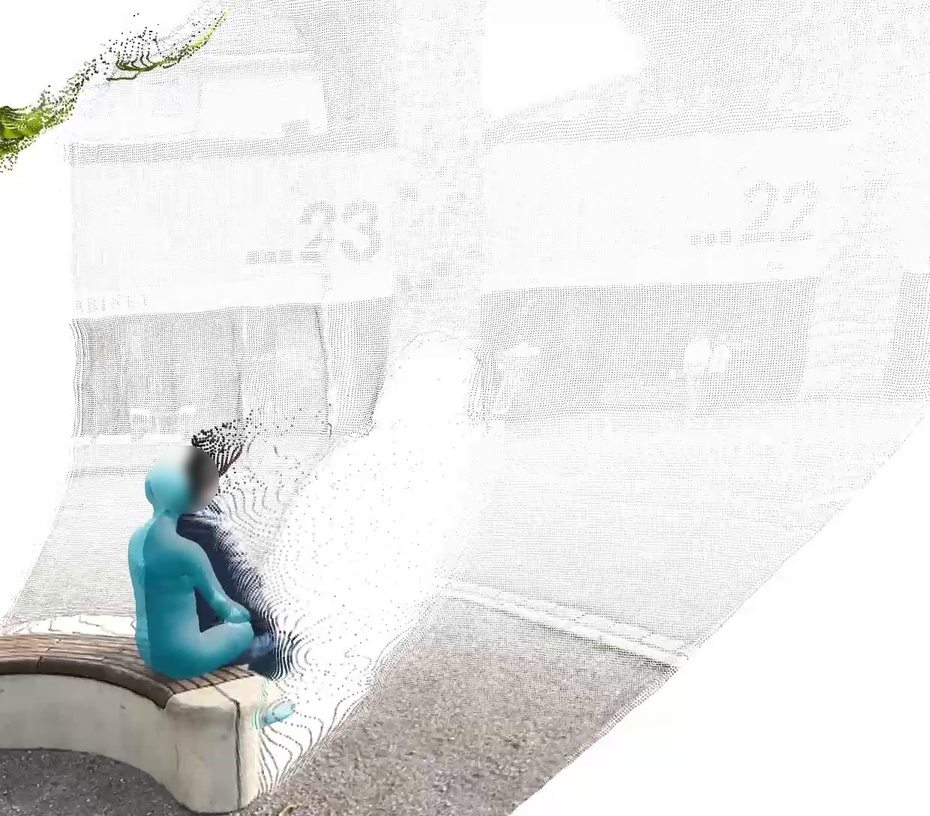}
        \end{subfigure} &
        \begin{subfigure}{\linewidth}
            \includegraphics[trim={0px 0px 375px 0px},clip,width=\textwidth]{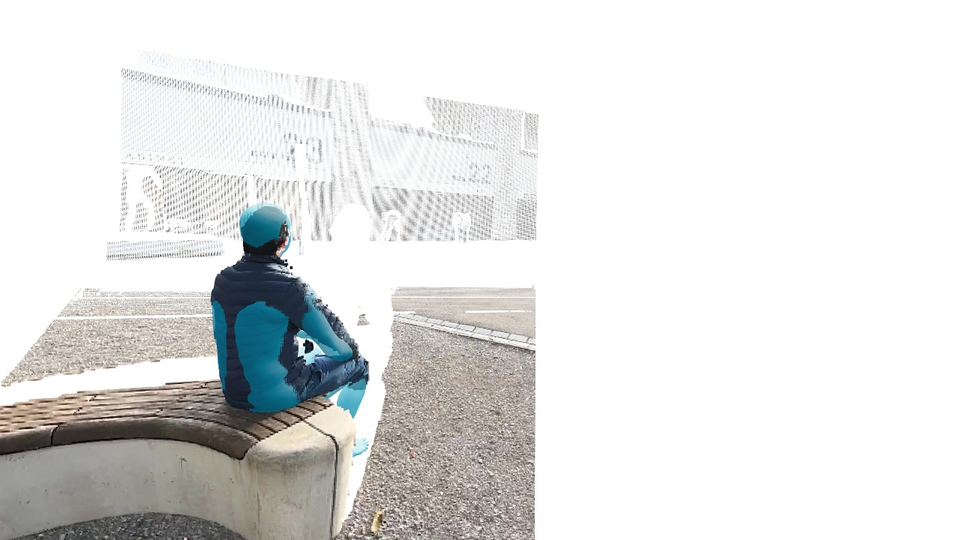}
        \end{subfigure} \\ [1ex]

        \begin{subfigure}{\linewidth}
            \includegraphics[trim={0 180px 0 180px},clip,width=\textwidth]{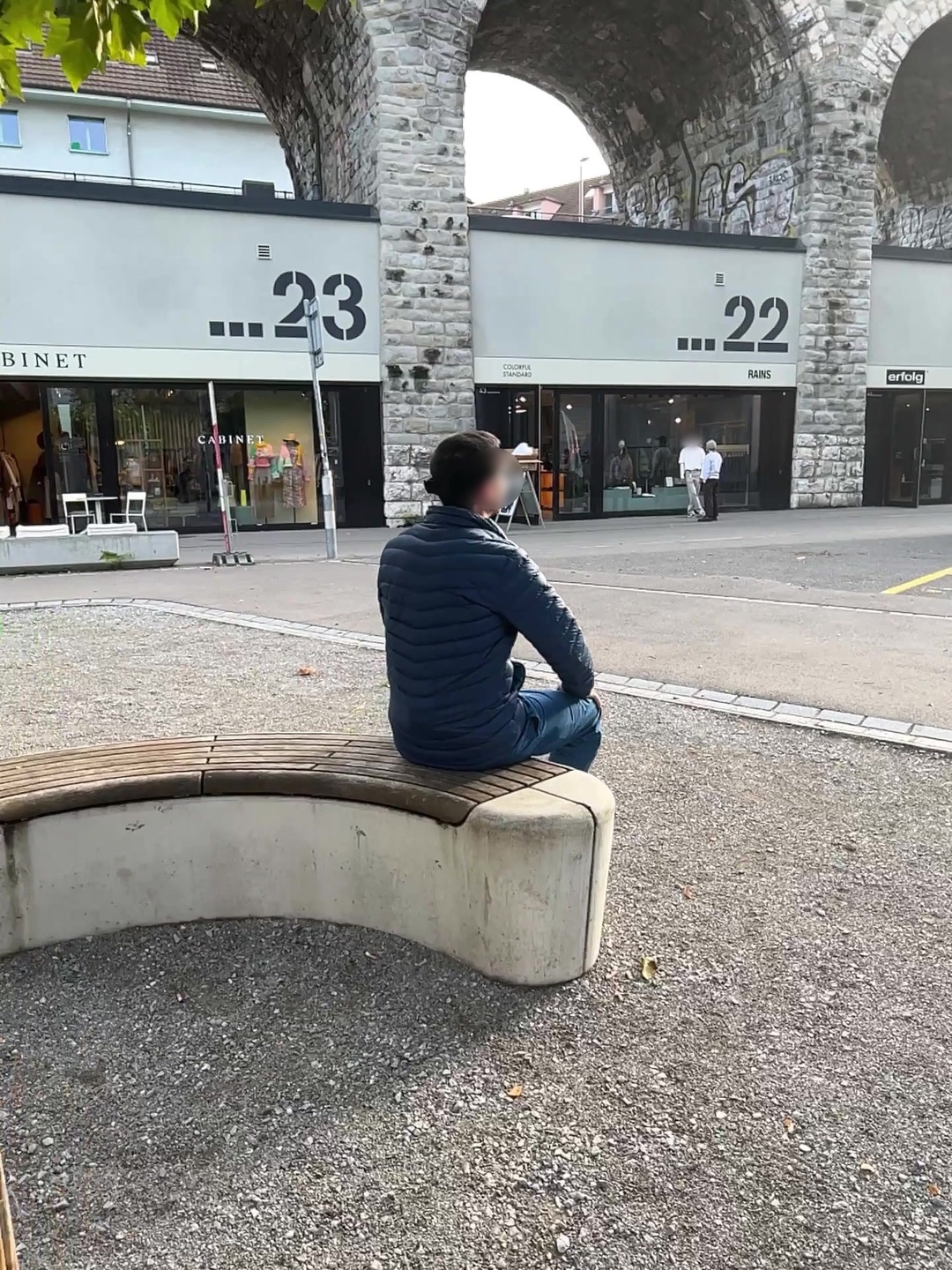}
        \end{subfigure} &
        \begin{subfigure}{\linewidth}
            \includegraphics[trim={0px 0px 0px 0px},clip,width=\textwidth]{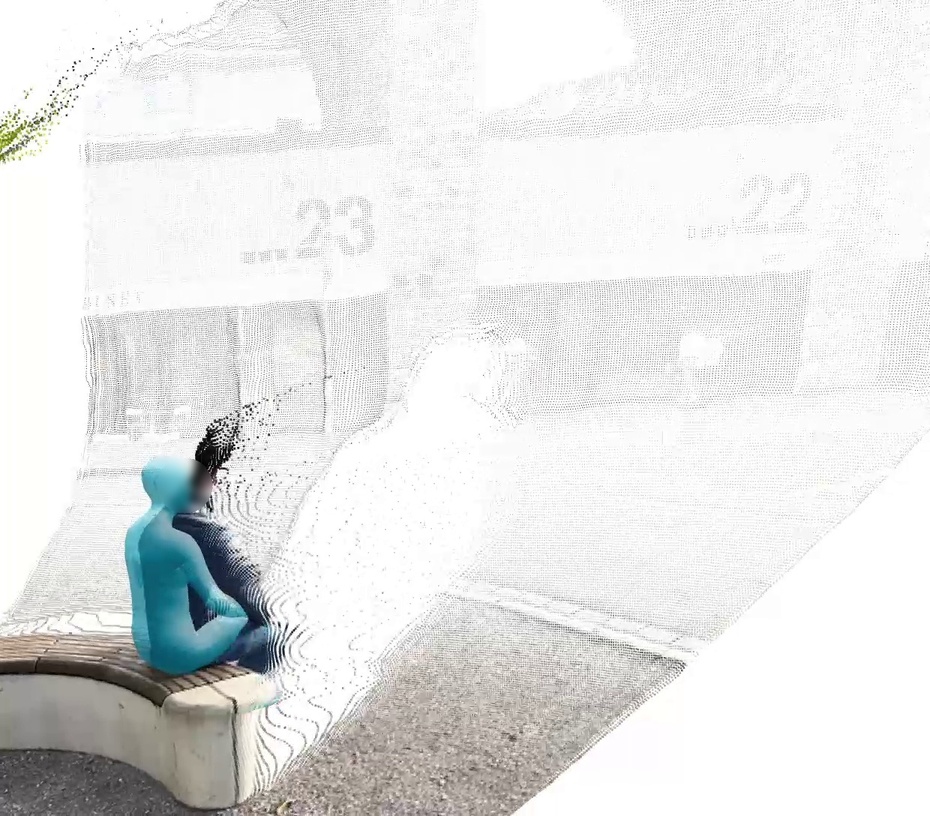}
        \end{subfigure} &
        \begin{subfigure}{\linewidth}
            \includegraphics[trim={0px 0px 375px 0px},clip,width=\textwidth]{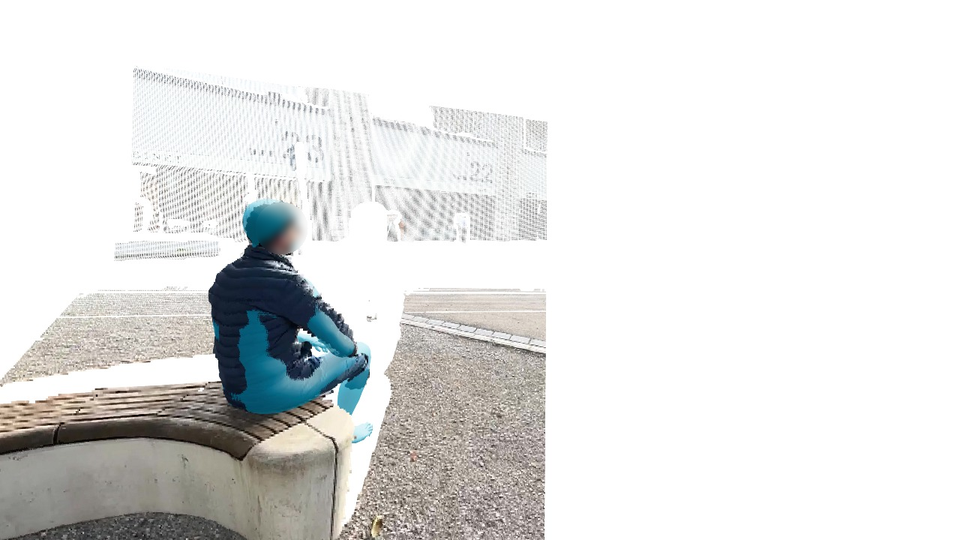}
        \end{subfigure} \\ [1ex]

        \begin{subfigure}{\linewidth}
            \includegraphics[trim={0 180px 0 180px},clip,width=\textwidth]{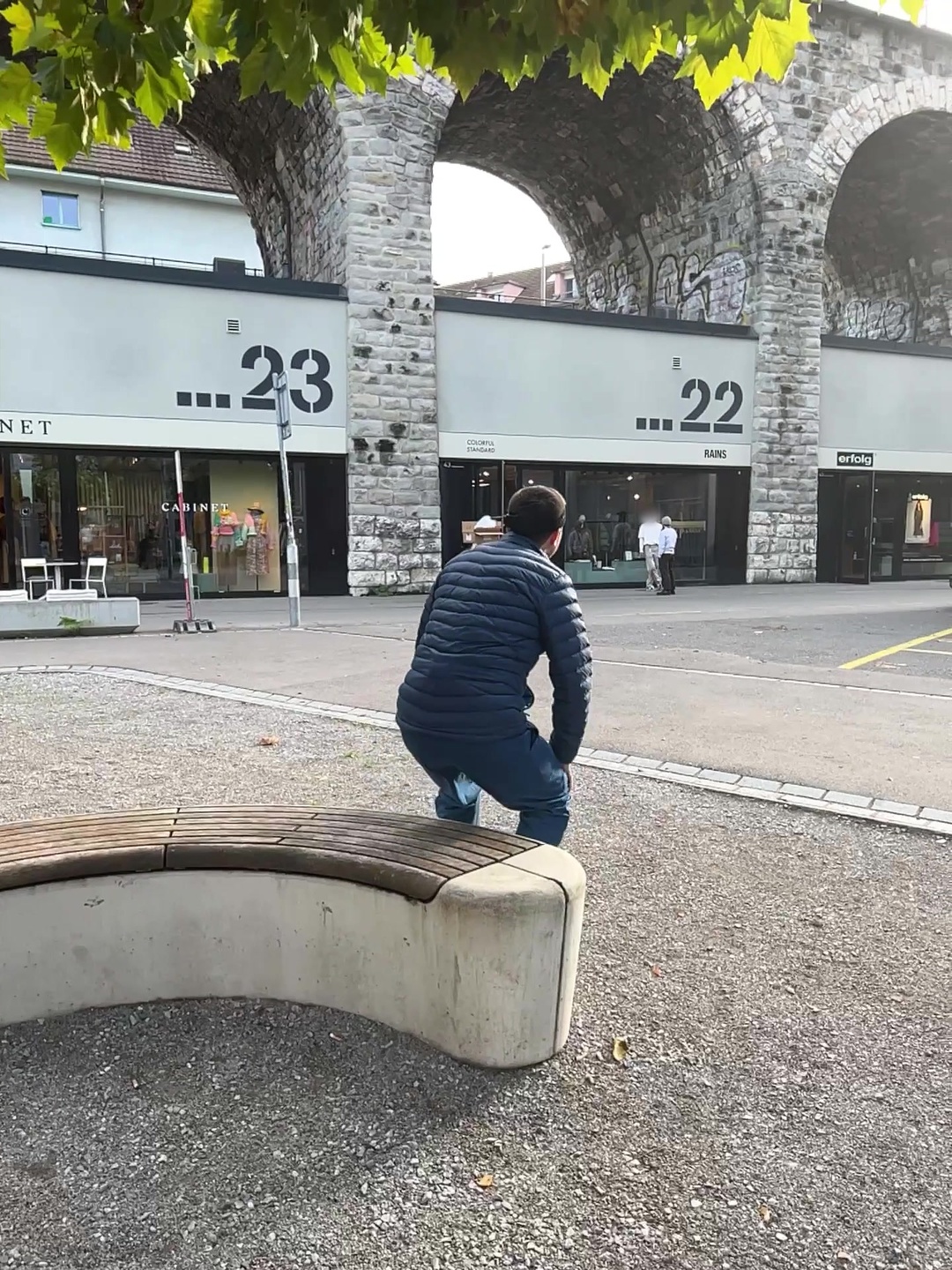}
        \end{subfigure} &
        \begin{subfigure}{\linewidth}
            \includegraphics[trim={0px 0px 0px 0px},clip,width=\textwidth]{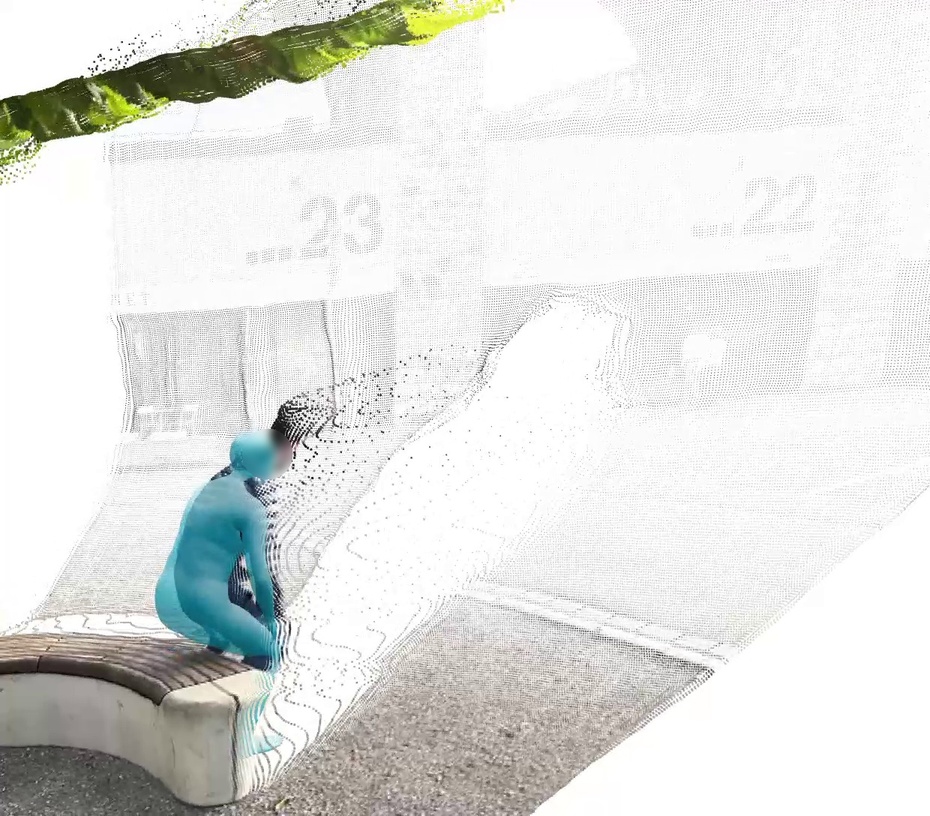}
        \end{subfigure} &
        \begin{subfigure}{\linewidth}
            \includegraphics[trim={0px 0px 375px 0px},clip,width=\textwidth]{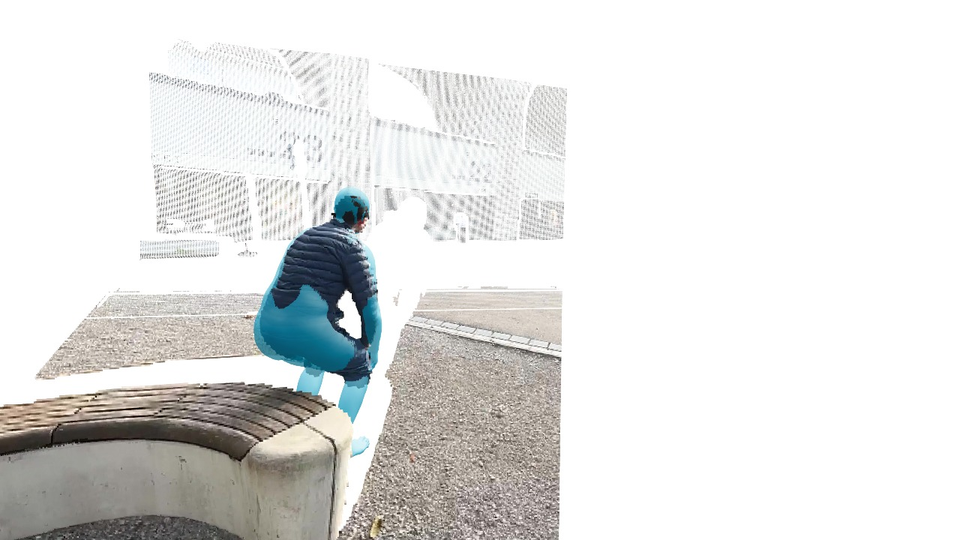}
        \end{subfigure} \\ [1ex]   
    \end{tabular}
    \end{adjustbox}
    
    \label{fig:qualitative_P4_36}
    
    \end{minipage}
    \caption{\textbf{Qualitative Comparison on EMDB2.} Columns show the reference image, the Human3R reconstruction, and our full method (\METHOD).}
    \label{fig:qualitative_supp1}
\end{figure*}

\begin{figure*}[t]
    \centering
    \begin{minipage}[t]{0.49\textwidth}
    \centering
    \setlength{\tabcolsep}{2pt}
    \begin{adjustbox}{max width=\linewidth,max totalheight=0.97\textheight,center}
    \begin{tabular}{@{}M{0.30\linewidth} M{0.30\linewidth} M{0.30\linewidth}@{}} 
        \textbf{Ref. Image} & \textbf{Human3R} & \textbf{\METHOD} \\ [1ex]


        

        \begin{subfigure}{\linewidth}
            \includegraphics[trim={0 180px 0 180px},clip,width=\textwidth]{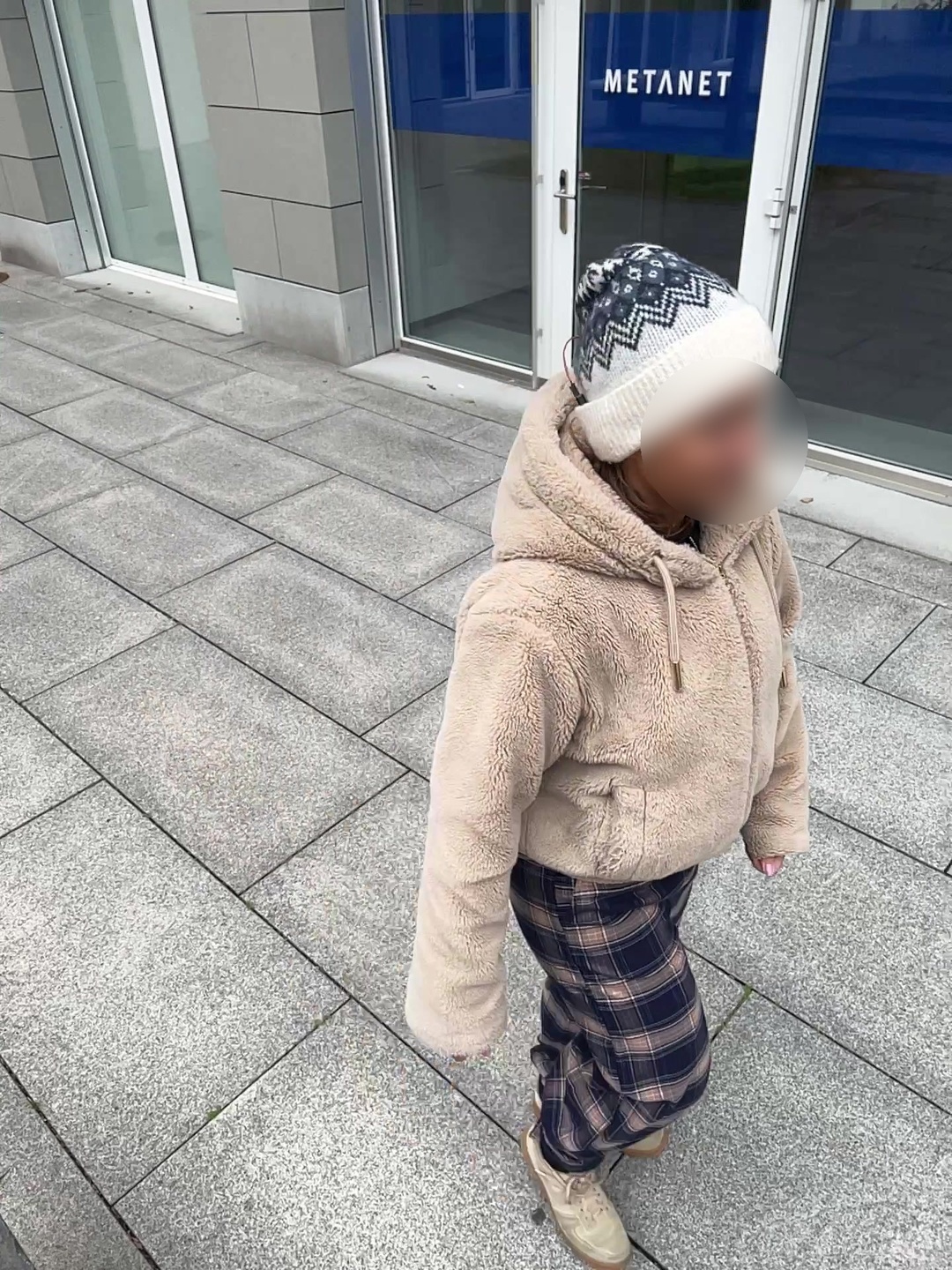}
        \end{subfigure} &
        \begin{subfigure}{\linewidth}
            \includegraphics[trim={0px 375px 600px 0px},clip,width=\textwidth]{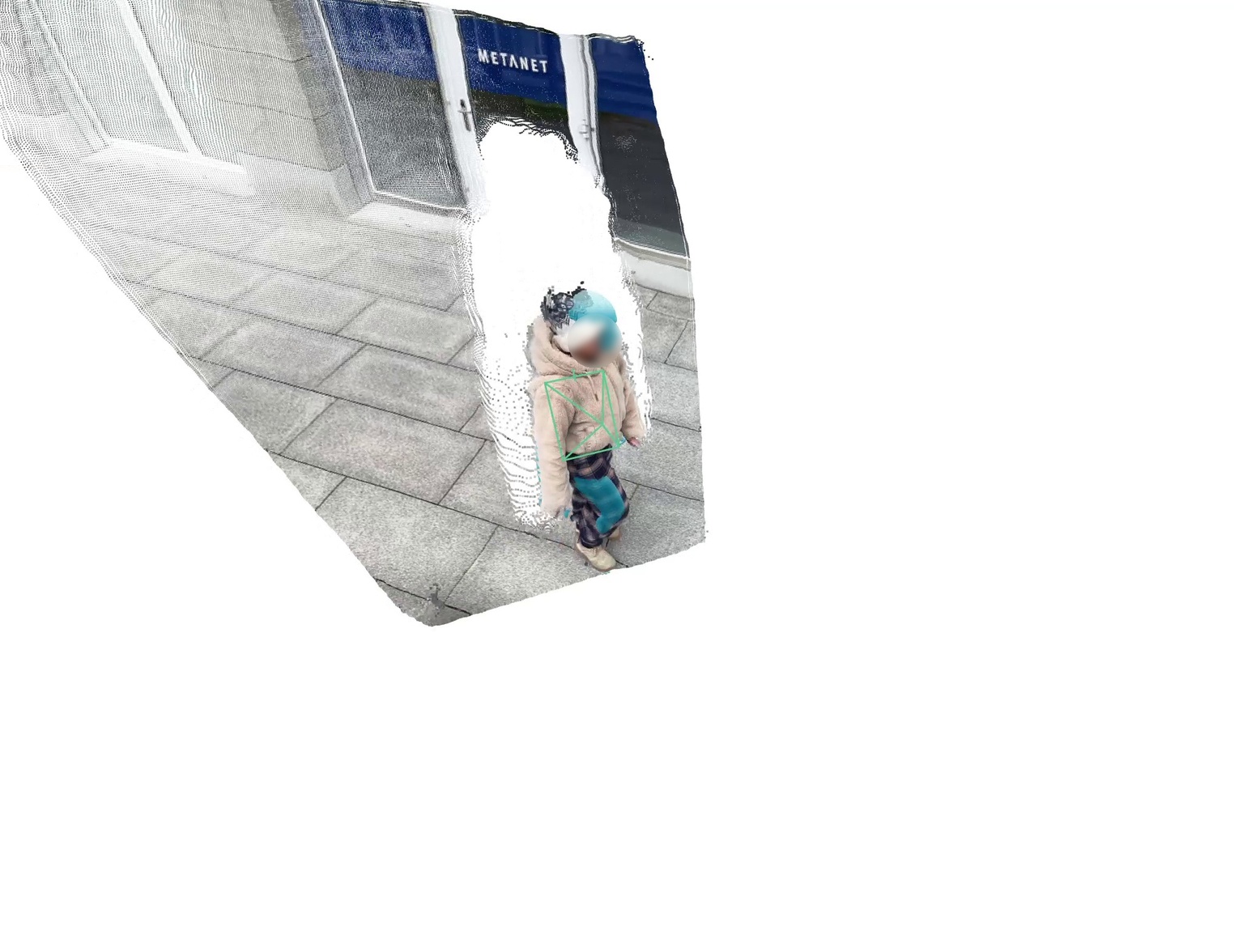}
        \end{subfigure} &
        \begin{subfigure}{\linewidth}
            \includegraphics[trim={0px 150px 450px 0px},clip,width=\textwidth]{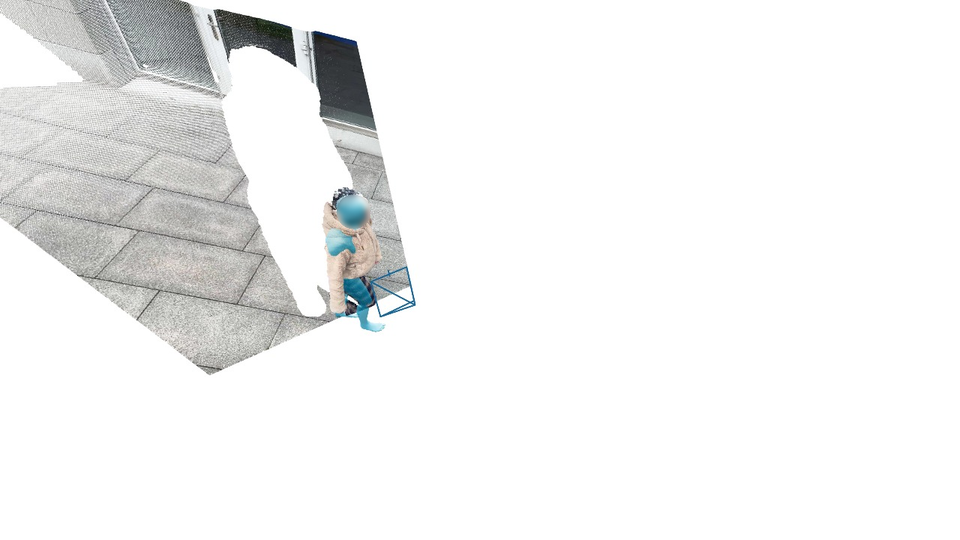}
        \end{subfigure} \\ [1ex]
        
        \begin{subfigure}{\linewidth}
            \includegraphics[trim={0 180px 0 180px},clip,width=\textwidth]{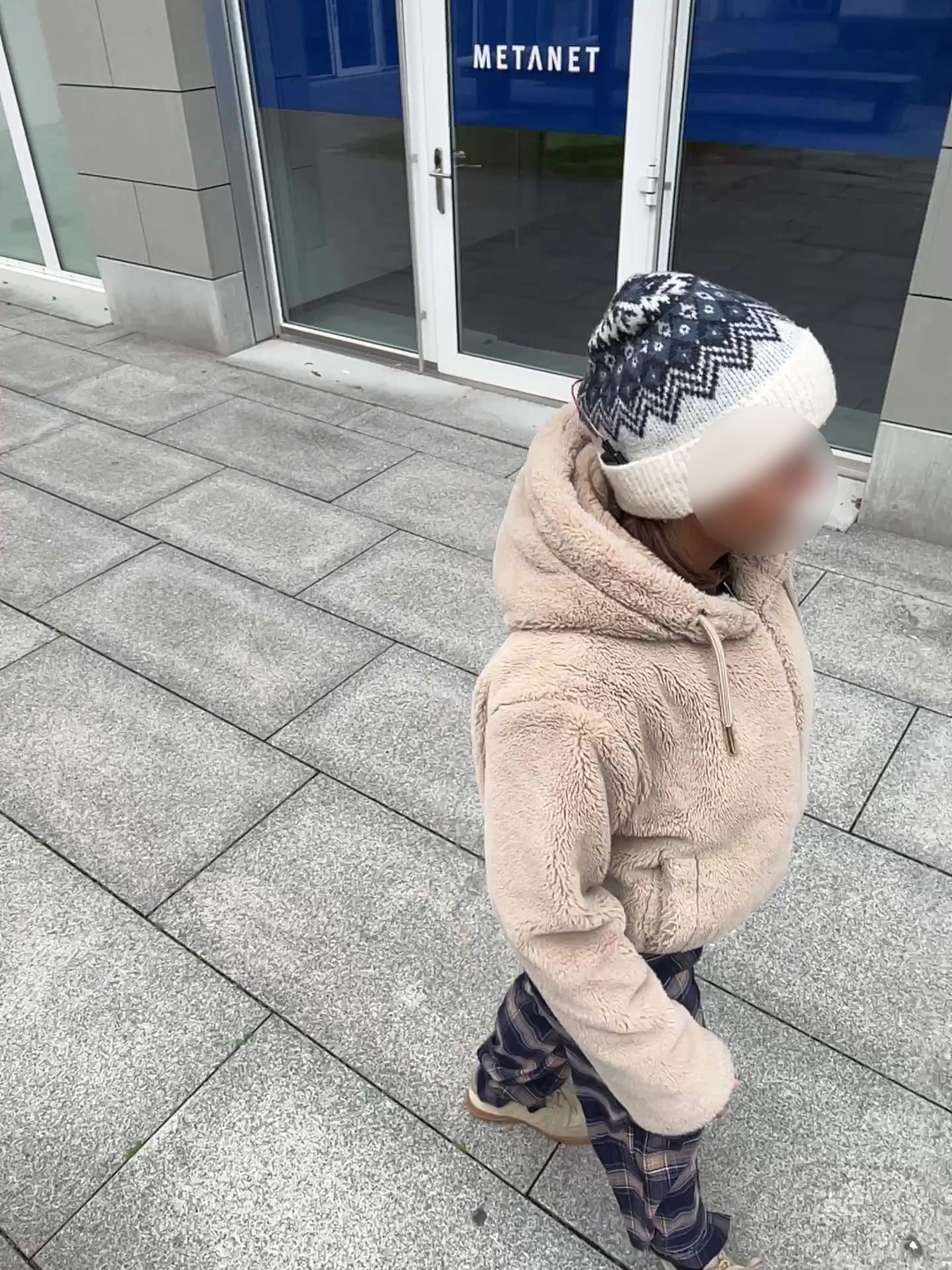}
        \end{subfigure} &
        \begin{subfigure}{\linewidth}
            \includegraphics[trim={150px 375px 525px 0px},clip,width=\textwidth]{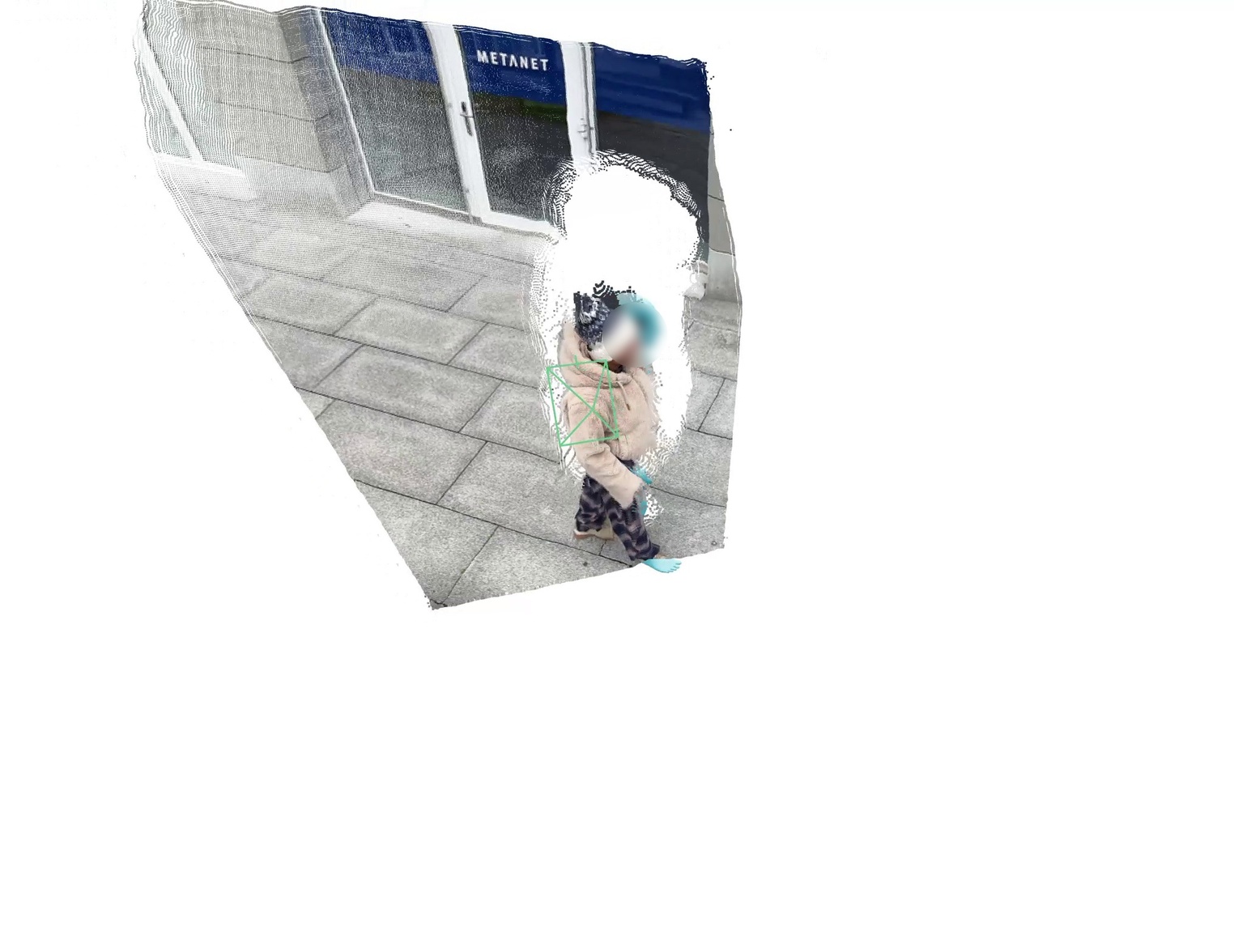}
        \end{subfigure} &
        \begin{subfigure}{\linewidth}
            \includegraphics[trim={0px 150px 450px 0px},clip,width=\textwidth]{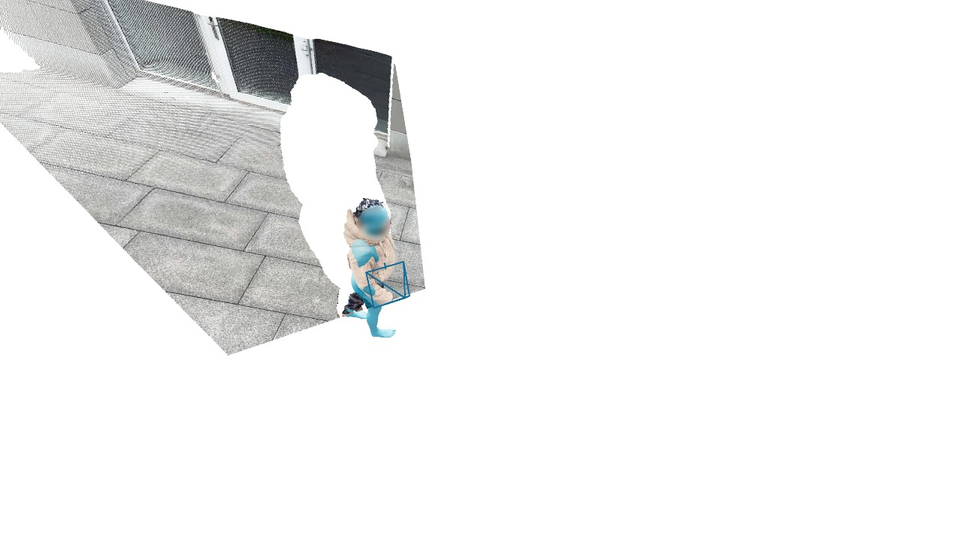}
        \end{subfigure} \\ [1ex]

        \begin{subfigure}{\linewidth}
            \includegraphics[trim={0 180px 0 180px},clip,width=\textwidth]{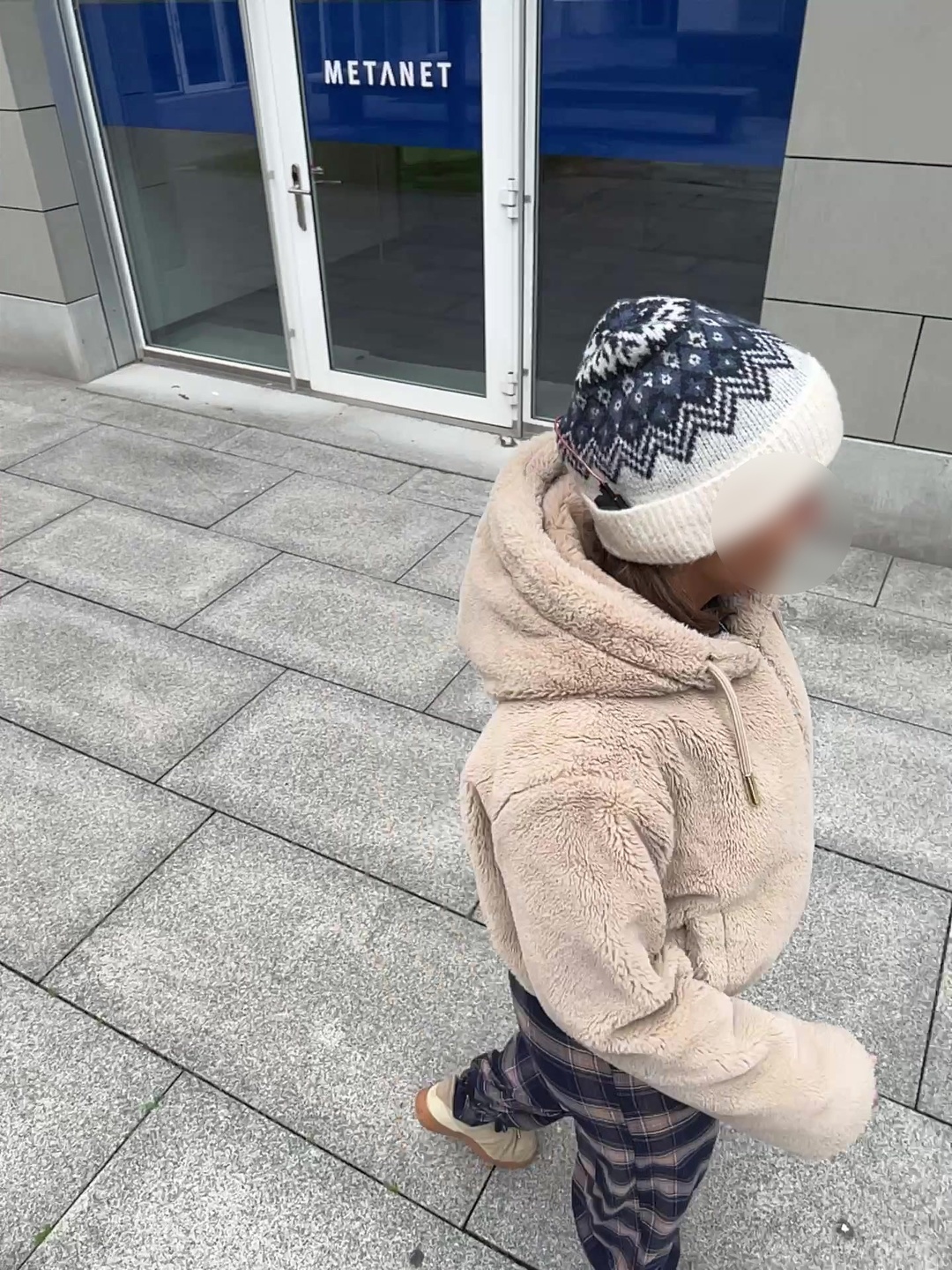}
        \end{subfigure} &
        \begin{subfigure}{\linewidth}
            \includegraphics[trim={412.5px 375px 412.5px 0px},clip,width=\textwidth]{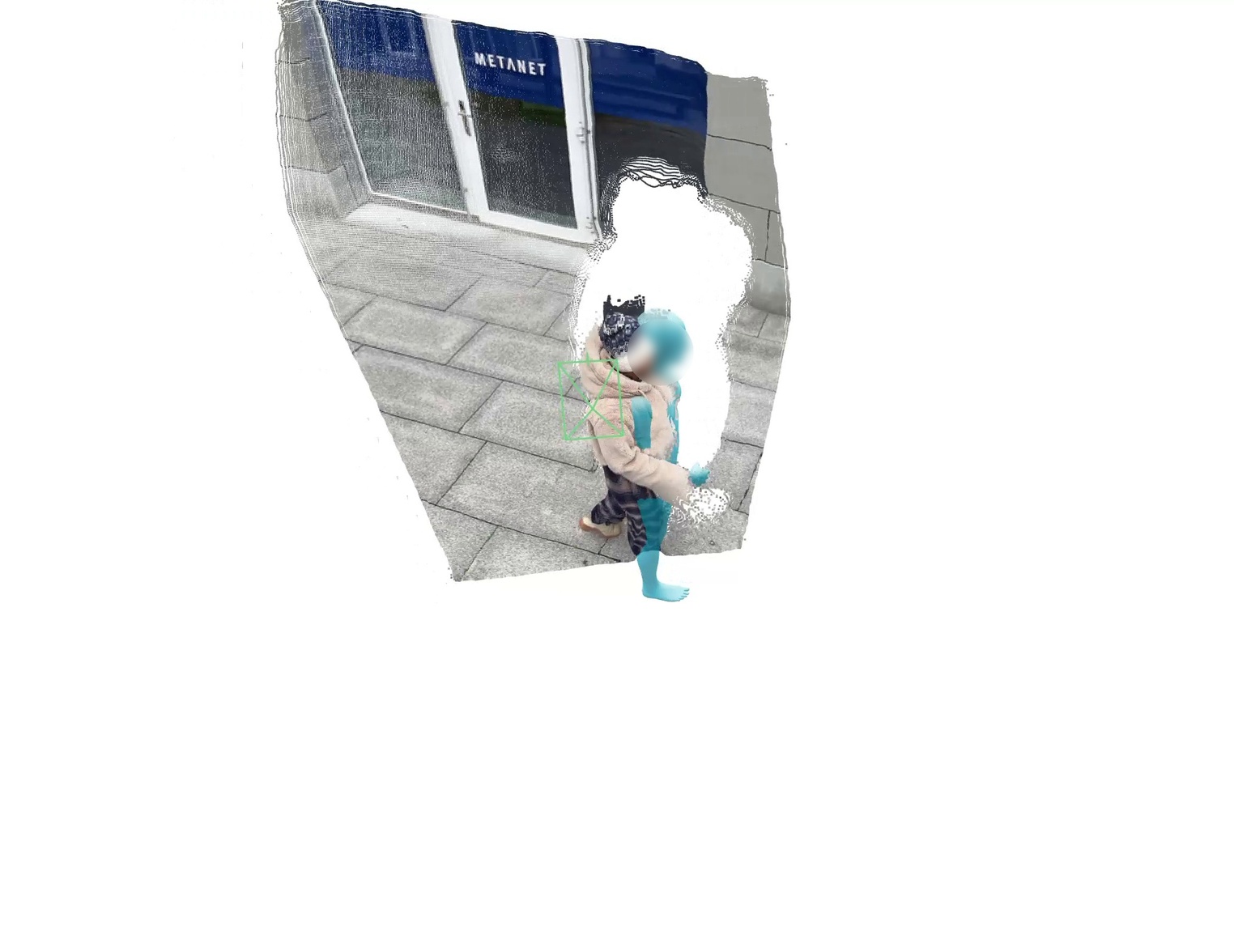}
        \end{subfigure} &
        \begin{subfigure}{\linewidth}
            \includegraphics[trim={187.5px 150px 412.5px 75px},clip,width=\textwidth]{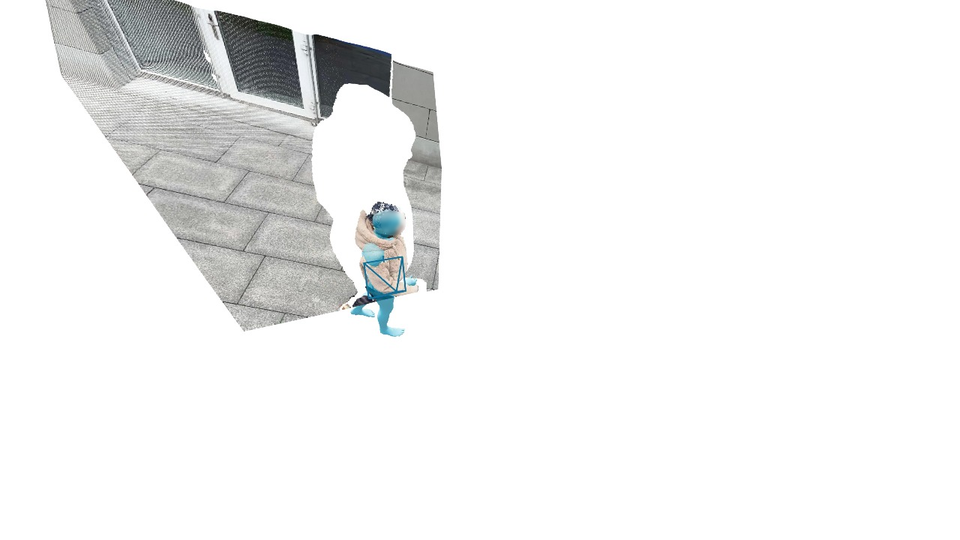}
        \end{subfigure} \\ [1ex]
        
        \begin{subfigure}{\linewidth}
            \includegraphics[trim={0 180px 0 180px},clip,width=\textwidth]{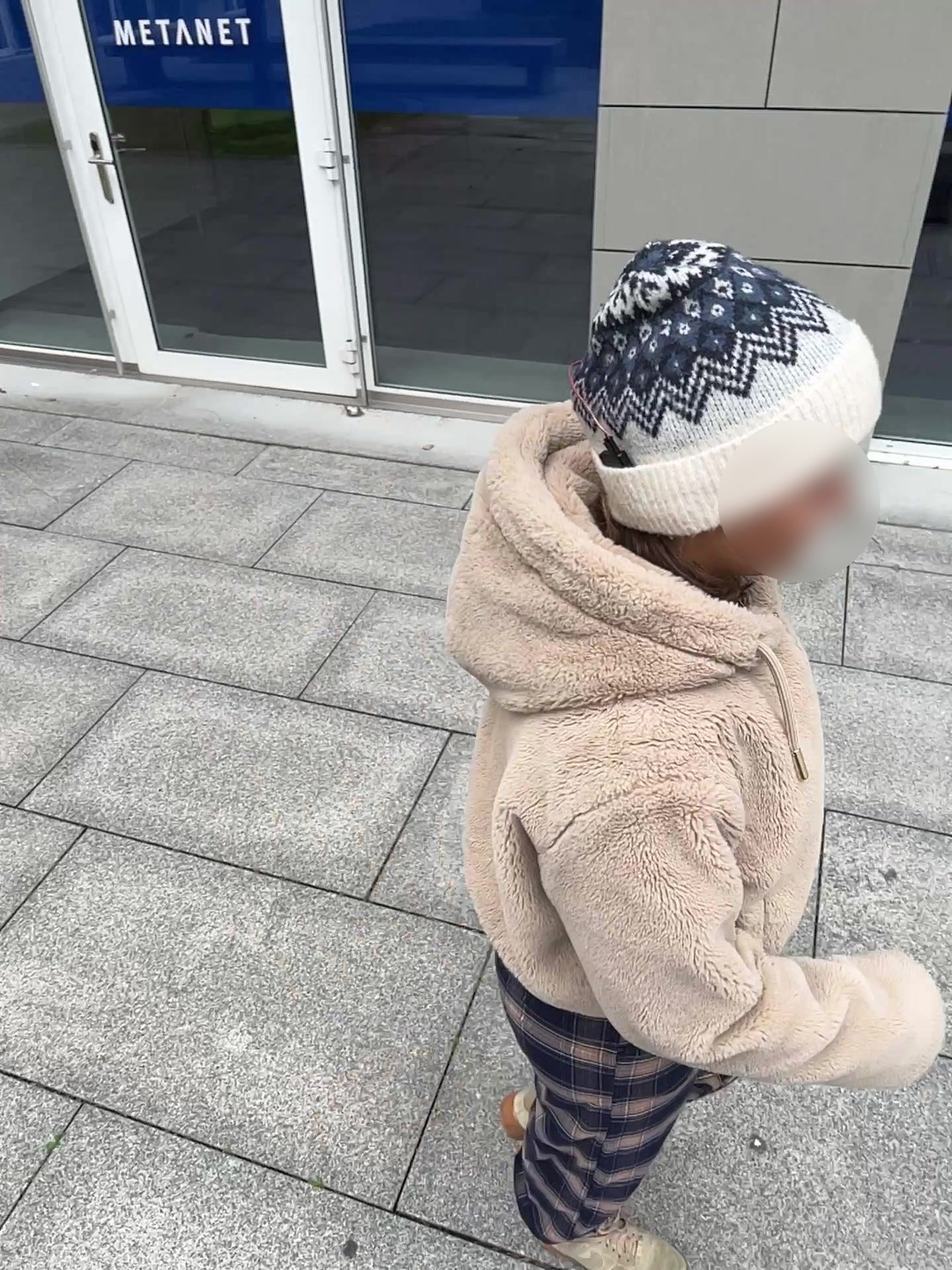}
        \end{subfigure} &
        \begin{subfigure}{\linewidth}
            \includegraphics[trim={412.5px 375px 412.5px 0px},clip,width=\textwidth]{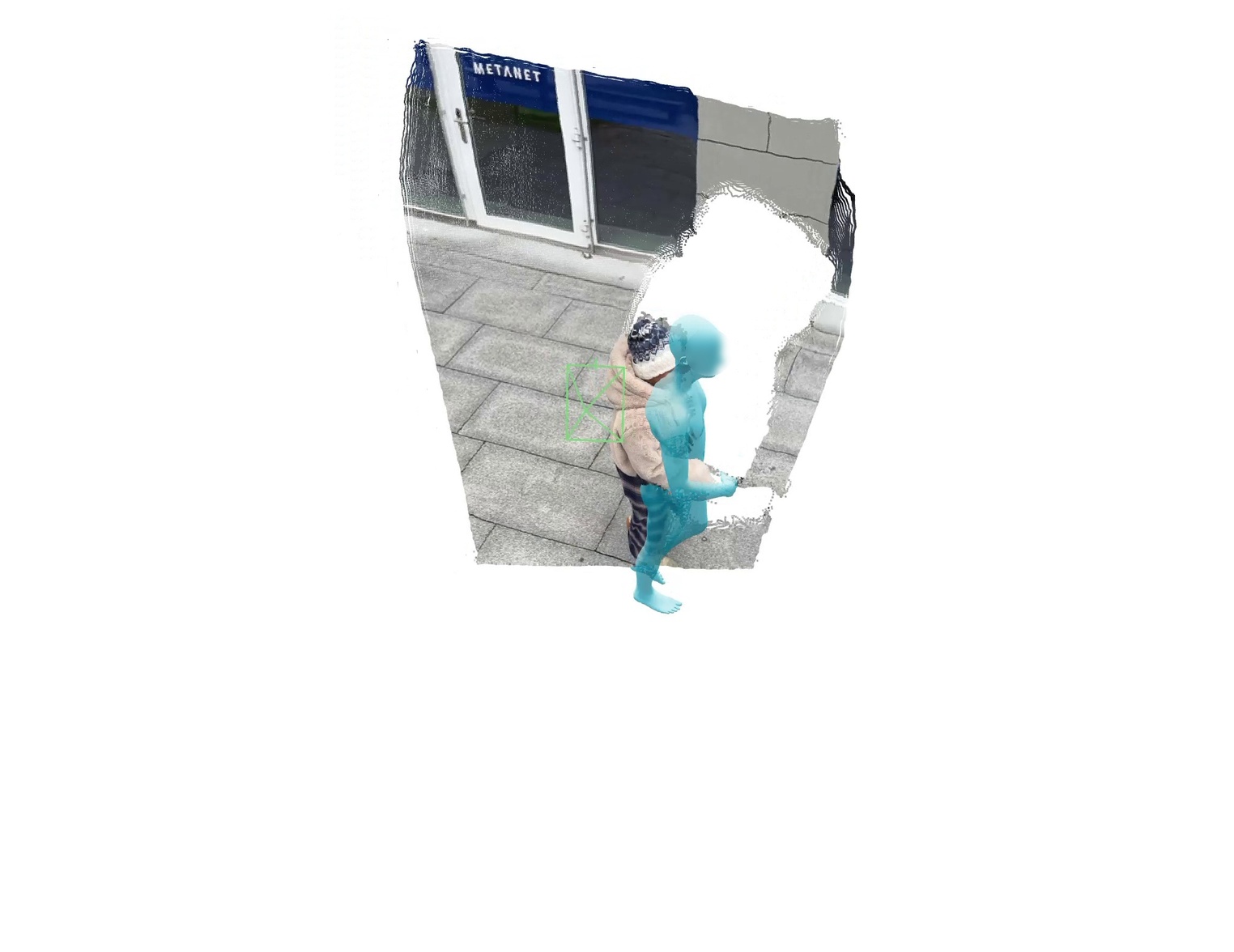}
        \end{subfigure} &
        \begin{subfigure}{\linewidth}
            \includegraphics[trim={187.5px 150px 412.5px 75px},clip,width=\textwidth]{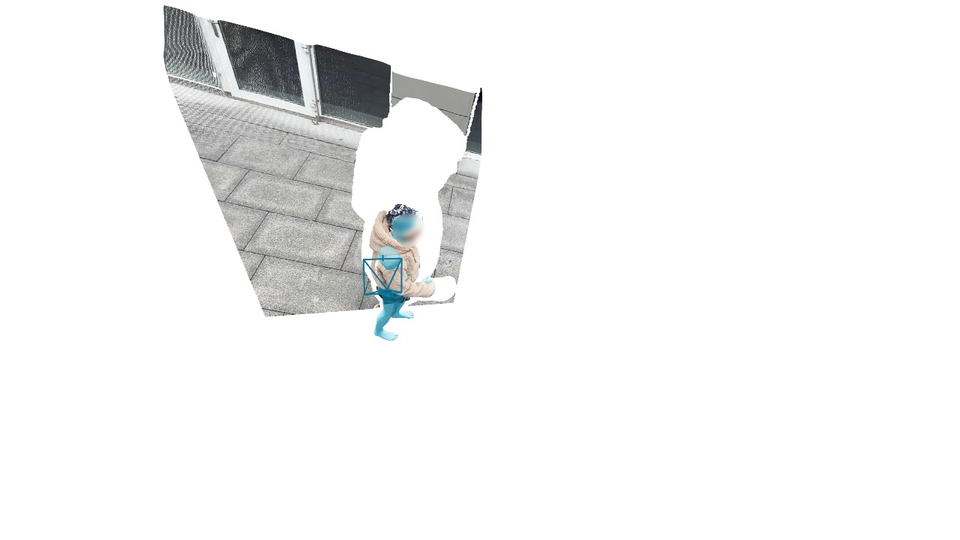}
        \end{subfigure} \\ [1ex]

        \begin{subfigure}{\linewidth}
            \includegraphics[trim={0 180px 0 180px},clip,width=\textwidth]{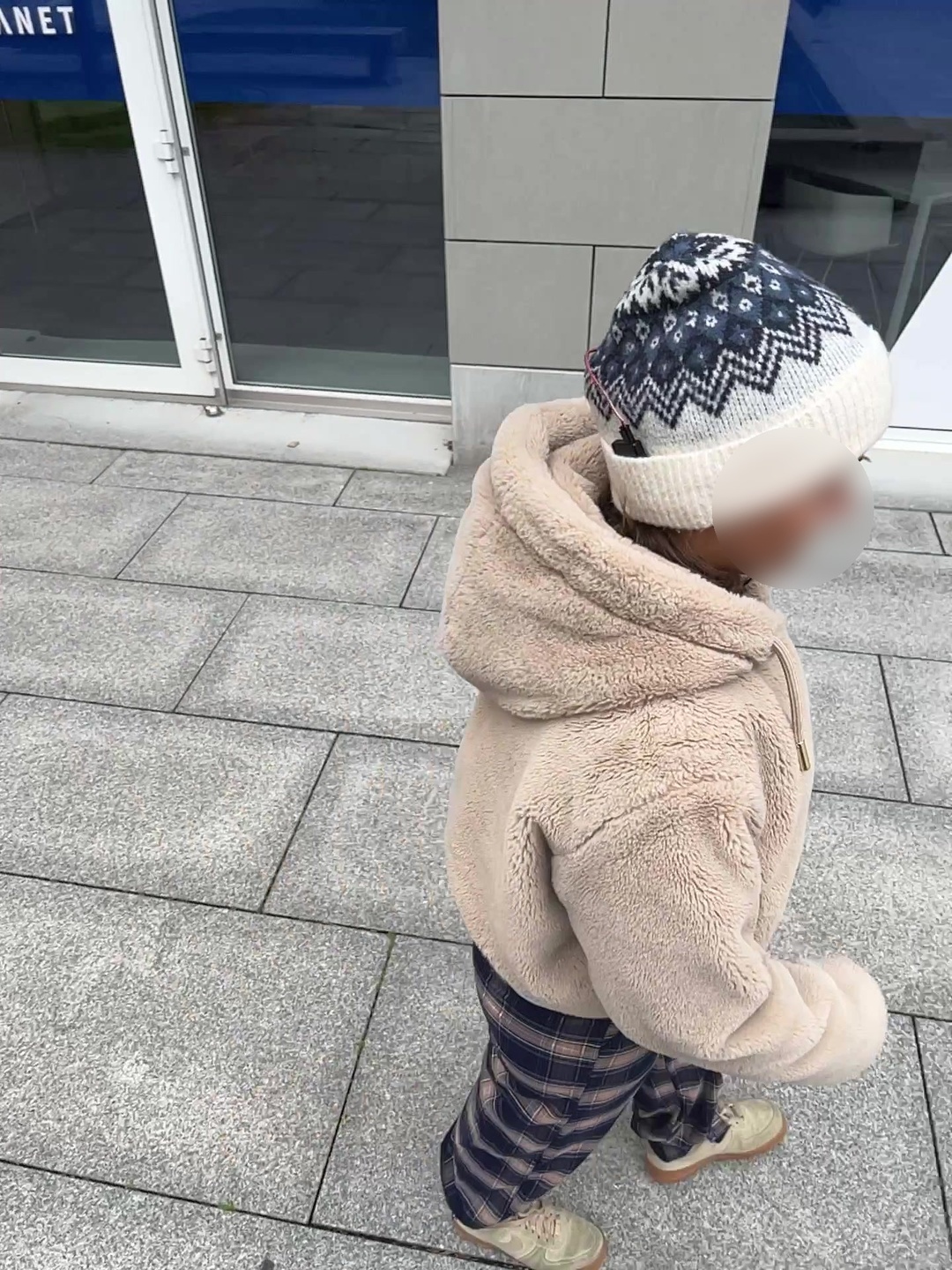}
        \end{subfigure} &
        \begin{subfigure}{\linewidth}
            \includegraphics[trim={450px 375px 300px 0px},clip,width=\textwidth]{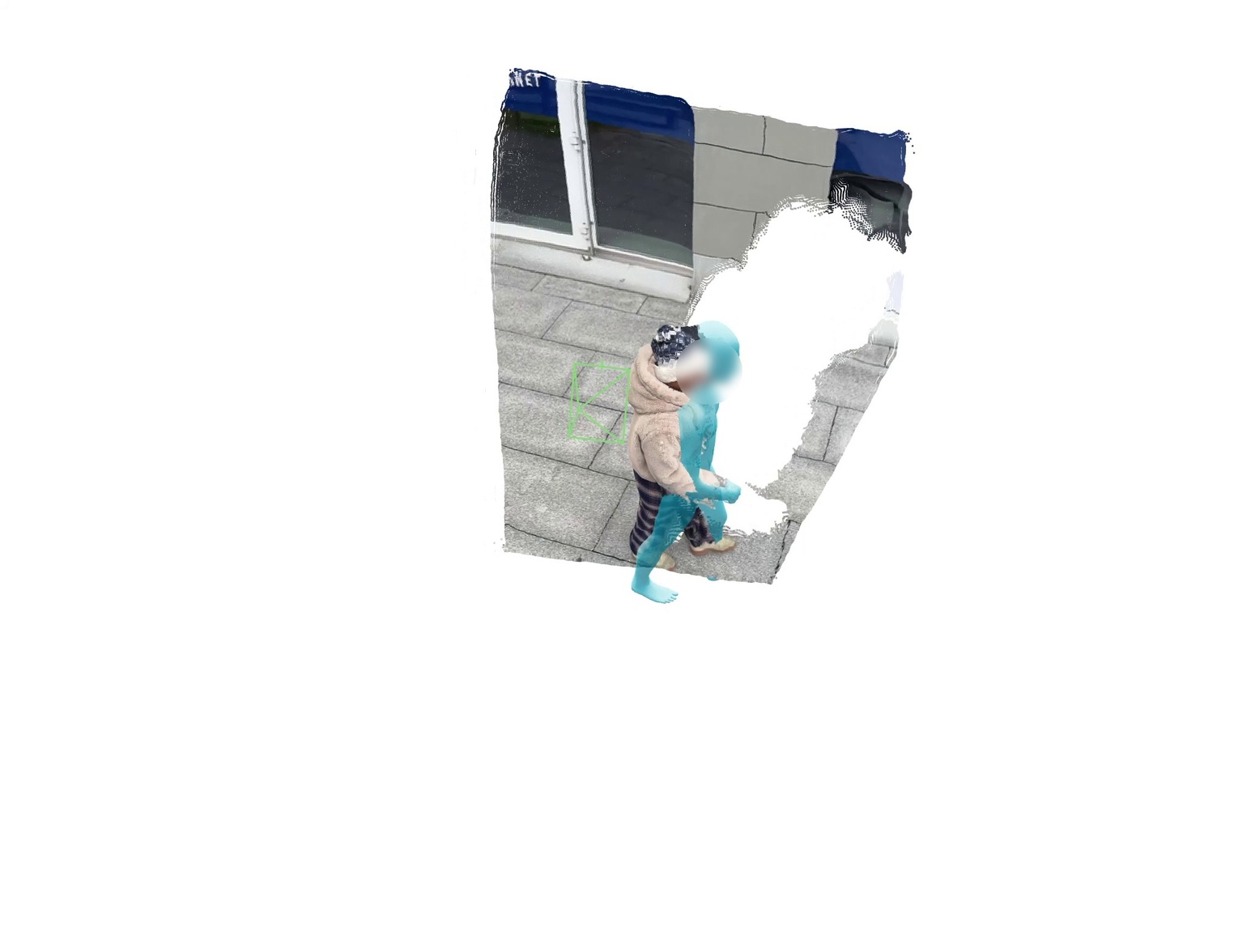}
        \end{subfigure} &
        \begin{subfigure}{\linewidth}
            \includegraphics[trim={225px 150px 375px 0px},clip,width=\textwidth]{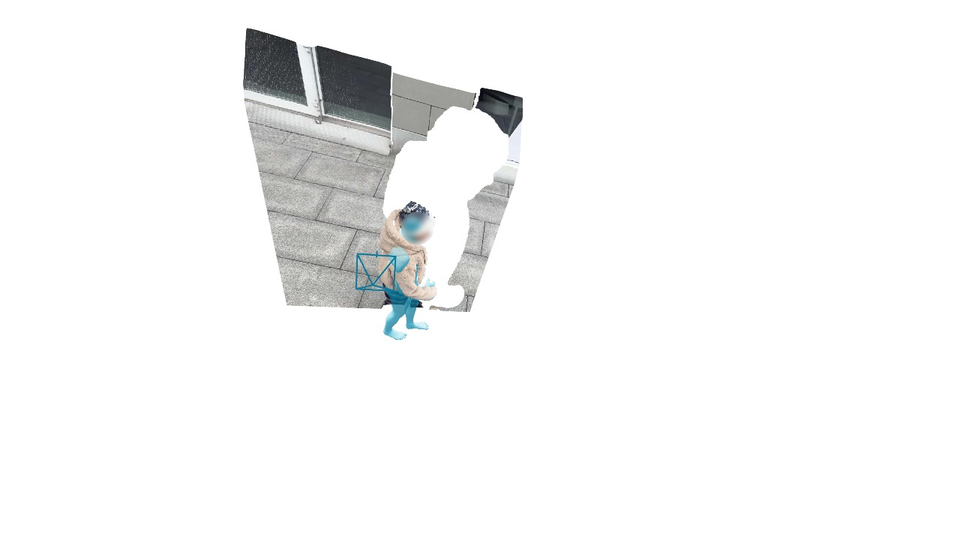}
        \end{subfigure} \\ [1ex]

        \begin{subfigure}{\linewidth}
            \includegraphics[trim={0 180px 0 180px},clip,width=\textwidth]{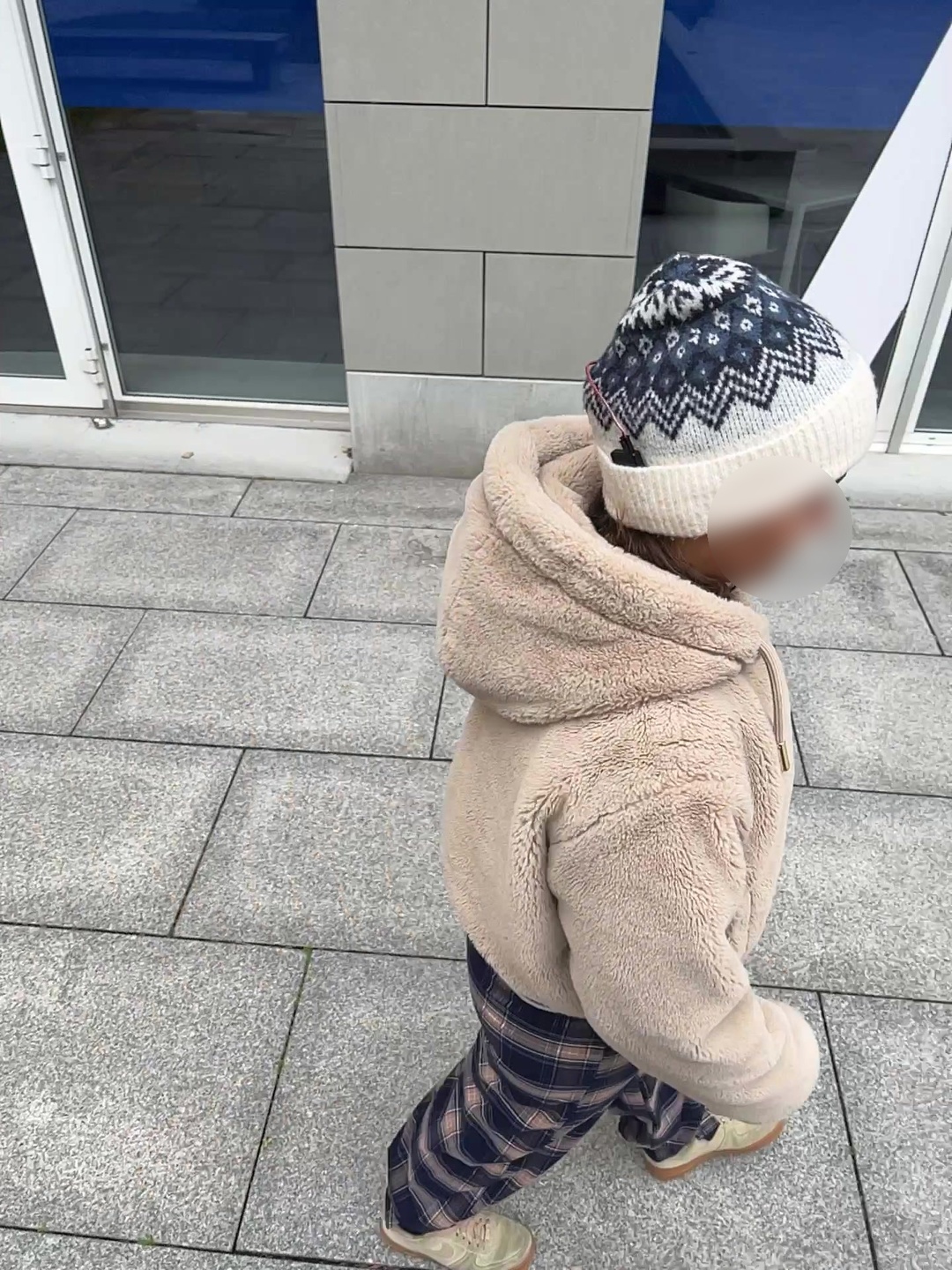}
        \end{subfigure} &
        \begin{subfigure}{\linewidth}
            \includegraphics[trim={450px 375px 300px 0px},clip,width=\textwidth]{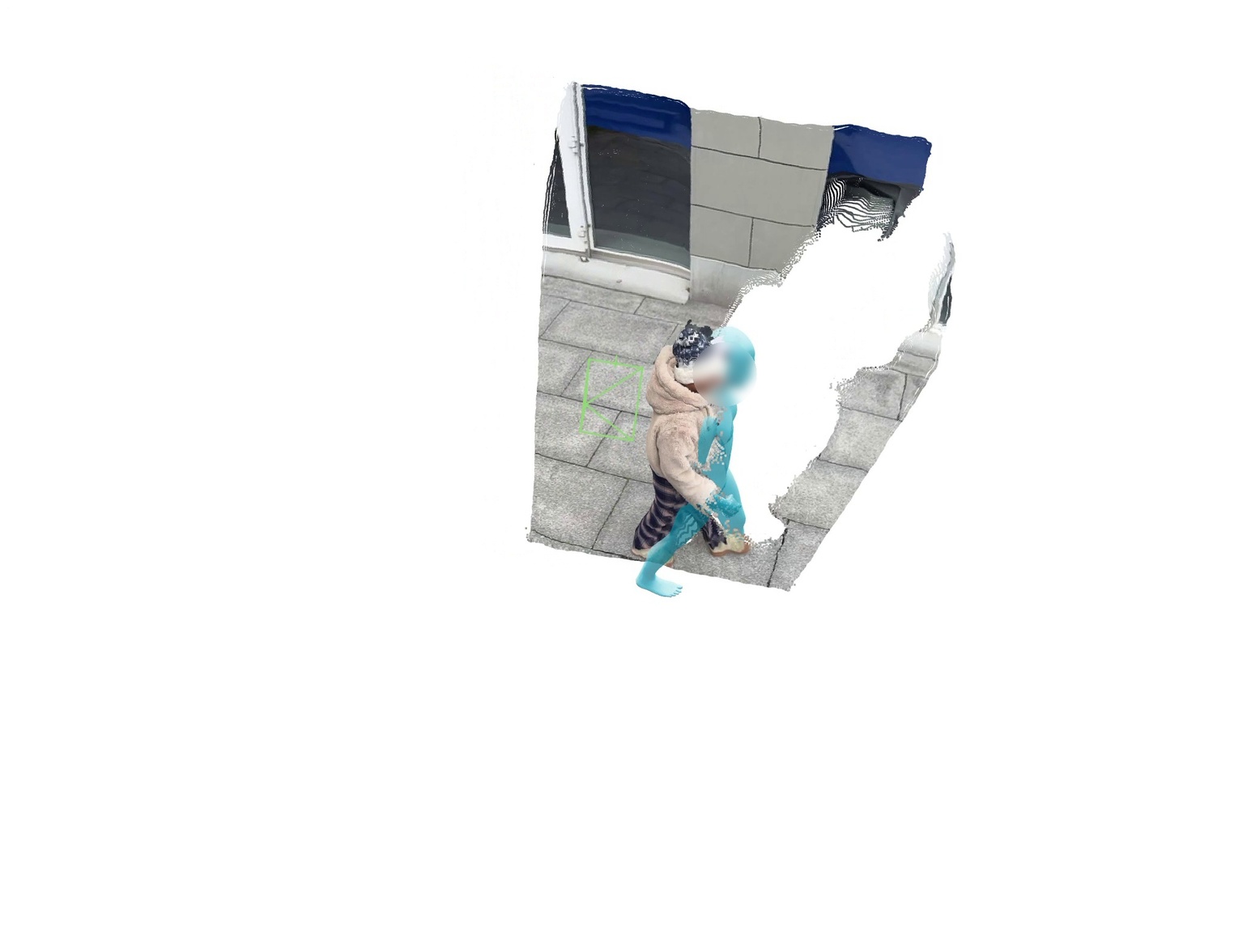}
        \end{subfigure} &
        \begin{subfigure}{\linewidth}
            \includegraphics[trim={300px 150px 300px 0px},clip,width=\textwidth]{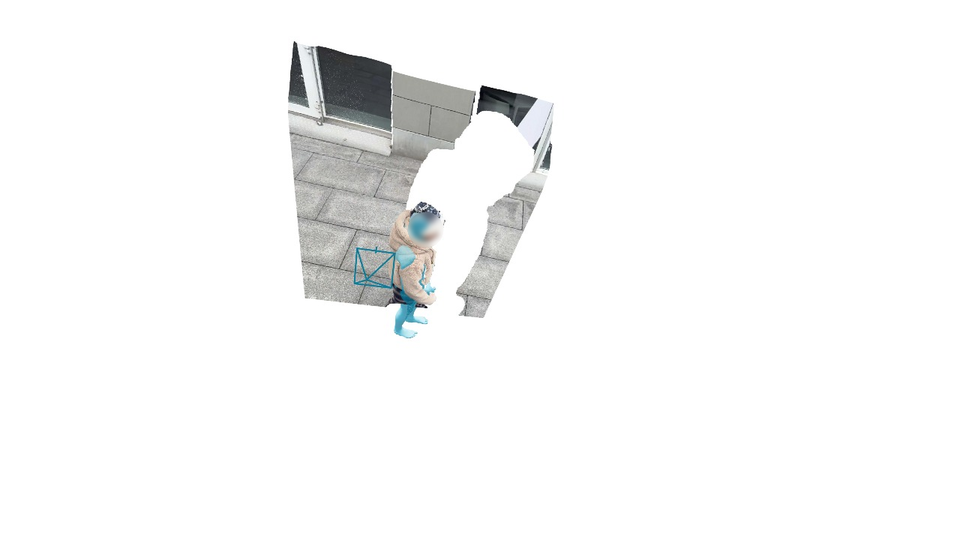}
        \end{subfigure} \\ [1ex]   
        
        \begin{subfigure}{\linewidth}
            \includegraphics[trim={0 180px 0 180px},clip,width=\textwidth]{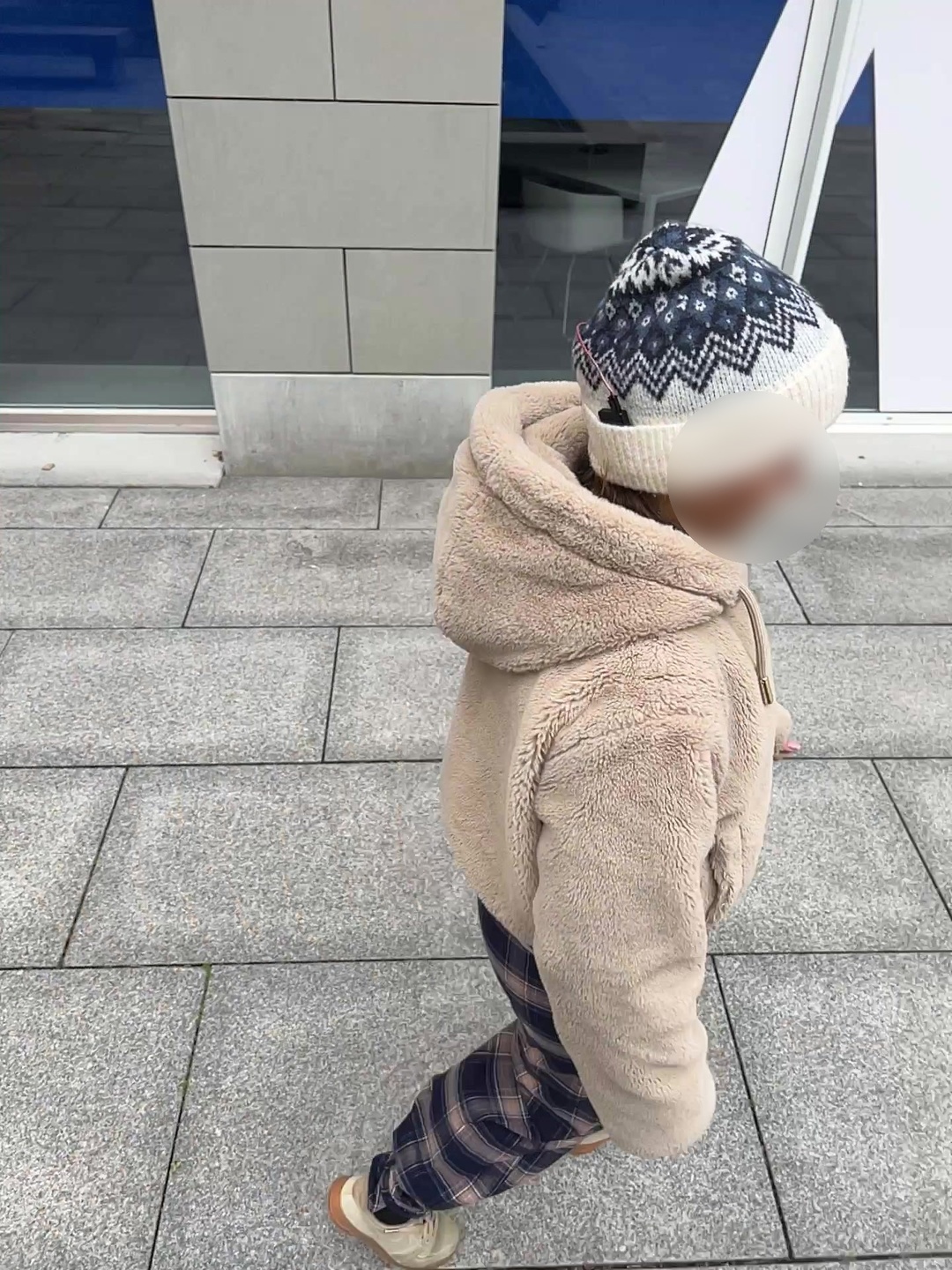}
        \end{subfigure} &
        \begin{subfigure}{\linewidth}
            \includegraphics[trim={450px 375px 300px 0px},clip,width=\textwidth]{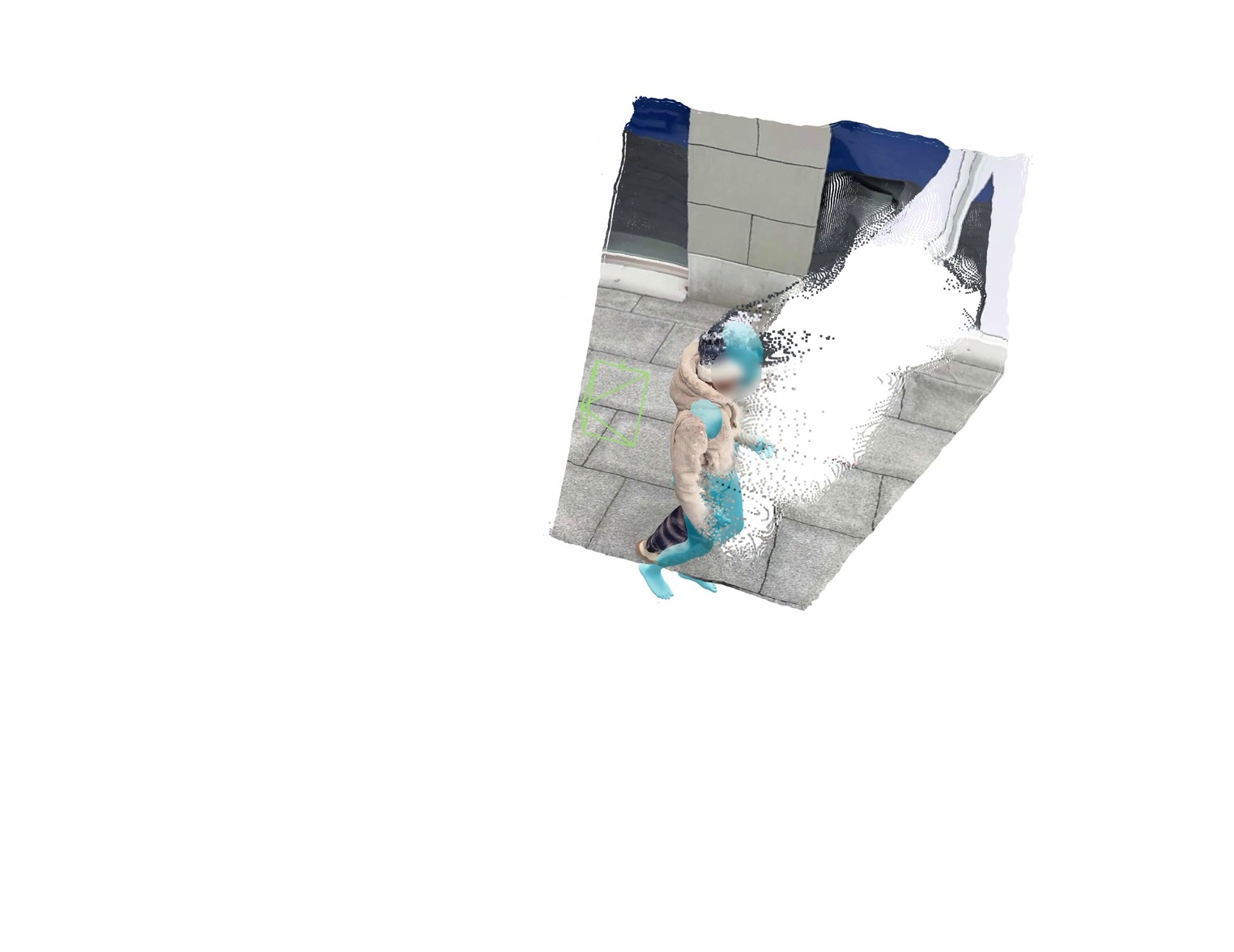}
        \end{subfigure} &
        \begin{subfigure}{\linewidth}
            \includegraphics[trim={300px 150px 300px 0px},clip,width=\textwidth]{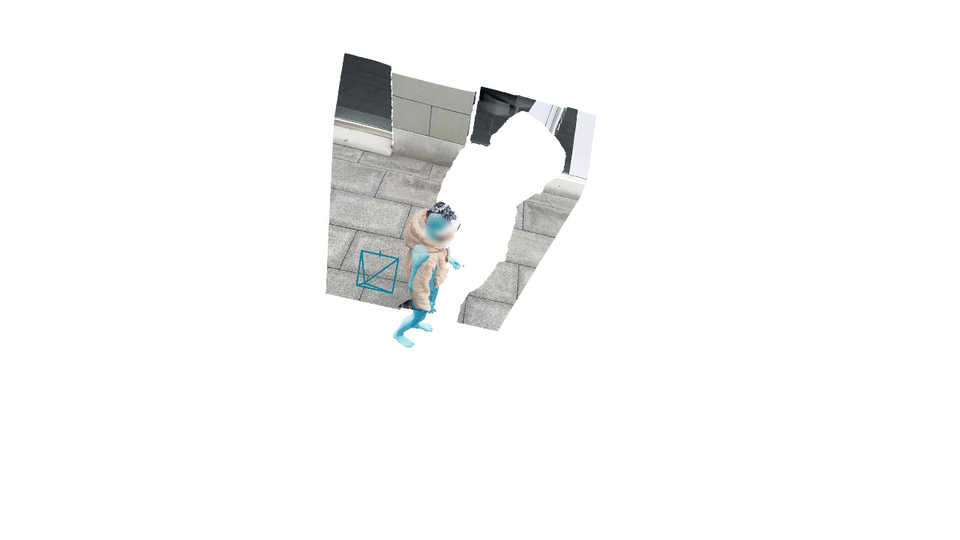}
        \end{subfigure} \\ [1ex]   
        
    \end{tabular}
    \end{adjustbox}
    
    \label{fig:qualitative_P7_55}
    
    \end{minipage}\hfill
    \begin{minipage}[t]{0.49\textwidth}
    \centering
    \setlength{\tabcolsep}{2pt}
    \begin{adjustbox}{max width=\linewidth,max totalheight=0.97\textheight,center}
    \begin{tabular}{@{}M{0.30\linewidth} M{0.30\linewidth} M{0.30\linewidth}@{}} 
        \textbf{Ref. Image} & \textbf{Human3R} & \textbf{\METHOD} \\ [1ex]

        \begin{subfigure}{\linewidth}
            \includegraphics[trim={0 90px 0 90px},clip,width=\textwidth]{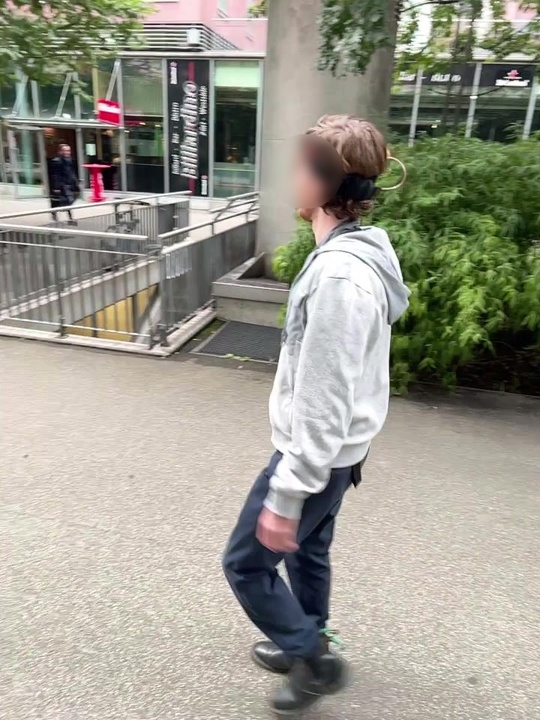}
        \end{subfigure} &
        \begin{subfigure}{\linewidth}
            \includegraphics[trim={675px 112.5px 525px 375px},clip,width=\textwidth]{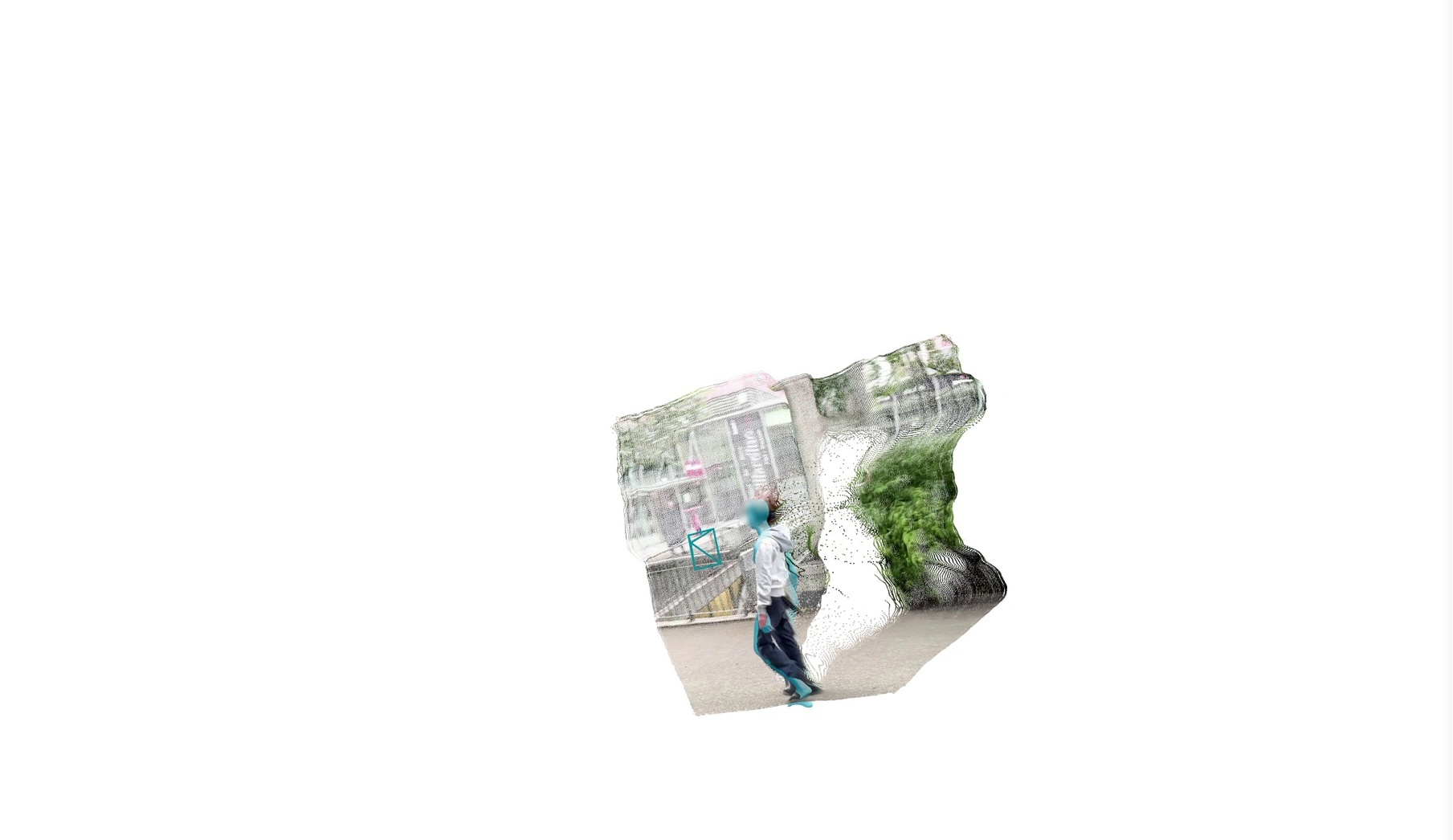}
        \end{subfigure} &
        \begin{subfigure}{\linewidth}
            \includegraphics[trim={262.5px 150px 450px 187.5px},clip,width=\textwidth]{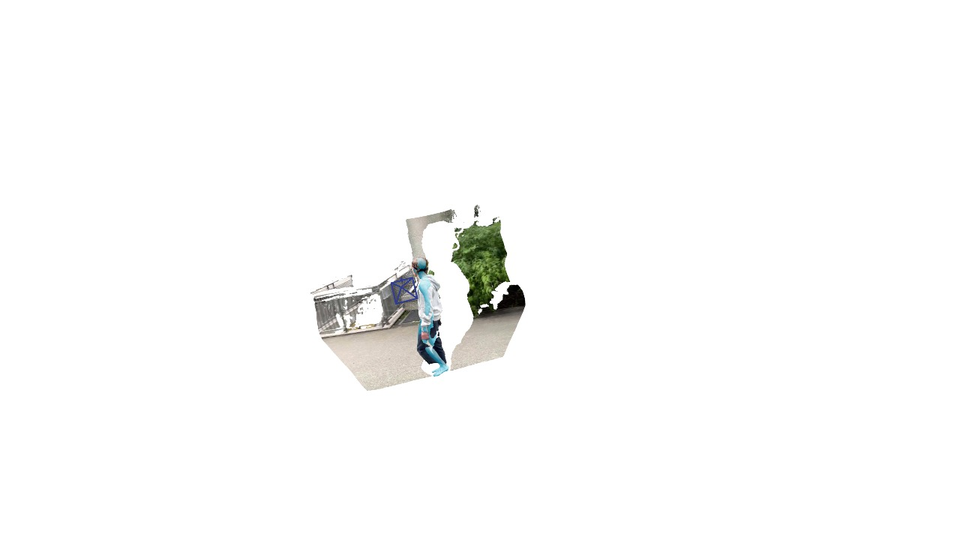}
        \end{subfigure} \\ [1ex]

        \begin{subfigure}{\linewidth}
            \includegraphics[trim={0 90px 0 90px},clip,width=\textwidth]{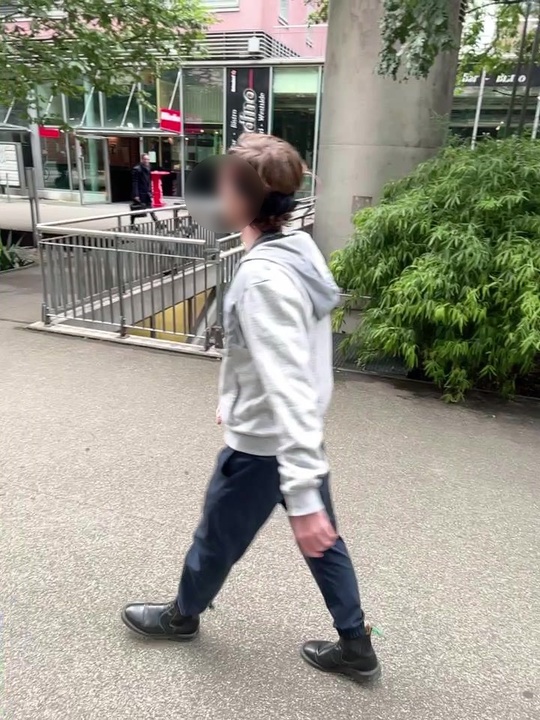}
        \end{subfigure} &
        \begin{subfigure}{\linewidth}
            \includegraphics[trim={637.5px 112.5px 675px 375px},clip,width=\textwidth]{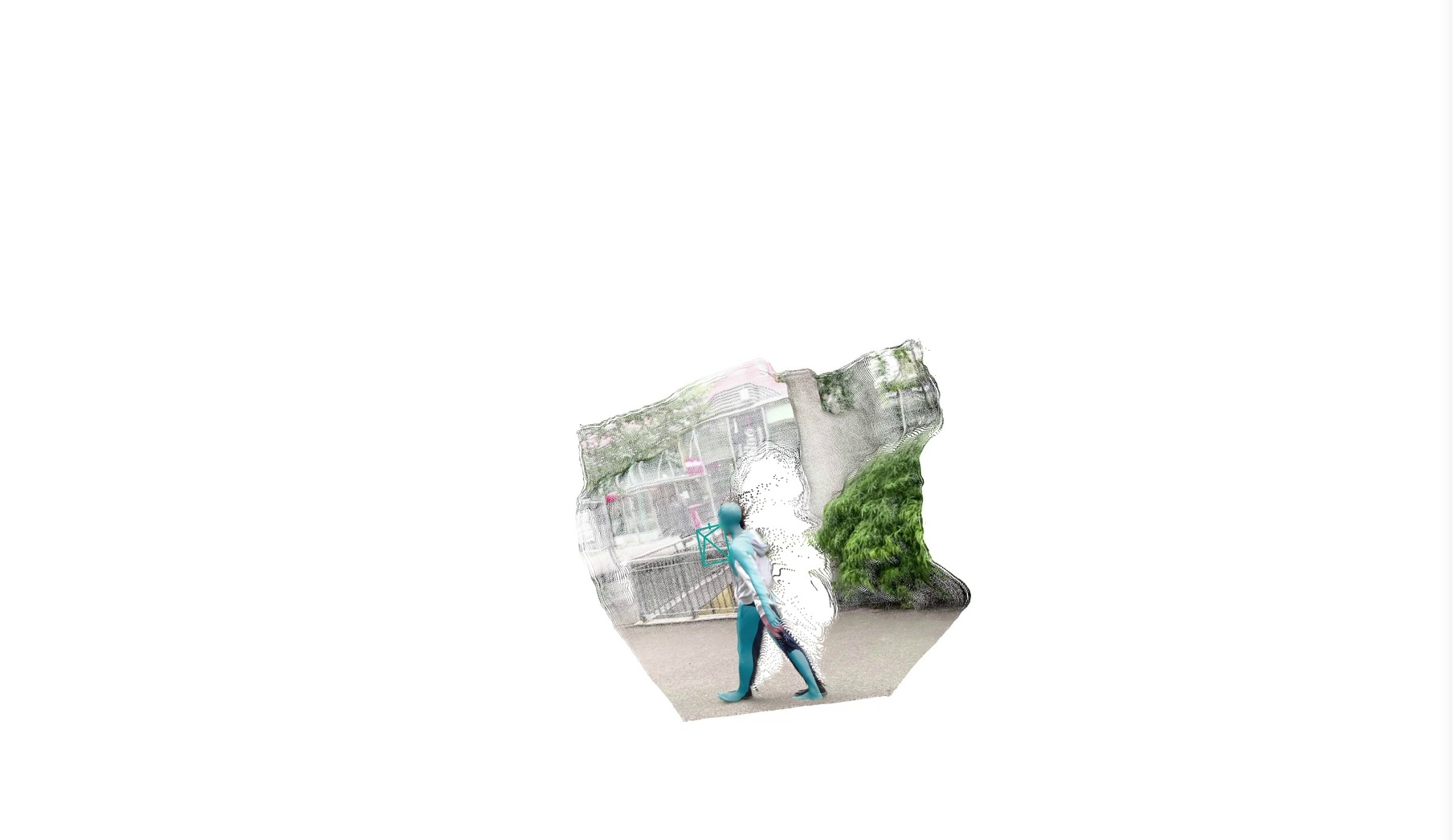}
        \end{subfigure} &
        \begin{subfigure}{\linewidth}
            \includegraphics[trim={225px 112.5px 487.5px 187.5px},clip,width=\textwidth]{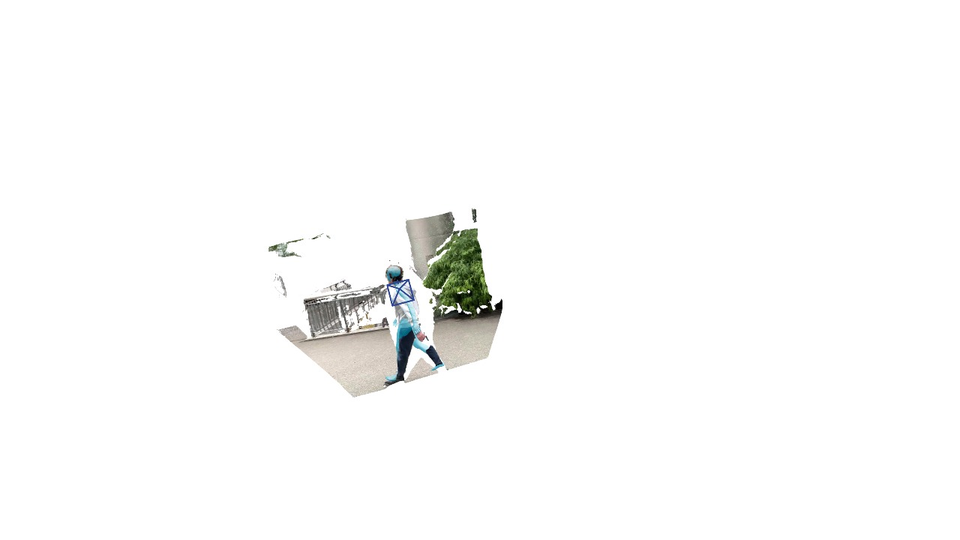}
        \end{subfigure} \\ [1ex]
        
        \begin{subfigure}{\linewidth}
            \includegraphics[trim={0 90px 0 90px},clip,width=\textwidth]{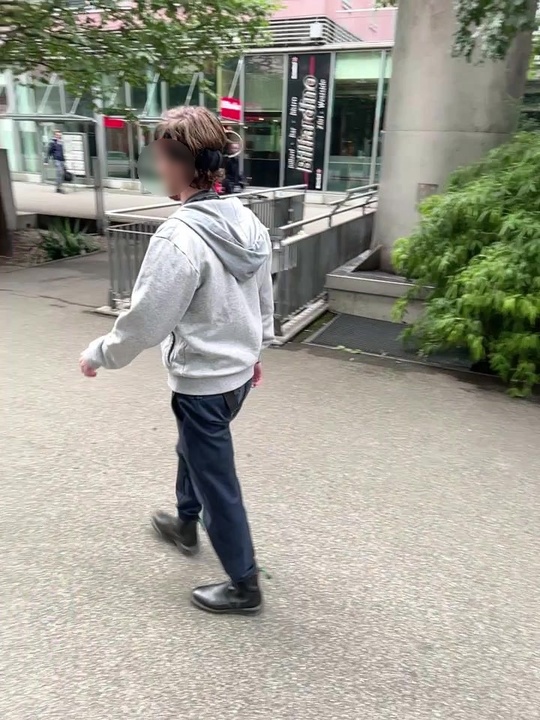}
        \end{subfigure} &
        \begin{subfigure}{\linewidth}
            \includegraphics[trim={637.5px 112.5px 675px 375px},clip,width=\textwidth]{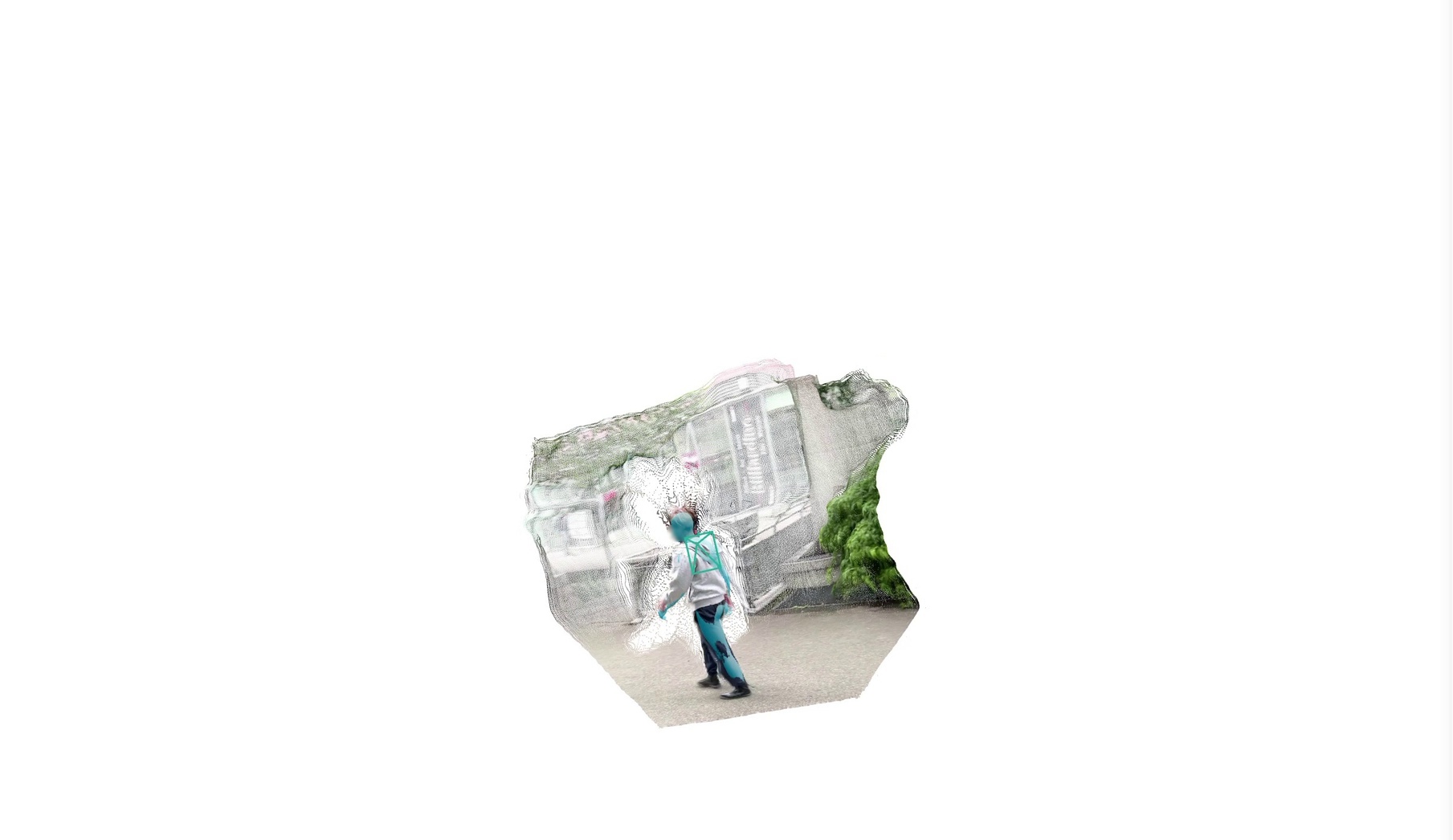}
        \end{subfigure} &
        \begin{subfigure}{\linewidth}
            \includegraphics[trim={225px 112.5px 487.5px 187.5px},clip,width=\textwidth]{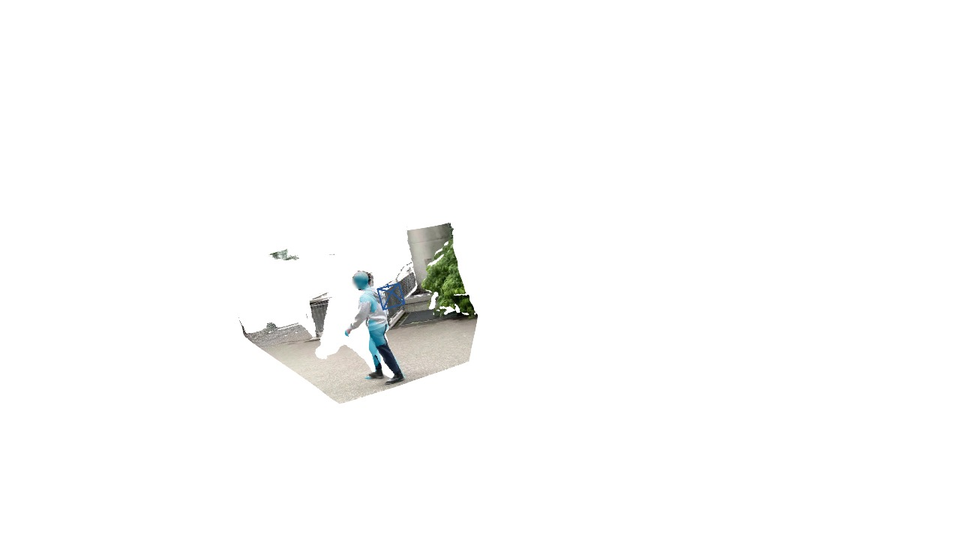}
        \end{subfigure} \\ [1ex]
        
        \begin{subfigure}{\linewidth}
            \includegraphics[trim={0 90px 0 90px},clip,width=\textwidth]{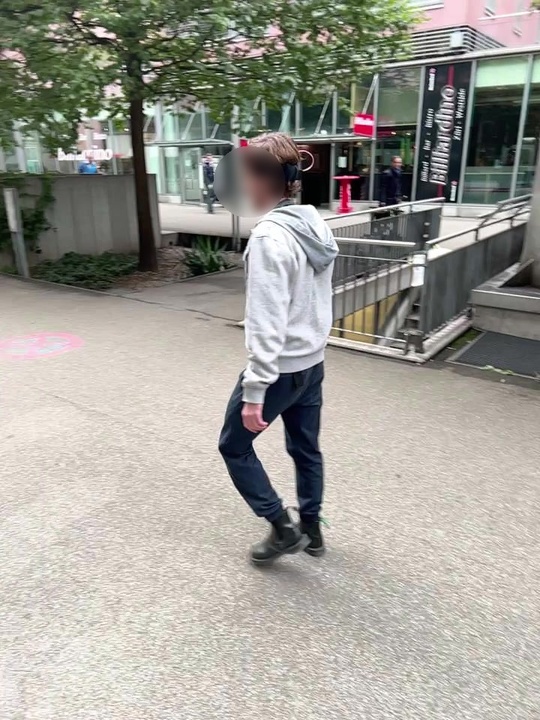}
        \end{subfigure} &
        \begin{subfigure}{\linewidth}
            \includegraphics[trim={450px 112.5px 750px 375px},clip,width=\textwidth]{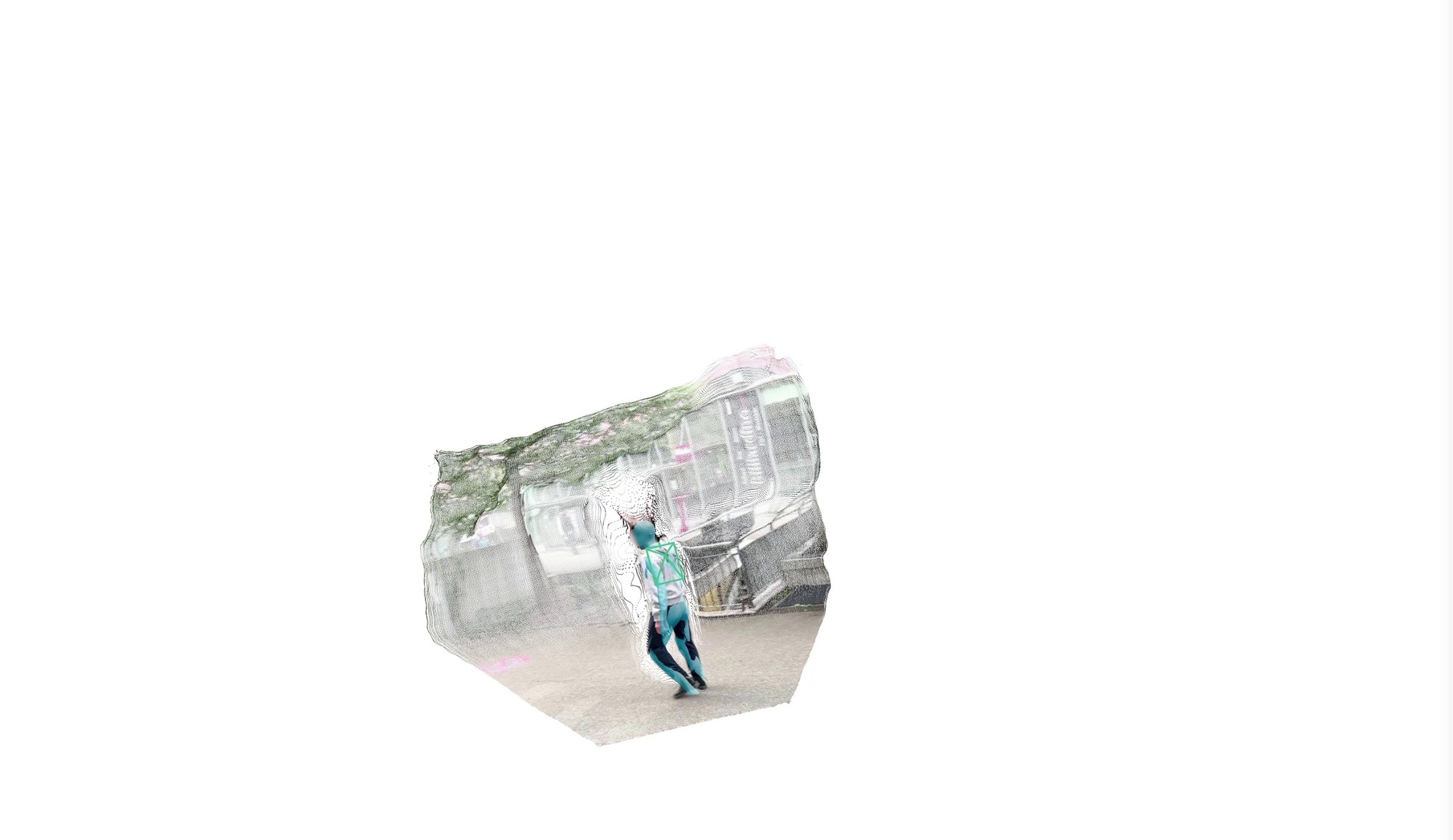}
        \end{subfigure} &
        \begin{subfigure}{\linewidth}
            \includegraphics[trim={187.5px 112.5px 525px 187.5px},clip,width=\textwidth]{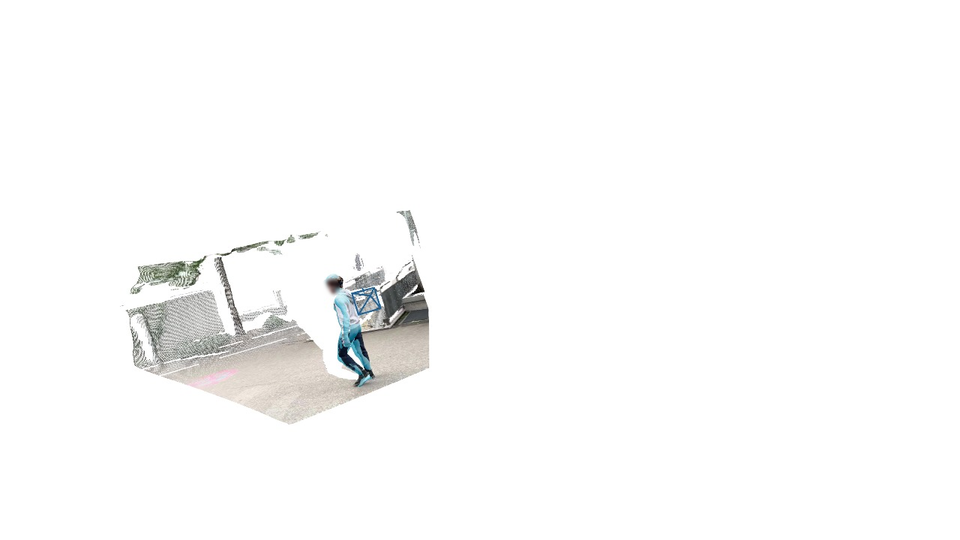}
        \end{subfigure} \\ [1ex]

        \begin{subfigure}{\linewidth}
            \includegraphics[trim={0 90px 0 90px},clip,width=\textwidth]{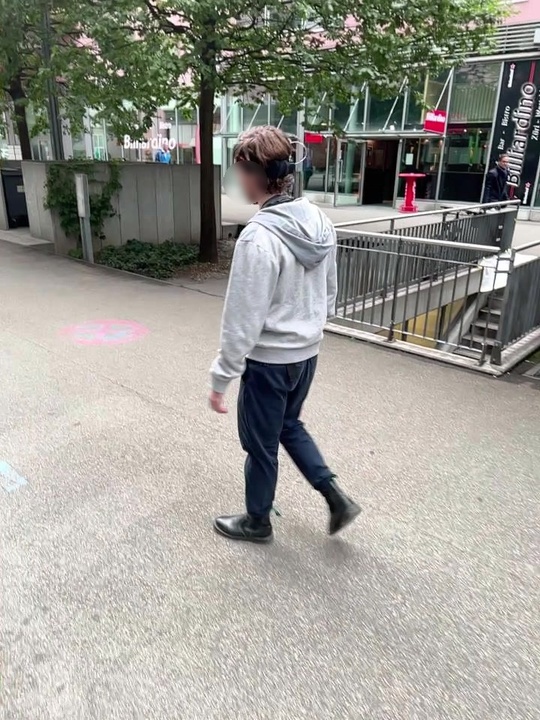}
        \end{subfigure} &
        \begin{subfigure}{\linewidth}
            \includegraphics[trim={375px 112.5px 825px 375px},clip,width=\textwidth]{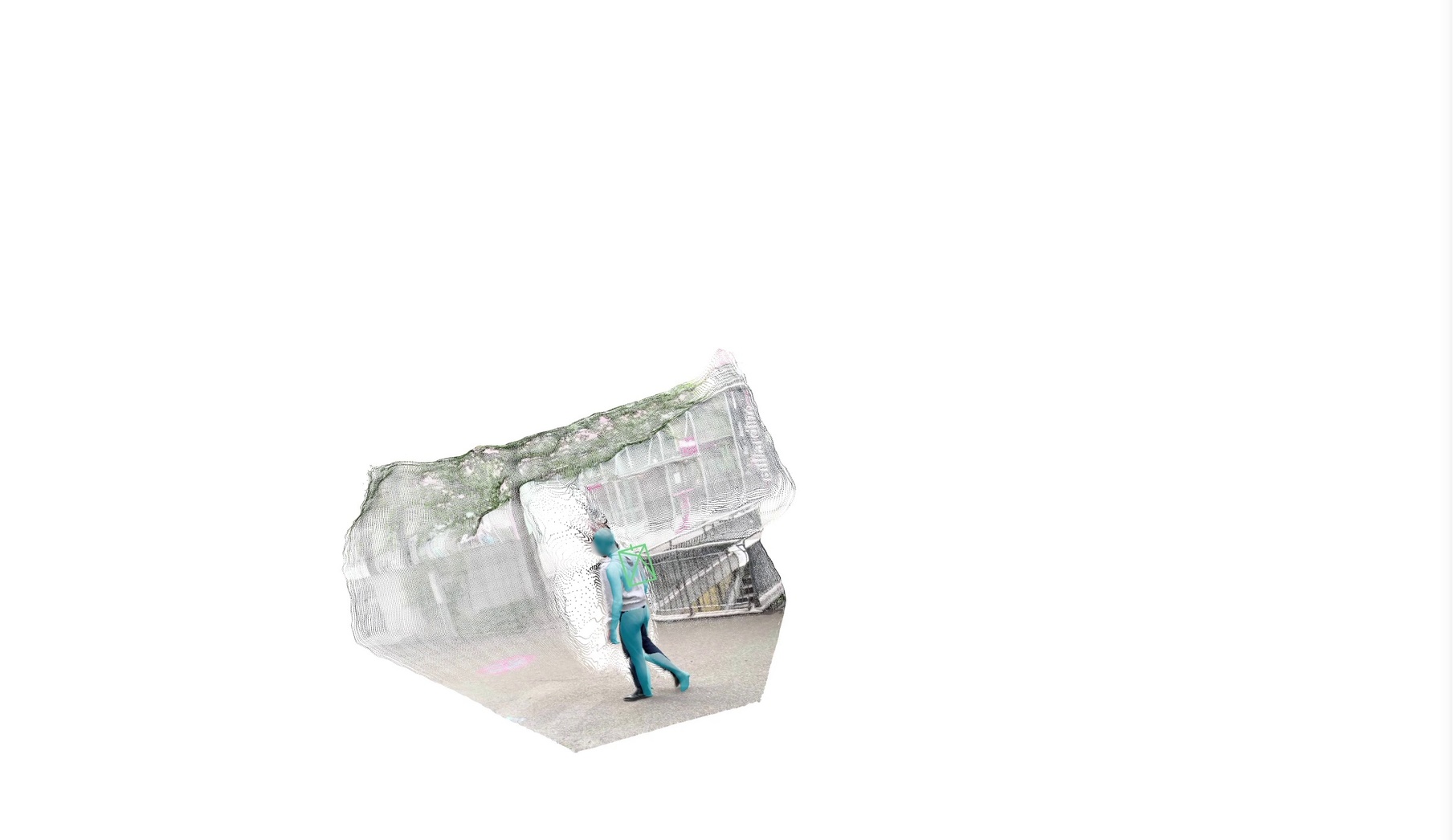}
        \end{subfigure} &
        \begin{subfigure}{\linewidth}
            \includegraphics[trim={187.5px 112.5px 525px 187.5px},clip,width=\textwidth]{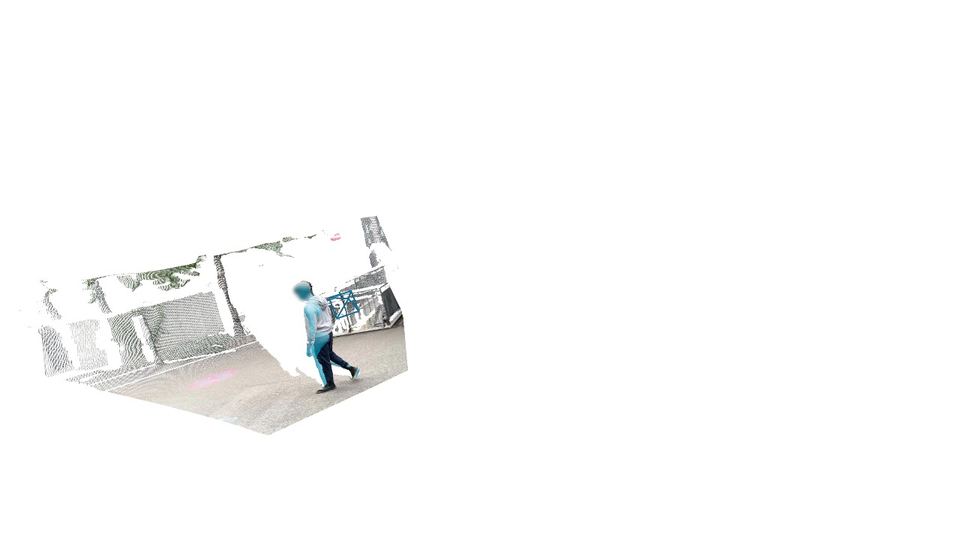}
        \end{subfigure} \\ [1ex]

        \begin{subfigure}{\linewidth}
            \includegraphics[trim={0 90px 0 90px},clip,width=\textwidth]{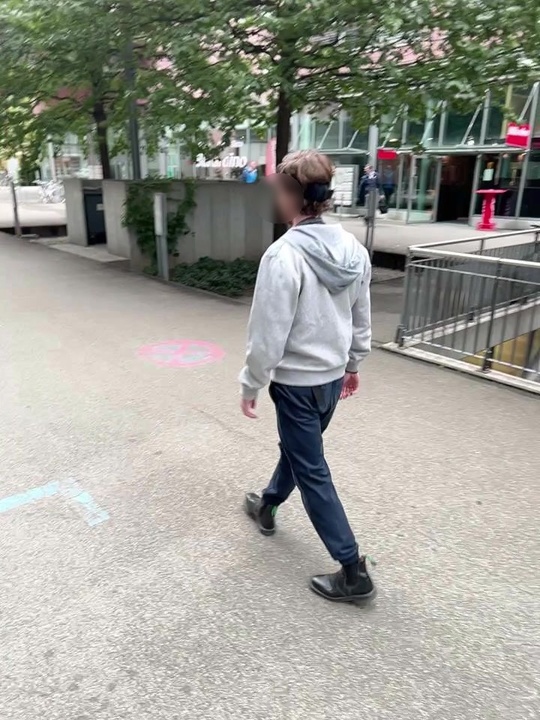}
        \end{subfigure} &
        \begin{subfigure}{\linewidth}
            \includegraphics[trim={337.5px 112.5px 862.5px 375px},clip,width=\textwidth]{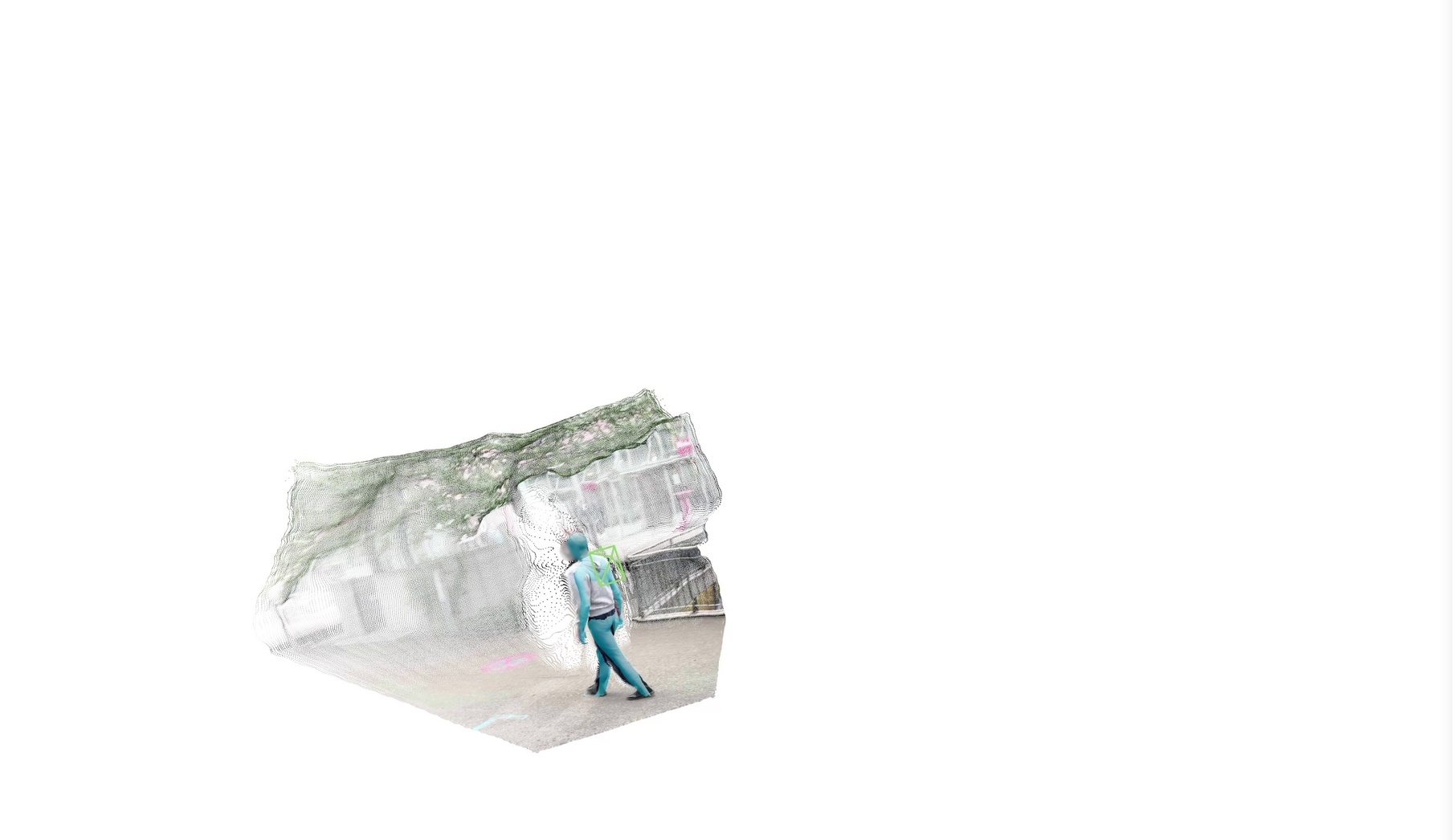}
        \end{subfigure} &
        \begin{subfigure}{\linewidth}
            \includegraphics[trim={150px 112.5px 562.5px 187.5px},clip,width=\textwidth]{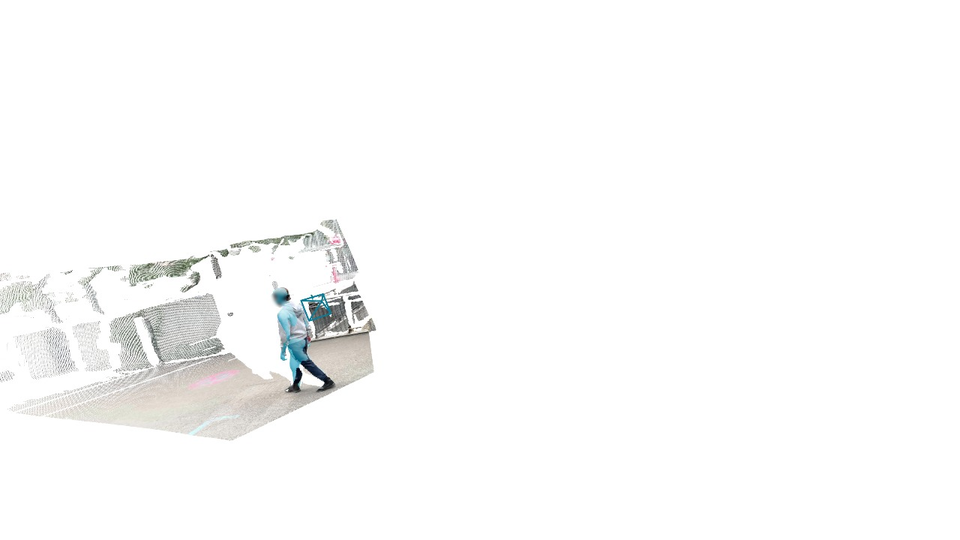}
        \end{subfigure} \\ [1ex]

        \begin{subfigure}{\linewidth}
            \includegraphics[trim={0 30px 0 30px},clip,width=\textwidth]{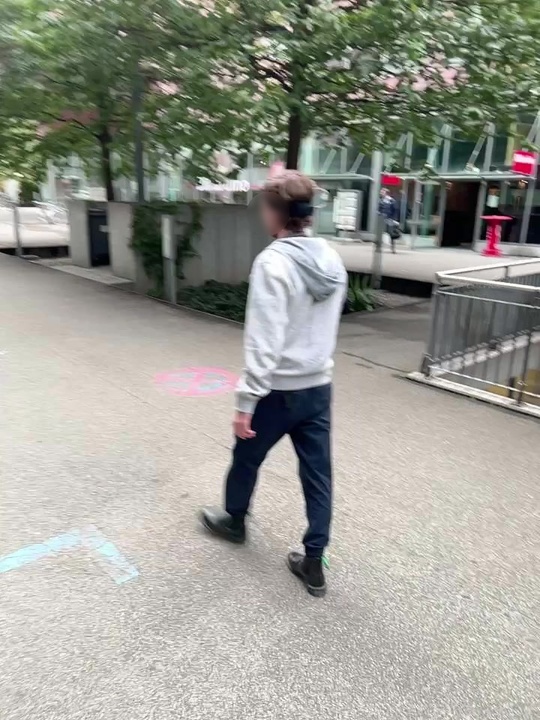}
        \end{subfigure} &
        \begin{subfigure}{\linewidth}
            \includegraphics[trim={337.5px 112.5px 862.5px 375px},clip,width=\textwidth]{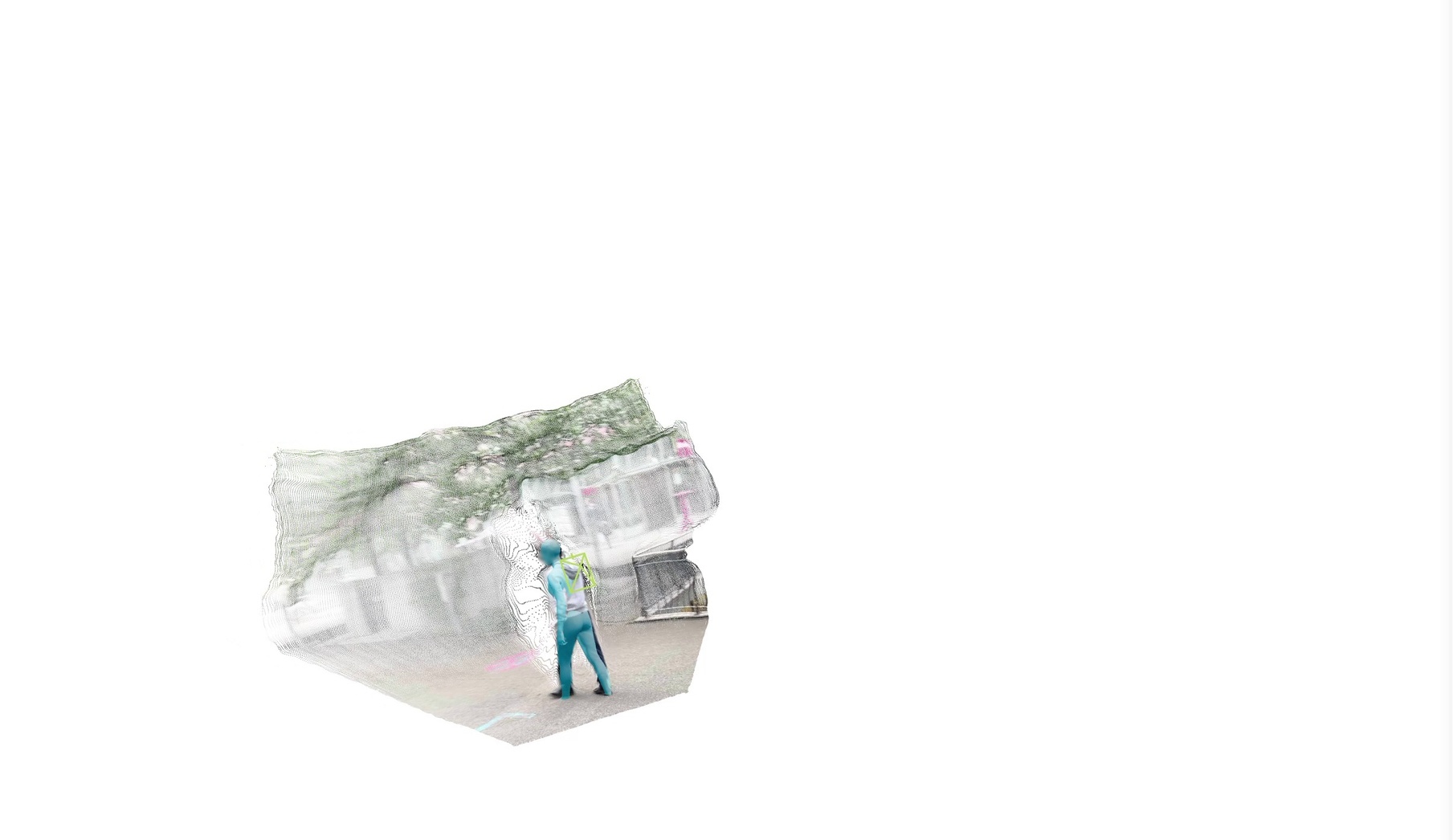}
        \end{subfigure} &
        \begin{subfigure}{\linewidth}
            \includegraphics[trim={150px 112.5px 562.5px 187.5px},clip,width=\textwidth]{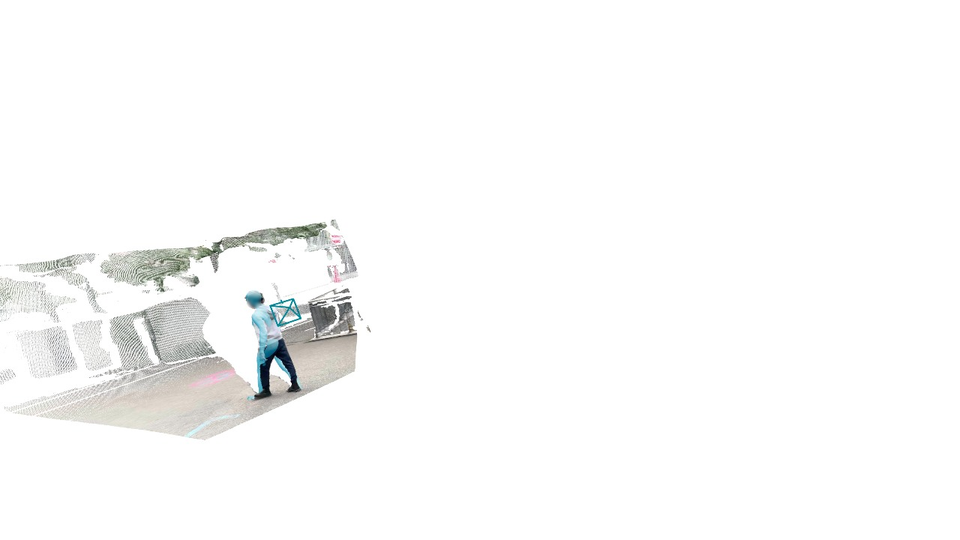}
        \end{subfigure} \\ [1ex]   
    \end{tabular}
    \end{adjustbox}
    
    \label{fig:qualitative_P0_09}
    
    \end{minipage}

    \caption{\textbf{Qualitative Comparison on EMDB2.} Columns show the reference image, the Human3R reconstruction, and our full method (\METHOD).}
    \label{fig:qualitative_supp2}
\end{figure*}

This supplementary material provides additional qualitative results to complement the main paper.
Specifically, Figures~\ref{fig:qualitative_supp1} and~\ref{fig:qualitative_supp2} present extended sampled-frame comparisons against Human3R on four sequences from the EMDB-2 dataset.

\end{document}